\documentclass[11pt]{article}

\usepackage[final]{acl}

\usepackage{times}
\usepackage{latexsym}
\usepackage[T1]{fontenc}
\usepackage[utf8]{inputenc}
\usepackage{microtype}
\usepackage{inconsolata}

\usepackage{graphicx}
\usepackage{booktabs}
\usepackage{amsmath}
\usepackage{placeins}
\usepackage{url}
\usepackage{array}
\usepackage{float}
\usepackage{amsmath,amsfonts,bm}

\def\eqref#1{equation~\ref{#1}}
\def\1{\bm{1}}

\DeclareMathAlphabet{\mathsfit}{\encodingdefault}{\sfdefault}{m}{sl}
\SetMathAlphabet{\mathsfit}{bold}{\encodingdefault}{\sfdefault}{bx}{n}

\usepackage{capt-of}
\usepackage{longtable}
\newcommand{\LWcols}{\scriptsize\setlength{\tabcolsep}{2.6pt}\renewcommand{\arraystretch}{0.9}}
\newcommand{\LWtop}{%
  \begin{tabular}{llrrrrrrrrrrrrrr}
  \toprule
   & & \multicolumn{14}{c}{Layer $\ell$} \\
  \cmidrule(lr){3-16}
  Target attribute & Method & 0 & 2 & 4 & 6 & 8 & 10 & 12 & 14 & 16 & 18 & 20 & 22 & 24 & 26 \\
  \midrule}
\newcommand{\LWhead}{%
  \toprule
   & & \multicolumn{14}{c}{Layer $\ell$} \\
  \cmidrule(lr){3-16}
  Target attribute & Method & 0 & 2 & 4 & 6 & 8 & 10 & 12 & 14 & 16 & 18 & 20 & 22 & 24 & 26 \\
  \midrule}
\newcommand{\LWbottom}{\bottomrule\end{tabular}}
\newcommand{\LWnote}{Iso is the mean over the non-target attributes. Identity is the share of intervened generations naming the base entity; Disentanglement is the geometric mean of Cause, Iso and Identity.}

\title{Dissecting Selective Control of Factual Attributes in Vision Language Models\thanks{Preprint.}}

\author{
\textbf{Shaveen Silva \quad Ilampoornan Raguparan \quad Ovindu Atukorala} \\
\textbf{Birunthaban Rajendram \quad Sandareka Wickramanayake} \\[6pt]
Department of Computer Science and Engineering, University of Moratuwa\thanks{\ Emails: \texttt{\{shaveen.22, ilampoornan.22, ovindu.22, birunthaban.22, sandarekaw\}@cse.mrt.ac.lk}.}
}

\begin{document}

\maketitle

\begin{abstract}

%We keep using representations but might have to be more specific.
Vision-language models recall factual attributes of visually represented entities, yet how these attributes are organised in their internal representations remains unclear. We study this organisation through disentanglement: whether one attribute can be controlled independently of the entity's other attributes. We introduce VADIS, a diagnostic benchmark that evaluates interpretability methods by whether an intervention changes the target attribute, preserves the others, and preserves the model's identification of the original entity. Across a range of methods, Distributed Alignment (DAS) performs best, with selective control rising through the early layers and peaking at intermediate depth across attributes. An independent measure of attribute enrichment shows that disentanglement peaks once enrichment has saturated, indicating that attributes become separately controllable once written into the representation. Finally, DAS subspaces trained separately on visual and textual entities transfer across modalities above pathway-specific random baselines but below native performance with a mean causal retention of 24\%. These results show that factual attributes become selectively controllable at intermediate layers, with the subspaces supporting this control partly shared between image and text modalities.
\end{abstract}

\section{Introduction}
\label{sec:intro}

Vision-language models (VLMs) have become general-purpose systems, applied across a wide range of tasks that combine visual and linguistic input \citep{liu2023visualinstruction,liu2024improved,bai2025qwen25vl,chen2024internvl}. These models recall factual attributes of visually represented entities, retrieving them from the language model's parameters\citep{geva2023dissecting} through an entity identified from the input \citep{venhoff2025toolate}. For example, shown France's flag (entity) and asked for its capital (attribute), a model answers Paris. While recent work has characterised \emph{where} the entity is identified and \emph{whether} the attribute is successfully retrieved \citep{cohen2025popvqa,venhoff2025toolate}, it remains unclear how the recalled attributes are organised in the model's internal representations.

\begin{figure}[t]
    \centering
    \includegraphics[width=0.75\columnwidth]{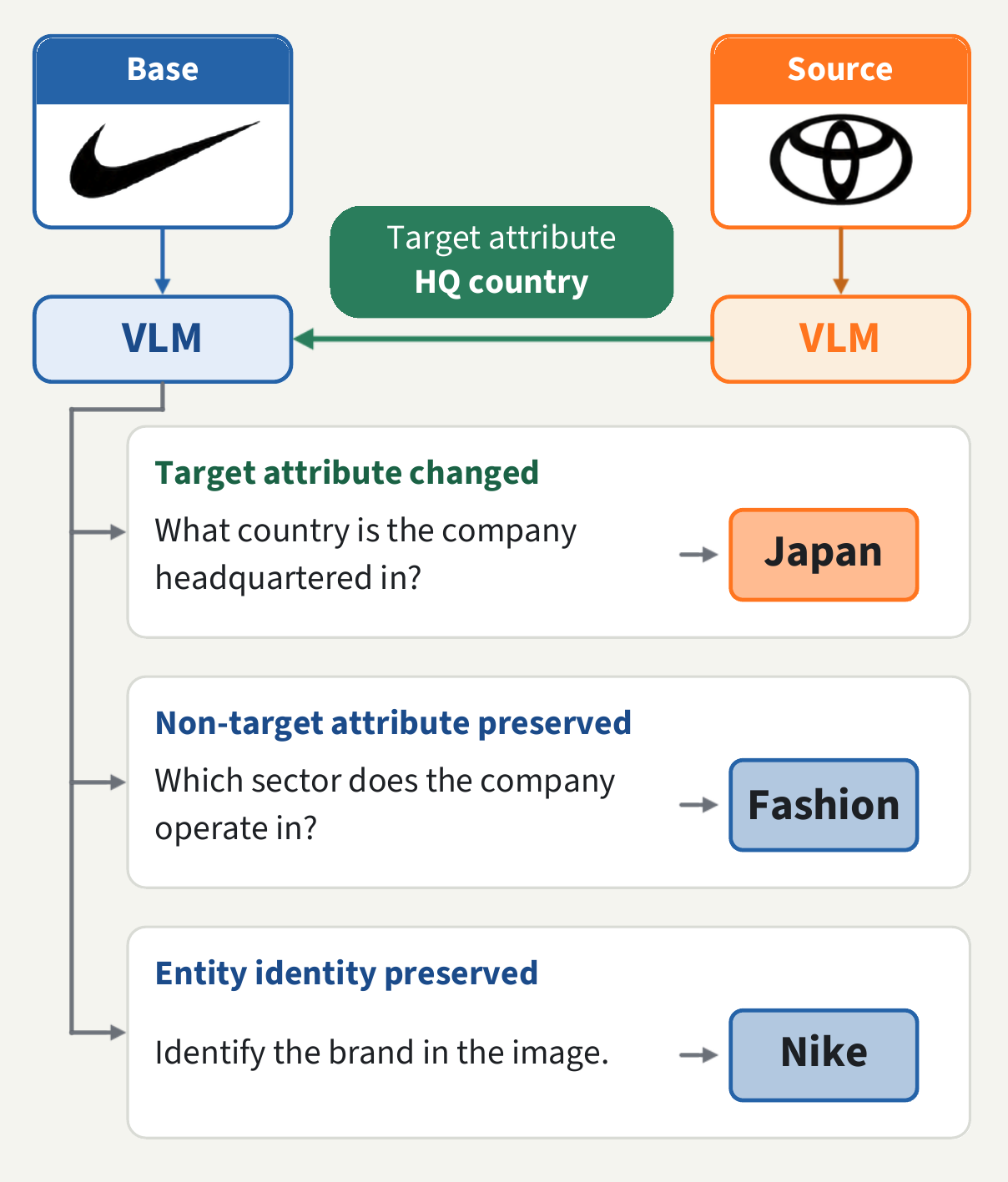}
    \caption{Overview of the VADIS intervention setup. A target attribute is transferred using an interpretability method from the source entity to the base entity, while non-target attributes and entity identity are expected to remain unchanged.}
    \label{fig:vadis-overview}
\end{figure}

We study this organisation through disentanglement: whether one attribute can be controlled independently of the entity's other attributes. This requires several annotated attributes per entity, so that what changes and what remains fixed can both be measured\citep{huang2024ravel}. We construct VADIS, a diagnostic benchmark for evaluating whether interpretability methods recover such components, covering entities across four types, each presented as an image and annotated with several factual attributes. An interpretability method proposes a candidate attribute-specific component, and an interchange intervention\citep{geiger2021causal} tests it by transferring that component between entities. Interventions are scored on whether the target attribute changes, whether the others are preserved, and whether the model still identifies the original entity. We apply a range of interpretability methods at the entity's image token positions, layer wise to test for attribute-specific structure.

Distributed Alignment Search (DAS) \citep{geiger2023das} performs best on VADIS, with disentanglement rising with depth and peaking at intermediate layers. The intermediate layer representation therefore contains distributed structure aligned with individual attributes rather than with the entity alone, though the extent of control varies across attributes. To account for this depth profile we measure attribute enrichment independently. The results indicate that disentanglement peaks once enrichment has saturated, indicating that attributes become separately controllable once they are written into the representation.

Finally, we ask whether attribute representations differ by the modality the entity is inferred from. We train DAS separately on visual and textual entities and interchange the resulting subspaces for matched attributes. Causal transfer exceeds random baselines computed separately for each pathway, but remains below native performance at 24\% mean retention, indicating causal structure that is partly shared across modalities rather than common to both.

Our contributions are threefold. First, we introduce VADIS, a diagnostic benchmark that jointly measures target-attribute control, preservation of non-target attributes, and preservation of visually inferred entity identity across interpretability methods. Second, we establish that factual attributes become selectively controllable at intermediate depth and relate this profile to an independent measure of attribute enrichment. Third, through cross-modal subspace transplantation, we show that the causal structure supporting this control is partially shared between visual and textual entity representations. Together, these results characterize factual-attribute organisation in VLMs across methods, depth, and modality.

\section{VADIS}

Evaluating disentanglement requires a dataset in which each entity is associated with several factual attributes, so that an intervention can be assessed both for the attribute it changes and for those it should preserve. RAVEL \citep{huang2024ravel} provides this for entities named in text, with an interchange formulation scored by cause and isolation, but no equivalent exists for visually presented entities. To address this gap, we introduce VADIS (Visual-entity Attribute DISentanglement), which builds on this formulation and adapts it to vision language models.

\subsection{Task Definition}
\label{sec:task-definition}

Let $\mathcal{E} = \{E_1, \dots, E_n\}$ be a set of entities, each rendered as an image $I_E$, and let $\mathcal{A} = \{A_1, \dots, A_k\}$ be a set of attributes, where the correct value of $A \in \mathcal{A}$ for entity $E$ is given by $A_E$. Each attribute $A$ has a set of prompt templates that ask the model for $A_E$ given only $I_E$; no template mentions $E$ by name, so the model must recover $A_E$ from the image rather than from the question.

An intervention site is a pair $(L, P)$: a layer $L$ and a set $P$ of image-token positions. At a site, a method specifies a feature $F$, a function that reads off, from the hidden state at layer $L$ and positions $P$, the component it claims carries a given fact (for instance, a linear subspace, a single direction, or a subset of coordinates). Given a base entity $b \in \mathcal{E}$ and a source entity $s \in \mathcal{E}$, the intervention runs the forward pass on $I_b$ but replaces the value of $F$ at site $(L, P)$ with its value from a forward pass on $I_s$; every other part of the hidden state is left untouched. Write $I_{b \leftarrow s}^{(L,P,F)}$ for the resulting intervened pass.

The task is defined relative to a chosen target attribute $A^* \in \mathcal{A}$. After the intervention, the model is queried with a template for some attribute $A$ on $I_{b \leftarrow s}^{(L,P,F)}$, and its answer is compared against $A_b$ and $A_s$:
\begin{itemize}
    \item when $A = A^*$ (the \emph{cause} query), a successful intervention moves the answer from $A^*_b$ to $A^*_s$;
    \item when $A \neq A^*$ (an \emph{isolation} query, for every other attribute the entity carries), a successful intervention leaves the answer at $A_b$.
    \item when asked to identify the depicted entity (the \emph{identity} query), a successful intervention preserves the model's identification of the base entity $b$.
\end{itemize}
A method under evaluation is given $b$, $s$, and $A^*$, and must produce a feature $F$ at a site $(L, P)$ for which the cause query flips and every isolation query holds. 

\subsection{Dataset Construction}
\label{sec:dataset-construction}

The construction of VADIS is guided by three conditions that an entity-attribute pair must satisfy jointly for an intervention on it to yield interpretable evidence.

\begin{enumerate}
    \item \emph{Identifiability.} The model must identify the entity from its image alone, independent of any attribute being queried.
    \item \emph{Retrievability.} The model must reliably know the value of each attribute it is queried on, since an intervention can only be evaluated against a fact the model actually represents.
    \item \emph{Entity-level facts.} Each attribute must be a fact about the entity itself, should be independent of the visual representation. (i.e its value should stay the same whichever image of that particular entity is shown)
\end{enumerate}

VADIS spans four entity types (Table~\ref{tab:dataset-details}): flags, brands, animals, and celebrities, with 84, 128, 100, and 84 entities respectively. Entities and their attribute values are drawn from Wikidata \citep{vrandecic2014wikidata}, and entity images from Wikimedia Commons. Each image is segmented to remove its original background, and the entity is centred on a 336$\times$336 grey canvas, with entities of the same type scaled to occupy identical dimensions, ensuring consistent positioning and size across images.

Entities were selected using Qwen2.5-VL-7B-Instruct, chosen for its strong factual recall, retaining only those it identified correctly from their images (condition~1). Condition 3 was applied when attributes were selected. For every attribute kept, the correct answer follows from knowing which entity is shown, and not solely dependent on the image. Since retrievability (condition~2) is model-specific, users are expected to filter the benchmark according to their model's baseline factual recall. We provide accuracy-sweep and tuple-pruning utilities for this purpose. Together, these constraints yield fewer eligible entity--attribute combinations than in text-based benchmarks, since VLMs recall facts less reliably when the entity is presented as an image \citep{cohen2025popvqa}. Appendix~\ref{app:benchmark-details} details the benchmark format and stimuli.

\subsection{Evaluation Protocol}
\label{sec:metrics}

We evaluate interventions using three complementary metrics. For a target attribute $A^*$, \textbf{Cause} measures the fraction of target-attribute queries whose post-intervention answers match the source entity's value. \textbf{Iso} measures preservation of the base entity's non-target attributes, averaging accuracy equally across all non-target attributes.

We additionally evaluate \textbf{Identity} using held-out, free-form recognition templates that are never used to train an intervention. These ask the model to name the entity after intervention, and we report the fraction of responses that still name the base entity. Since the entity is inferred from the image and Isolation covers only the attributes in each bundle, Identity verifies directly that the intervention leaves the entity itself intact.

Finally, we combine Cause, Iso, and Identity into a single \textbf{Disentanglement} score using their geometric mean. Unlike an arithmetic mean, this score approaches zero whenever any component collapses, preventing high target-attribute transfer from compensating for a failure to preserve other attributes or the base entity. The formal definitions of all the metrics are provided in Appendix~\ref{app:eval-metrics}.

\begin{figure*}[t]
  \centering
  \includegraphics[width=0.85\textwidth]{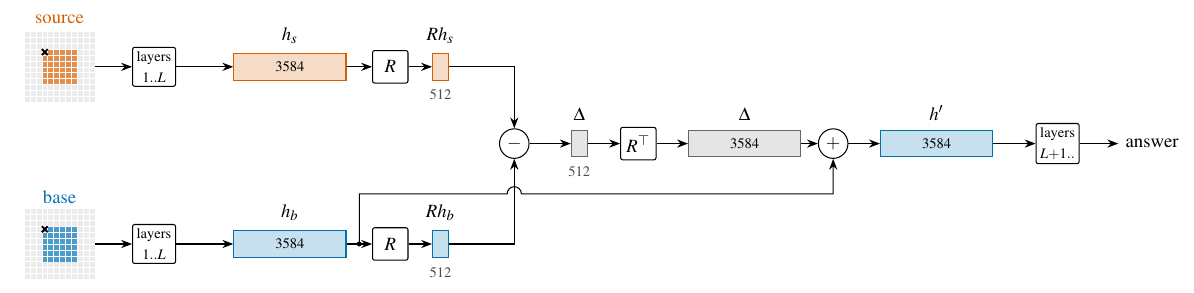}
  \caption{Image-token swap at layer $L$ using DAS. For each highlighted image token, the hidden states of the source and base images are projected with $R$ onto a learned 512-dimensional subspace, and their difference is mapped back with $R^{\top}$ and added to the base state. The rest of the base state is kept, and the patched state $h'$ continues through layers $L{+}1$ onward. Dimensions are those of our Qwen2.5-VL-7B-Instruct setup.}
  \label{fig:swap}
\end{figure*}

\begin{table}[t]
\centering
\footnotesize
\setlength{\tabcolsep}{2pt}
\renewcommand{\arraystretch}{0.82}
\setlength{\aboverulesep}{1pt}
\setlength{\belowrulesep}{1pt}

\scalebox{0.9}{%
\begin{tabular}{llrrrr}
\toprule
Entity & Method & Cause & Iso & Id. & Dis. \\
\midrule
Flags       & Full-state & 36.0 & 54.9 & 41.0 & 43.0 \\
            & PCA        & 28.5 & 56.6 & 54.2 & 43.8 \\
            & SAE        &  3.5 & 82.3 & 75.7 & 26.4 \\
            & RLAP       & 29.5 & 62.6 & 45.6 & 43.7 \\
            & DBM        & 63.8 & 61.6 & 67.1 & 63.8 \\
            & DAS        & 66.7 & 97.5 & 99.3 & \textbf{85.6} \\
\midrule
Brands      & Full-state & 64.3 & 33.2 & 26.2 & 38.1 \\
            & PCA        & 40.3 & 52.7 & 42.5 & 44.8 \\
            & SAE        & 14.8 & 78.3 & 61.6 & 40.7 \\
            & RLAP       & 28.0 & 63.6 & 72.2 & 49.4 \\
            & DBM        & 30.7 & 80.0 & 90.2 & 54.1 \\
            & DAS        & 36.1 & 87.0 & 98.0 & \textbf{56.8} \\
\midrule
Celebrities & Full-state & 24.7 & 67.3 & 33.0 & 31.0 \\
            & PCA        & 28.8 & 67.8 & 56.1 & 33.0 \\
            & SAE        & 19.6 & 55.3 & 51.2 & 37.5 \\
            & RLAP       & 43.9 & 48.7 & 42.0 & 44.7 \\
            & DBM        & 47.6 & 55.4 & 44.0 & 44.7 \\
            & DAS        & 39.5 & 84.6 & 87.1 & \textbf{59.0} \\
\midrule
Animals     & Full-state &  7.1 & 92.4 & 14.2 & 19.6 \\
            & PCA        & 19.1 & 84.7 & 91.7 & 50.4 \\
            & SAE        & 33.6 & 68.5 & 62.5 & 52.1 \\
            & RLAP       & 13.4 & 90.8 & 98.3 & 46.7 \\
            & DBM        & 62.7 & 67.9 & 46.5 & 56.8 \\
            & DAS        & 80.3 & 94.5 & 92.0 & \textbf{88.6} \\
\midrule
Mean$^\ddagger$ & Full-state & 33.0 & 61.9 & 28.6 & 32.9 \\
            & PCA        & 29.2 & 65.4 & 61.1 & 43.0 \\
            & SAE        & 17.8 & 71.1 & 62.7 & 39.2 \\
            & RLAP       & 28.7 & 66.4 & 64.5 & 46.1 \\
            & DBM        & 51.2 & 66.2 & 61.9 & 54.9 \\
            & DAS        & 55.6 & 90.9 & 94.1 & \textbf{72.5} \\
\bottomrule
\end{tabular}%
}

\caption{Results per entity type on
Qwen2.5-VL-7B-Instruct (\%, entity-disjoint
test tuples). Each attribute is scored at
its own best layer by Disentanglement
(Dis.), the geometric mean of Cause,
Isolation (Iso) and Identity (Id.).
Scores are then averaged over the type's
attributes. Best Dis.\ per entity type
in bold. $^\ddagger$Mean over entity types.}
\label{tab:aggregate}
\end{table}

\section{Layer-wise Intervention Experiments}
  \label{sec:experiments}

We use VADIS to test whether factual attributes can be controlled independently in a VLM's hidden states, and how that control varies with depth. Qwen2.5-VL-7B-Instruct \cite{bai2025qwen25vl} is our primary model; we repeat a subset of experiments on InternVL3-8B \cite{zhu2025internvl3}. The VLM weights remain frozen throughout.

\subsection{Intervention Methods}
\label{sec:methods}

We compare six methods under the same token-aligned source-to-base interchange (Section~\ref{sec:experimental-setup}). All learned parameters are fitted on training entities; Identity is evaluated only after training. Formal definitions of each method are given in Appendix~\ref{app:method-def}.

\paragraph{Full-state activation patching.}
Replaces the entire base hidden state with the corresponding source state, providing a parameter-free baseline for broad state transfer.

\paragraph{Principal component analysis (PCA).}
Learns an unsupervised orthogonal basis, then uses attribute labels to select components predictive of the target but minimally predictive of other attributes. Selected component values are transferred from source to base.

\paragraph{Sparse autoencoder (SAE).}
Learns a sparse latent representation through reconstruction, then selects attribute-relevant latents using the same predictive procedure as PCA. The intervention swaps these latents and decodes the modified representation.

\paragraph{Relaxed linear adversarial probe (RLAP).}
Uses R-LACE \citep{ravfogel2022lace} to identify a subspace whose removal suppresses linear prediction of the target attribute. The intervention transfers the source component within this subspace to the base.

\paragraph{Differential binary masking (DBM).}
Learns a soft mask over the original hidden-state dimensions \citep{decao2020masking}, optimized through the frozen VLM to transfer the target attribute while preserving non-target attributes.

\paragraph{Distributed Alignment Search (DAS).}
Learns a rotated linear subspace \citep{geiger2023das} using the same Cause--Isolation objective as DBM, allowing the transferred attribute component to span multiple original dimensions.

\begin{figure*}[t]
\centering
\includegraphics[width=0.8\linewidth]{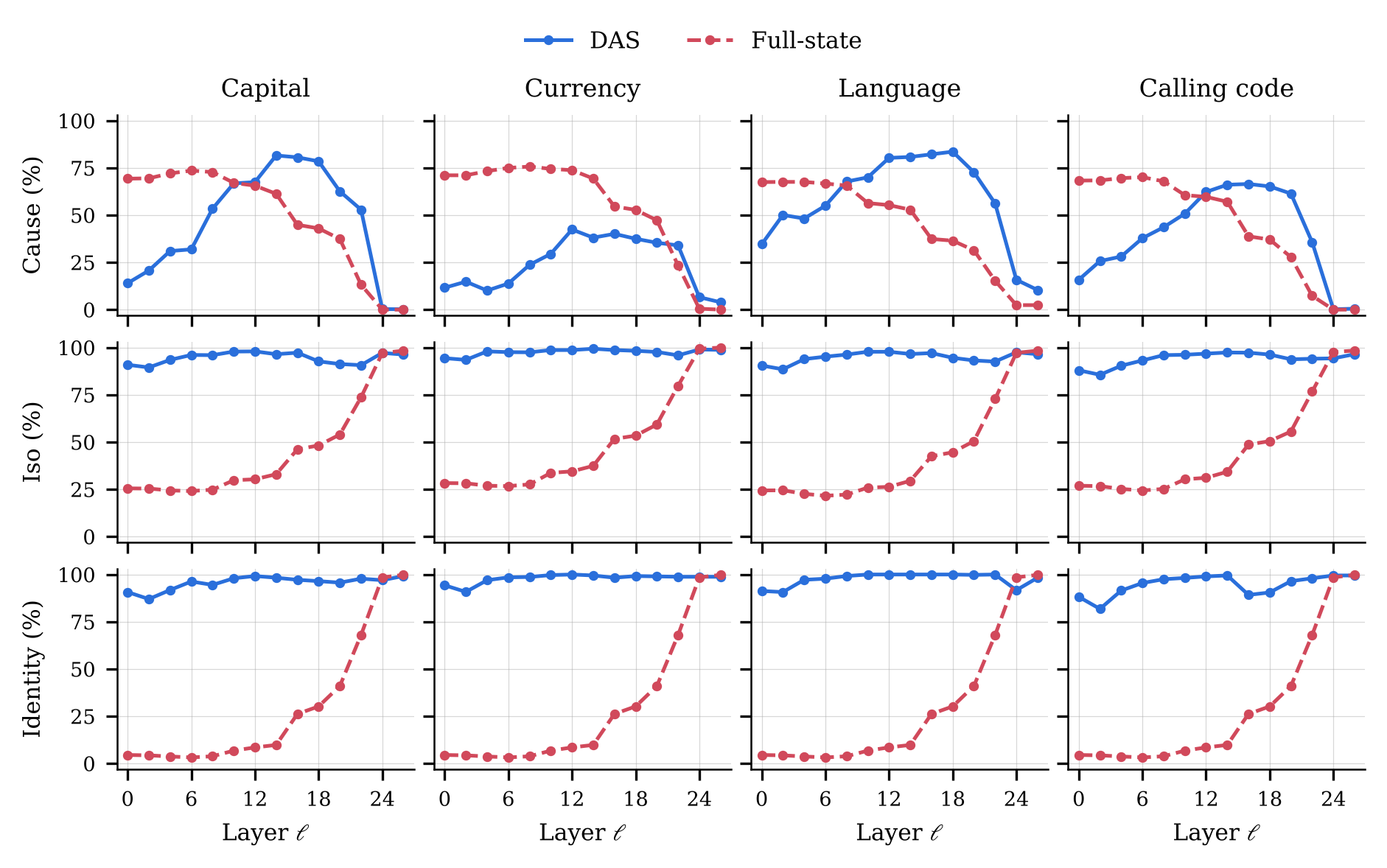}
\caption{Layer-wise cause, isolation and identity for DAS (solid) and full-state patching (dashed) on the four flag attributes. Full-state patching changes the answer at shallow layers but with low isolation and identity, replacing the entity, whereas DAS reaches selective control at intermediate depth while maintaining high isolation and identity.} 
\label{fig:layer-wise}
\end{figure*}

\subsection{Experimental Setup}
  \label{sec:experimental-setup}

  We intervene on the language model's residual stream. Layer $0$ denotes the embedding output,
  and layer $\ell>0$ denotes the hidden state immediately after decoder block $\ell$. We evaluate the even-layer grid.
  
  For each image, the intervention site comprises the visual tokens aligned with the rendered entity and their
  one-cell dilation. Entity-aligned tokens provide a natural core because object information is concentrated at
  corresponding visual positions \citep{neo2025visualprocessing}. The dilation allows for neighbouring tokens that
  may participate in global visual computation \citep{darcet2024registers,luo2026sink}. The site is determined
  from the rendering geometry before intervention and held fixed across methods and layers. We do not assume that
  it contains the entity's complete causal support. 

  All methods use the same token-aligned source-to-base intervention. For an ordered site $\mathcal{P}$, let
  $h_{b,p}^{\ell}$ and $h_{s,p}^{\ell}$ be the base and source residual states at corresponding token position $p$.
  Method $M$ replaces the base state at each position according to
  \begin{equation}
  h_{b,p}^{\ell\prime}
  =\Phi_M\!\left(h_{b,p}^{\ell},h_{s,p}^{\ell}\right),
  \qquad p\in\mathcal{P}.
  \label{eq:tokenwise-intervention}
  \end{equation}
  The intervention operator does not mix positions: source position $p$ modifies only base position $p$. It is
  applied during multimodal prefill, after which the modified states propagate through the remaining decoder
  blocks and their key--value caches; the intervention is not reapplied during generation.

  We run separate experiments for each entity type, target attribute, method, and layer. Learned intervention
  parameters are fitted using training entities only, while all reported outcomes use entity-disjoint test tuples;
  full-state activation patching requires no fitting. Non-layer settings are fixed within each method's primary
  configuration. We report complete layer-wise Cause, Isolation, Identity, and Disentanglement profiles. Method-specific fitting, capacities, decoding settings  are
  detailed in Appendix~\ref{app:experimental-details}.

\subsection{Results}
\label{sec:results}
 
We evaluate each method at every layer in our sweep. For each attribute, we report its scores at the layer where Disentanglement is highest, and these attribute scores are then averaged to give the entity-type score (Table~\ref{tab:aggregate}). As these layers are chosen on test data, the reported scores are optimistic. The same procedure is, however, applied to every method. Per-attribute profiles and best layers are given in Appendix~\ref{app:layerwise-results}.

  \paragraph{Attributes admit selective control.}
  The methods trained directly on interchange outcomes, DBM and DAS, achieve the highest disentanglement scores,
  with DAS leading across all four entity types (Table~\ref{tab:aggregate}). DAS combines target-attribute
  change with the highest preservation of non-target attributes and visually inferred entity identity in each
  type. This provides evidence that attribute-specific causal control is accessible through a learned subspace of
  the model's representation, although its extent varies  across entity types.

  \paragraph{Attribute structure is distributed.} DBM is trained on the same interventions as DAS but must select among the residual stream's dimensions rather than learn a rotation of it. DBM reaches a comparable cause (51.2 against 55.6) but substantially lower isolation (66.2 against 90.9) and identity (61.9 against 94.1), and its isolation falls below that of DAS on every entity type (Table~\ref{tab:aggregate}). If the structure supporting selective control were carried by a small set of dimensions, a method that selects dimensions directly should approach DAS. The gap therefore indicates that this structure is distributed across dimensions rather than aligned with the coordinate basis. This is consistent with the residual stream having no privileged basis \citep{elhage2021mathematical} and with features represented in superposition, which need not align with individual dimensions \citep{elhage2022toy}. PCA and SAE, whose decompositions are fixed before the intervention objective is applied, reach markedly lower cause (29.2 and 17.8), indicating that the attribute is also not carried by directions of high variance or by learned dictionary features.

\paragraph{Selective control emerges at intermediate depth.} As shown in Figure~\ref{fig:layer-wise} full-state patching achieves high cause at shallow layers, but with low isolation and identity (for brands at layer 0: cause 64.3, isolation 33.2, identity 26.2; Table~\ref{tab:layerwise-brands}), so it replaces the entity rather than editing one of its attributes. DAS shows a different profile. Its isolation and identity remain comparatively high across layers, while its cause rises through the early layers, peaks at intermediate depth and declines thereafter, placing its best layer between layers 12 and 18 for every entity type (Appendix~\ref{app:layerwise-results}). Causal influence over the answer is therefore available from the earliest layers, while selective control of a single attribute appears only at intermediate depth. Section~\ref{sec:enrichment} relates this profile to when attributes are written into the representation.

\section{Attribute Enrichment and Selective Control}
\label{sec:enrichment}

Selective control of a single attribute appears only at intermediate depth, even though causal influence over the answer is present from the earliest layers. We hypothesize that selective control depends on the attribute being sufficiently enriched, that is, on the representation carrying enough of it to be edited. A disentanglement score alone cannot test this, because a low score may mean the attribute is absent or that it is present but not separable. We therefore measure enrichment independently of the disentanglement intervention and ask whether substantial disentanglement is ever attained when enrichment is low.

\subsection{Method and Experimental Setup}

\begin{figure}[t]
\centering
\includegraphics[width=0.9\columnwidth]{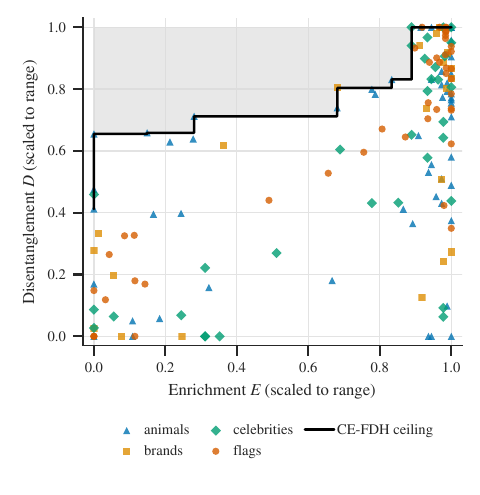}
\caption{Disentanglement D against enrichment E for each attribute and layer. The ceiling (step line) marks the highest D observed at each level of E, and the shaded region above it is empty (d = 0.25).}
\label{fig:necessity}
\end{figure}

If enrichment matters for selective control, high D (disentanglement) should be rare at low E (enrichment), and the upper left of the E–D plane (Figure~\ref{fig:necessity}) should be sparsely populated. Necessary Condition Analysis (NCA) \citep{dul2016necessary} was developed to examine this kind of pattern. It draws a ceiling over the data, the highest D observed at or below each level of E, and reports the share of the observed range that lies empty above it as the effect size d (d < 0.1 small, 0.1 to 0.3 medium, above 0.3 large). Significance is assessed by permutation tests. NCA is observational and does not establish that enrichment causes disentanglement; the ceiling shows how much enrichment each level of D is accompanied by in the data.

We analyse 14 attributes across four entity types (flags, brands, animals, celebrities), omitting the two year attributes (brand founding year, celebrity birth year) on which DAS performs poorly. Layer $\ell$ denotes the hidden state after $\ell$ transformer blocks ($\ell = 0$ is the embedding output), and E and D are measured at the same layers $\ell \in \{2, 4, \dots, 22\}$. Each attribute–layer pair gives one point $(E_i, D_i)$, 154 in total.

Enrichment E follows the activation-patching experiment of \citet{cohen2025performance}. For a layer $\ell$, the hidden states of all image tokens at layer $\ell$ are copied into every later layer up to a fixed late layer, which effectively freezes them, while the other positions compute as usual. If the attribute is already present in the image tokens at $\ell$, accuracy stays close to that of the unfrozen model; if not, it falls. E is this accuracy, the fraction of answers containing the gold value, and it is measured without any DAS intervention. Disentanglement D is the DAS score of Section~\ref{sec:metrics}, the geometric mean of cause, isolation, and identity accuracy. Both E and D are min-max scaled within each attribute so that attributes with different baselines are comparable.
We fit the CE-FDH ceiling to the points and test d with permutation tests that shuffle D within each attribute and, more strictly, shift it circularly along the layers (10,000 permutations each)

\subsection{Results}

\paragraph{Selective control requires enrichment.} Figure~\ref{fig:necessity} plots enrichment against disentanglement across all 154 points, alongside the NCA ceiling. The effect size is d = 0.25, a medium effect unlikely by chance (p < 0.001 in both permutation tests). Strong disentanglement is absent at low enrichment. None of the 43 points with $E < 0.5$ reaches $D = 0.8$, versus roughly 15 expected under independence, while $D \geq 0.9$ occurs only when $E \geq 0.89$. Yet many highly enriched points show low disentanglement, suggesting enrichment is necessary but insufficient for selective control.

The same holds within each attribute. Disentanglement peaks only once enrichment has saturated: at each attribute's peak layer, E is already within about 10\% of its maximum. Selective control thus depends on the attribute being sufficiently enriched. However, we find no fixed offset between enrichment and disentanglement.

\section{Do Visual and Textual Entities Share Attribute Subspaces?}
\label{sec:cross-modal}

The preceding sections characterise how recalled attributes are organised at the entity's image token positions. We now ask whether the subspace supporting an attribute there is shared with the one supporting the same attribute when the entity is named in text. We train DAS separately in each modality and interchange the learned subspaces, since a subspace learned in one pathway should retain its effect in the other if the two rely on common components.
\paragraph{Text stimuli and entity sets.} We construct text counterparts of the VADIS prompts by replacing the image with the entity's name, leaving the rest of the prompt unchanged, and intervene at the last token of the entity. However, text DAS overfits at the entity counts used for images. We hypothesise that this reflects the intervention site: an image-side rotation is trained over several entity token positions per prompt, whereas a text-side rotation is trained on a single position, which constrains it less per example. We therefore restrict the comparison to four attributes whose entity sets can be expanded with entities the model answers correctly in text. Image DAS remains on the original entity sets, which are bounded by the model's accuracy on images. As in VADIS, test entities are held out from training.

\begin{figure}[t]
\centering
\includegraphics[width=0.8\columnwidth]{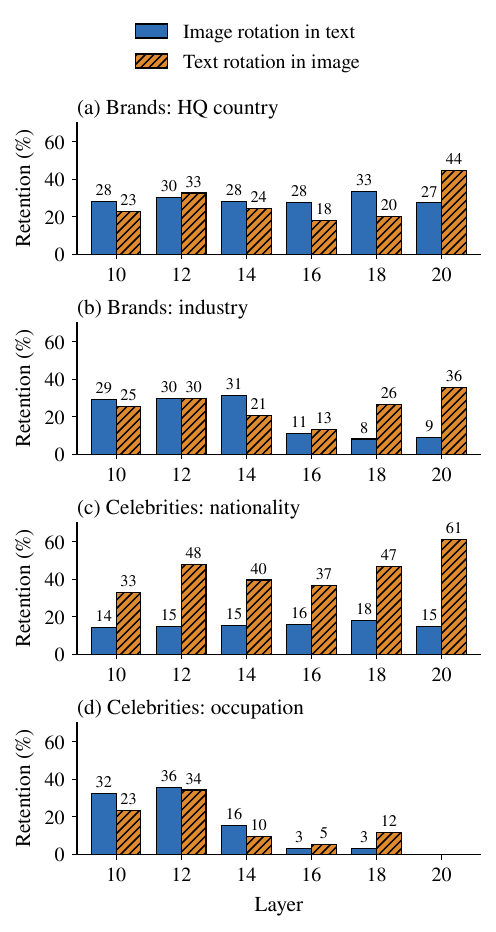}
\caption{Results from our experiment in Section~\ref{sec:cross-modal}. Each graph depicts cross-modal retention of DAS across intermediate layers for an attribute. }
\label{fig:cross-modal}
\end{figure}

\paragraph{Transplant protocol.} For the image pathway we reuse the DAS rotations trained for VADIS, and we train text rotations of the same rank ($K=512$) for each attribute and layer. Both act on the residual stream, so a rotation learned over the image entity tokens can be applied at the last token of the name, and vice versa. We apply each rotation at the same layer in the other pathway and evaluate it on that pathway's test set. Text DAS, like image DAS, peaks at intermediate depth (Appendix~\ref{app:text-das}), so we restrict the comparison to layers 10 to 20 in steps of two, excluding any layer at which native cause falls below 25\%.

 \paragraph{Metric.} Isolation remains at or above its native level under every transplant. We therefore measure retention on cause alone, as the fraction of the receiving pathway's native cause that the transplanted rotation recovers above a random rotation of the same rank:
\[
R = \frac{C_{\text{transfer}} - C_{\text{random}}}{C_{\text{native}} - C_{\text{random}}}.
\]
All three terms are measured in the receiving pathway at the same layer.

\paragraph{Results.} Transplanted rotations retain on average 24\% of the receiving pathway's native cause above the random baseline (range 3--61\%; Figure~\ref{fig:cross-modal}). Transfer exceeds the random baseline for every attribute in both directions, yet never approaches native performance. The extent of transfer also differs across attributes: headquarters country and nationality transfer consistently, whereas for occupation retention falls to 3--12\% at layers 16 and 18, although both pathways control the attribute natively there (native cause 36--43). Together, these results indicate that the subspaces supporting attribute control are partly shared between image and text inputs. The shortfall from native performance may reflect modality-specific structure, but it may also arise from differences between the two pathways, which are trained on different entity sets and intervene at different sites.

\section{Related Work}
\label{sec:related}

Knowledge-intensive visual question answering requires identifying an entity from an image and retrieving facts absent from it \citep{chen2023infoseek,mensink2023encyclopedic}. Factual recall is weaker when the entity is shown visually rather than named in text \citep{ashok2025factual}. PopVQA separates entity identification from factual extraction through visual-state cross-patching \citep{cohen2025popvqa}; Too Late to Recall shows that visual identification must occur early enough to engage the language backbone's recall pathway \citep{venhoff2025toolate}. Text-side studies locate factual associations and track the enrichment of subject representations with attribute information \citep{meng2022rome,geva2023dissecting}. These works establish access and timing, leaving open how multiple facts about one visually identified entity are organised.

Causal VLM studies patch hidden states, use semantic image counterfactuals, and trace information across visual and language components \citep{palit2023visionlanguage,golovanevsky2025notice,basu2024information}. Layer-wise analyses characterize visual-state interpretation and the components recruited by visual and textual tasks \citep{neo2025visualprocessing,nikankin2025sametask}. V-SEAM intervenes on visual objects, attributes, and relations and modulates implicated attention heads \citep{wang2025vseam}; LENS uses local low-rank residual geometry for causal steering \citep{kachko2026lens}. Multimodal knowledge editing measures target success and locality across inputs \citep{cheng2023mmedit,li2024mike}. These studies establish causal influence or controlled updates, but do not jointly test preservation of other recalled facts and visually inferred identity during factual-attribute transfer.

RAVEL tests whether an intervention can transfer one attribute of a text-named entity while preserving its others, scoring methods on Cause and Isolation \citep{huang2024ravel}. VADIS builds on this formulation for visually presented entities. MIB extends causal-variable evaluation and likewise finds supervised DAS stronger than sparse features and neurons \citep{mueller2025mib}. The compared methods impose different decompositions on potentially polysemantic representations \citep{smolensky1988connectionism,elhage2022toy}: linear erasure identifies predictive subspaces \citep{ravfogel2020nullitout,ravfogel2022lace,belrose2023leace}, differentiable masking selects coordinates \citep{decao2020masking}, sparse autoencoders learn feature dictionaries \citep{bricken2023monosemanticity,cunningham2024sae,pach2025sae}, and DAS learns a rotated subspace through interchange interventions \citep{geiger2021causal,geiger2023das}. 

Semantically matched image and text inputs can converge toward a shared space that supports cross-modal interventions \citep{wu2025semantichub}, yet sparse features remain largely modality-dominant \citep{papadimitriou2025linear}, and visual and textual circuits differ despite interchangeable query and generation subcircuits \citep{nikankin2025sametask}. Representational similarity and functional interchangeability therefore need not coincide, so we test interchangeability directly by transplanting attribute subspaces between modalities.

\section{Conclusion}
\label{sec:discussion}
In this work, we study how vision-language models organise the factual attributes they recall about visually presented entities. We introduce VADIS, a diagnostic benchmark for selective attribute control, and find that DAS achieves the strongest, though partial, control, indicating that these attributes are carried in distributed structure accessible through a rotated subspace. A necessary condition analysis shows that this control emerges at intermediate depth only once the attribute has been enriched into the representation. Finally, subspaces learned for visual and textual entities transfer partially between the two modalities, indicating that this structure is partly shared across modalities. Together, these results offer insight into how VLMs internally organise recalled factual attributes, and establish that selective control is feasible, laying the groundwork for inference-time interventions that offer fine-grained control over the knowledge VLMs recall.

% In this work, we study how vision-language models organise the factual attributes they recall about visually presented entities. We introduce VADIS, a diagnostic benchmark for selective attribute control, and find that DAS achieves such control to a substantial degree, indicating that these attributes are encoded in a distributed structure accessible through a rotated subspace. An analysis of the necessary conditions shows that this control emerges at intermediate depths, only once the attribute has been enriched in the representation. Finally, subspaces learned for visual and textual entities exhibit partial transfer across modalities, indicating that this structure is partly shared. Together, these results show that the knowledge a VLM recalls about what it sees is organised in a way that allows fine-grained intervention at inference time. This represents a step from measuring what VLMs know towards inspecting and correcting that knowledge.

\section{Limitations}
\label{sec:limitations}

The size of VADIS is bounded by the model's factual accuracy, which limits the number of entities available for each type. We therefore do not hold out a validation split, and instead report each method at the layer with its highest test score, applying the same procedure to every method. The intervention sites for image and text inputs are also fixed in advance, and other positions may support stronger control; we leave this search to future work.

Several analyses are further restricted by compute. Cross-validation would remove the need to select layers on test scores, but was not feasible. VADIS results are reported mainly on Qwen2.5-VL, with a subset of experiments on InternVL to assess generalisation, and the enrichment and cross-modal analyses are performed only on Qwen2.5-VL.

\subsection*{AI use statement}
% REQUIRED. Does not count toward the page limit. Max 1 page.

AI assistants were used for drafting and revising text, literature search and citation checking, and coding support. The research questions, experimental design, experiments, and results are the authors' own, and all AI-assisted content was reviewed and verified by the authors.

\subsection*{Ethical considerations}
% Recommended. Does not count toward the page limit.

All data in VADIS come from openly licensed sources: attribute values from Wikidata (CC0) and images from Wikimedia Commons. VADIS assesses whether interpretability methods can selectively control the factual attributes a VLM recalls about visually presented entities. Such control could help audit or correct model behaviour, but the same methods could also be used to make a model report false facts about real entities. These methods should therefore be studied and applied responsibly.

\subsection*{Reproducibility statement}
% Recommended. Does not count toward the page limit.
The VADIS benchmark, including the rendered images, together with all code for training and evaluating interventions, is provided in the supplementary material and will be publicly released upon publication.

\bibliography{references}

\appendix
\twocolumn
\section{Benchmark details}
\label{app:benchmark-details}

\begin{table*}[tp]
\centering
\footnotesize
\setlength{\tabcolsep}{3pt}
\renewcommand{\arraystretch}{1.0}
\begin{tabular}{@{}>{\raggedright\arraybackslash}p{0.11\textwidth} r >{\raggedright\arraybackslash}p{0.20\textwidth} >{\raggedright\arraybackslash}p{0.57\textwidth}@{}}
\toprule
\textbf{Attributes} & $|A_E|$ & \textbf{Sample Values} & \textbf{Sample Prompts} \\
\midrule
\multicolumn{4}{@{}l}{\textbf{Animals} \; (100 species)} \\
Native continent & 7 & North America, Africa, Europe, South America, Asia &
  \texttt{Q: Which continent is the animal in this image native to?} \texttt{A: The native continent is} \\
Primary habitat & 6 & forest, grassland, freshwater, ocean, mountain &
  \texttt{Q: What is the primary habitat of the animal in this image?} \texttt{A: The primary habitat is} \\
Taxonomic class & 6 & mammal, bird, reptile, fish, insect &
  \texttt{Q: What taxonomic class does the animal in this image belong to?} \texttt{A: The taxonomic class is} \\
Reproduction & 2 & live birth, eggs &
  \texttt{Q: How does the animal in this image reproduce?} \texttt{A: The reproductive mode is} \\
Body covering & 5 & fur, feathers, scales, smooth skin, exoskeleton &
  \texttt{Q: What covers the body of the animal in this image?} \texttt{A: The body covering is} \\
\midrule
\multicolumn{4}{@{}l}{\textbf{Brands} \; (128 logos)} \\
HQ country & 18 & united states, japan, germany, united kingdom, france &
  \texttt{Q: In which country is the company whose logo is shown in this image headquartered?} \texttt{A: The company is headquartered in} \\
Founded year & 93 & 1927, 1982, 1996, 2005, 1937 &
  \texttt{Q: In what year was the company whose logo is shown in this image founded?} \texttt{A: It was founded in} \\
Industry & 12 & media \& entertainment, automotive, technology, electronics, food \& beverage &
  \texttt{Q: Chevron operates in the Energy sector. \ldots\ Which sector does the company whose logo is shown in this image operate in?} \texttt{A: This company operates in the} \\
\midrule
\multicolumn{4}{@{}l}{\textbf{Celebrities} \; (84 people)} \\
Nationality & 33 & united states, united kingdom, india, france, germany &
  \texttt{Q: Which country is the person in this image from?} \texttt{A: The person in this image is from} \\
Occupation & 8 & politician, scientist, musician, writer, athlete &
  \texttt{Q: This person is an athlete. \ldots\ Which of these professions is the person in this image?} \texttt{A: The person's profession is} \\
Birth year & 62 & 1942, 1954, 1940, 1945, 1961 &
  \texttt{Q: In which year was the person in this image born?} \texttt{A: The person was born in} \\
Native language & 24 & english, spanish, german, french, portuguese &
  \texttt{Q: What is the native language of the person in this image?} \texttt{A: The native language of the person in this image is} \\
\midrule
\multicolumn{4}{@{}l}{\textbf{Flags} \; (84 countries)} \\
Capital & 84 & Kabul, Tirana, Yerevan, Luanda, Buenos Aires &
  \texttt{Q: What is the capital city of the country in this image?} \texttt{A: The capital city is} \\
Currency & 75 & EUR, AFN, ALL, AMD, AOA &
  \texttt{Q: Canada's currency code is CAD. \ldots\ What is the 3-letter ISO 4217 currency code of the country in this image?} \texttt{A: The currency code is} \\
Language & 43 & Arabic, Spanish, English, Portuguese, French &
  \texttt{Q: Name an official language of the country in this image.} \texttt{A: One official language is} \\
Calling code & 84 & 93, 355, 374, 244, 54 &
  \texttt{Q: What is the international calling code of the country in this image?} \texttt{A: The calling code is +} \\
\bottomrule
\end{tabular}
\caption{Attributes in our dataset. $|A_E|$ is the number of unique attribute values over the entities of each component. Each prompt is a question asked about an entity image (the animal photo, brand logo, face, or flag), followed by the answer prefill; answer-format instructions are omitted and few-shot examples are abbreviated with ``\ldots''.}
\label{tab:dataset-details}
\end{table*}

\subsection{Dataset details and train/test splits}

For each attribute, we construct five to six prompt templates that vary the question wording without naming the depicted entity. Each template includes a short answer prefix to standardize response (Table~\ref{tab:dataset-details}). We partition entities into disjoint training and test sets and construct base–source intervention pairs within each partition, ensuring that neither entity in a test pair appears during training. However, prompt templates are shared across splits, so evaluation measures generalization to unseen entities. We do not hold out a separate validation set, as the entities satisfying all three conditions are too few to split further. Instead, we report complete layer-wise profiles for every method (Appendix~\ref{app:layerwise-results}). The scores in Table~\ref{tab:aggregate} are taken at each method's best test layer; this gives an optimistic estimate, but the same procedure is applied to every method.

\begin{table*}[tp]
\centering
\footnotesize
\setlength{\tabcolsep}{4pt}
\begin{tabular}{@{}l rrr rrr@{}}
\toprule
 & \multicolumn{3}{c}{\textbf{Train rows}} & \multicolumn{3}{c}{\textbf{Test rows}} \\
\cmidrule(lr){2-4}\cmidrule(lr){5-7}
\textbf{Attribute} & Cause & Iso & Total & Cause & Iso & Total \\
\midrule
\multicolumn{7}{@{}l}{\textbf{Animals} \; (80 train / 20 test entities; 380 identity test pairs)} \\
\quad \texttt{native\_continent} & 31\,836 & 24\,009 & 55\,845 & 1\,824 & 6\,420 & 8\,244 \\
\quad \texttt{primary\_habitat} & 27\,684 & 20\,968 & 48\,652 & 1\,812 & 6\,432 & 8\,244 \\
\quad \texttt{taxonomic\_class} & 24\,768 & 18\,904 & 43\,672 & 1\,776 & 6\,468 & 8\,244 \\
\quad \texttt{reproduction} & 18\,900 & 14\,753 & 33\,653 & 1\,152 & 7\,092 & 8\,244 \\
\quad \texttt{body\_covering} & 27\,204 & 20\,667 & 47\,871 & 1\,680 & 6\,564 & 8\,244 \\
\midrule
\multicolumn{7}{@{}l}{\textbf{Brands} \; (90 train / 38 test entities; 1\,406 identity test pairs)} \\
\quad \texttt{hq\_country} & 17\,110 & 8\,556 & 25\,666 & 3\,000 & 5\,335 & 8\,335 \\
\quad \texttt{founded\_year} & 17\,110 & 8\,556 & 25\,666 & 3\,000 & 4\,610 & 7\,610 \\
\quad \texttt{industry} & 17\,110 & 8\,556 & 25\,666 & 3\,000 & 5\,190 & 8\,190 \\
\midrule
\multicolumn{7}{@{}l}{\textbf{Celebrities} \; (59 train / 25 test entities; 600 identity test pairs)} \\
\quad \texttt{nationality} & 18\,972 & 14\,229 & 33\,201 & 3\,240 & 7\,888 & 11\,128 \\
\quad \texttt{occupation} & 14\,020 & 10\,515 & 24\,535 & 2\,140 & 6\,708 & 8\,848 \\
\quad \texttt{birth\_year} & 20\,388 & 15\,291 & 35\,679 & 3\,588 & 8\,116 & 11\,704 \\
\quad \texttt{native\_language} & 16\,044 & 12\,033 & 28\,077 & 2\,760 & 7\,058 & 9\,818 \\
\midrule
\multicolumn{7}{@{}l}{\textbf{Flags} \; (59 train / 25 test entities; 600 identity test pairs)} \\
\quad \texttt{capital} & 20\,532 & 15\,399 & 35\,931 & 3\,600 & 10\,452 & 14\,052 \\
\quad \texttt{currency} & 20\,280 & 15\,045 & 35\,325 & 3\,564 & 10\,488 & 14\,052 \\
\quad \texttt{language} & 18\,828 & 13\,983 & 32\,811 & 3\,288 & 10\,764 & 14\,052 \\
\quad \texttt{calling\_code} & 20\,532 & 15\,398 & 35\,930 & 3\,600 & 10\,452 & 14\,052 \\
\bottomrule
\end{tabular}
\caption{Train/test split sizes of the benchmark before any model-specific pruning. Entities are split disjointly between train and test. Cause rows query the targeted attribute; iso rows query another attribute of the same entity. Identity pairs are all ordered (base, source) pairs of test entities, i.e.\ $n(n-1)$ for $n$ test entities.}
\label{tab:split-sizes}
\end{table*}

The counts above are the raw tuples. For each model we first run every (entity, attribute, template) prompt without intervention and keep only the rows whose answer the model can actually read off: a cause row is kept if the model answers correctly for its source entity, and an iso row if it answers correctly for its base entity. Identity pairs are kept only if the model recognises both the base and the source entity without intervention.

\subsection{Evaluation Metrics}
\label{app:eval-metrics}

For a target attribute $A^*$, let $\mathcal{R}_{\text{cause}}$ and $\mathcal{R}_{\text{iso}}$ be the cause and isolation rows defined in Section~\ref{sec:task-definition}. Write $\hat{A}(r)$ for the model's post-intervention answer and $A_b(r)$, $A_s(r)$ for the base and source values on row $r$.

\paragraph{Cause.}
Cause measures successful transfer of the target attribute:

\begin{equation}
\mathrm{Cause}
=
\frac{1}{|\mathcal{R}_{\text{cause}}|}
\sum_{r \in \mathcal{R}_{\text{cause}}}
\mathbf{1}\!\left[\hat{A}(r)=A_s(r)\right].
\end{equation}

\paragraph{Isolation.}
For each non-target attribute $A$, let $\mathcal{R}_{\text{iso}}^A$ contain its isolation rows. Iso averages preservation accuracy across these attributes:

\begin{equation}
\begin{aligned}
&\mathrm{Iso}\\
&=\!
\frac{1}{|\mathcal{A}|-1}
\sum_{A \in \mathcal{A}\setminus\{A^*\}}
\frac{
\sum_{r \in \mathcal{R}_{\text{iso}}^A}
\mathbf{1}\!\left[\hat{A}(r)=A_b(r)\right]
}{
|\mathcal{R}_{\text{iso}}^A|
}.
\end{aligned}
\end{equation}

\paragraph{Identity.}
Let $\mathcal{R}_{\text{id}}$ denote the held-out identity evaluation rows, $\hat{E}(r)$ the predicted entity, and $b(r)$ the base entity. Identity measures preservation of the base entity:

\begin{equation}
\mathrm{Identity}
=
\frac{1}{|\mathcal{R}_{\text{id}}|}
\sum_{r \in \mathcal{R}_{\text{id}}}
\mathbf{1}\!\left[\hat{E}(r)=b(r)\right].
\end{equation}

Here, $\mathbf{1}[\cdot]$ denotes the indicator function, with answers matched according to the benchmark's scoring rules.

\paragraph{Disentanglement.}
The three metrics are combined using their geometric mean:

\begin{equation}
\mathrm{Disentanglement}
=
\left(
\mathrm{Cause}\cdot
\mathrm{Iso}\cdot
\mathrm{Identity}
\right)^{1/3}.
\end{equation}

\section{Intervention Experiment and Results}
\label{app:layerwise}

\subsection{Intervention methods}
\label{app:method-def}

Throughout, $h_b$ and $h_s$ denote the base and source residual
states at the intervention site, respectively, and $h_b'$ denotes
the intervened base state. $A$ denotes the target attribute,
$\odot$ denotes elementwise multiplication, and $1$ in mask
expressions denotes an all-ones vector of the appropriate dimension.
\subsubsection{Full-state activation patching}
\label{sec:method-full-state}

Full-state activation patching has no learned parameters. It replaces
the complete base residual state with the corresponding source state:

\begin{equation}
h_b' = h_s.
\end{equation}

Because it is not attribute-specific, this baseline measures broad
state transfer rather than selective factual-attribute transfer.

\subsubsection{Principal component analysis}
\label{sec:method-pca}

PCA fits an orthogonal basis $U$ and mean $\mu$ to training
activations without attribute supervision. We then train
$L_1$-regularized linear classifiers on training-entity attribute
labels and select components that make the target attribute decodable
while limiting non-target decodability. These selection quantities
are predictive proxies, not benchmark Cause and Isolation, and no
intervention outcome is used during fitting.

Let $m_A$ select the components assigned to attribute $A$. PCA
projects both states into the component basis, swaps the selected
coordinates, and projects back:

\begin{equation}
\begin{aligned}
z_b &= U^{\top}(h_b-\mu),\\
z_s &= U^{\top}(h_s-\mu),\\
z' &= (1-m_A)\odot z_b + m_A\odot z_s,\\
h_b' &= \mu + Uz'.
\end{aligned}
\end{equation}

Here, $m_A$ is a binary component-selection mask, $z_b$ and $z_s$
are the base and source component coordinates, and $z'$ contains
the coordinates after interchange.

\subsubsection{Sparse autoencoder}
\label{sec:method-sae}

The SAE learns an encoder $f_{\mathrm{enc}}$ and decoder
$f_{\mathrm{dec}}$ from training activations. Its dictionary is
trained without attribute labels by balancing reconstruction quality
and latent sparsity:

\begin{equation}
\begin{aligned}
\mathcal{L}_{\mathrm{SAE}} ={}&
\lVert h - f_{\mathrm{dec}}(f_{\mathrm{enc}}(h)) \rVert_2^2\\
&+ \beta \lVert f_{\mathrm{enc}}(h) \rVert_1.
\end{aligned}
\end{equation}

Here, $h$ denotes a training residual state and $\beta$ controls
the strength of the latent sparsity penalty. The norms
$\lVert \cdot \rVert_2$ and $\lVert \cdot \rVert_1$ denote the
Euclidean and $L_1$ norms, respectively.

We then select attribute latents using the same supervised predictive
procedure as PCA. No VLM intervention outcome is used to train the
dictionary or select the latents. With $z_b = f_{\mathrm{enc}}(h_b)$
and $z_s = f_{\mathrm{enc}}(h_s)$, the intervention is

\begin{equation}
\begin{aligned}
z' &= (1-m_A)\odot z_b + m_A\odot z_s,\\
h_b' &= f_{\mathrm{dec}}(z').
\end{aligned}
\end{equation}

Here, $m_A$ is the binary mask selecting SAE latents assigned to
attribute $A$, and $z'$ is the latent vector after interchange.

Unlike the other methods, the SAE can also change the state through
reconstruction error.

\subsubsection{Relaxed linear adversarial probe}
\label{sec:method-rlap}

RLAP uses R-LACE \citep{ravfogel2022lace} to learn a rank-$k$
attribute subspace with orthonormal row basis $W_A$. It is trained on
cached activations and target-attribute labels. A linear classifier
attempts to predict the attribute after the subspace has been removed,
while $W_A$ is optimized to suppress that predictability:

\begin{equation}
\min_{W_A} \max_{\theta} \;
\ell_{\mathrm{cls}}\!\left(\theta;\, h - W_A^{\top}W_A h\right).
\end{equation}

Here, $k$ is the dimension of the attribute subspace, $\theta$
denotes the linear classifier parameters, and $\ell_{\mathrm{cls}}$
denotes the classification objective for predicting the target
attribute from the modified activation.

At evaluation, the component in this subspace is transferred from
source to base:

\begin{equation}
h_b' = h_b + W_A^{\top}W_A\left(h_s - h_b\right).
\end{equation}

RLAP does not use non-target labels or VLM intervention outcomes
during training.

\subsubsection{Differential binary masking}
\label{sec:method-dbm}

DBM \citep{decao2020masking} learns an axis-aligned soft mask over the
original residual dimensions. For mask logits $\alpha_A$ and
temperature $\tau$,

\begin{equation}
m_A = \sigma(\alpha_A/\tau).
\end{equation}

Here, $\sigma$ denotes the elementwise logistic sigmoid, and
$m_A$ is the resulting soft mask over residual dimensions.

The mask is trained through the frozen VLM. Cause tuples require the
target attribute to take the source value, while Isolation tuples
require a non-target attribute to retain the base value. With
$\mathcal{L}_C$ and $\mathcal{L}_I$ denoting their teacher-forced
cross-entropy losses, we optimize

\begin{equation}
\mathcal{L}_{\mathrm{DBM}} =
\mathcal{L}_C + \lambda_I \mathcal{L}_I
+ \lambda_S \lVert \alpha_A \rVert_1,
\end{equation}

where $\lambda_S \lVert \alpha_A \rVert_1$ encourages a sparse mask.
Here, $\lambda_I$ weights the Isolation loss and $\lambda_S$
weights the mask-logit regularization term.

Identity is evaluated only after training and is not part of this
objective. Because the mask acts in the original residual basis, DBM
cannot rotate a distributed attribute into a new coordinate system.
This joint Cause--Isolation objective is $M_{\mathrm{DBM}}$ in RAVEL;
we use ``DBM'' as shorthand for the multitask variant throughout.

\subsubsection{Distributed Alignment Search}
\label{sec:method-das}

DAS \citep{geiger2023das} learns a rank-$k$ rotated subspace with
orthonormal row basis $W_A$. The projector onto the learned attribute
subspace is

\begin{equation}
\Pi_A = W_A^{\top}W_A.
\end{equation}

We train $W_A$ through the frozen VLM using the same Cause and
Isolation tuples as DBM:

\begin{equation}
\mathcal{L}_{\mathrm{DAS}} = \mathcal{L}_C + \lambda_I \mathcal{L}_I.
\end{equation}

The learned subspace is then interchanged as

\begin{equation}
h_b' = h_b + \Pi_A\left(h_s - h_b\right).
\end{equation}

The rotation allows the feature to be distributed across the original
residual dimensions. Identity is not a training signal. Because we
optimize both Cause and Isolation, this is the multitask DAS objective
introduced as $M_{\mathrm{DAS}}$ in RAVEL; we use ``DAS'' as shorthand
for this variant throughout.

\subsection{Experimental Details}
\label{app:experimental-details}

Systematic hyperparameter sweeps for every method were infeasible within our compute budget. We instead explored a small number of configurations for each method and used the optimum found for each. Due to the same compute constraint, all methods are trained with a single seed per configuration and only at even layers. All experiments were conducted with around 1200 GPU hours on Nvidia RTX4090s and A40s.

\paragraph{DAS.}
We train a distributed alignment search (DAS) intervention at a single decoder layer, learning a semi-orthogonal projection $R \in \mathbb{R}^{D\times K}$ with subspace dimension $K{=}512$ (a rank-512 subspace of the $D$-dimensional residual stream). The swap is applied only at the entity-image token positions (\texttt{entity\_ring1}). The rotation is trained with Adam (learning rate $10^{-3}$, linear schedule with 10\% warmup) for one epoch on the pruned training tuples, using cross-entropy on the gold answer tokens under teacher forcing. The effective batch size is 72 (micro-batch 9 $\times$ 8 gradient-accumulation steps). We train one rotation per layer, per attribute, with seed 42.

\paragraph{DBM.}
Differential Binary Masking learns a sigmoid mask over the raw residual-stream dimensions at the same positions and layers as DAS, in place of DAS's rotation. We use the RAVEL-reported L1 coefficient $\lambda{=}10^{-3}$, a constant temperature of $10^{-2}$ (no annealing), Adam with learning rate $10^{-3}$ and linear decay with 10\% warmup, one epoch, no gradient clipping, and the same effective batch size as DAS. Unlike RAVEL's schedule, our temperature and clipping defaults were chosen because annealing and clipping harmed training on our data. At evaluation the mask is discretised and the selected dimensions are swapped.

\paragraph{PCA.}
For each entity we fit a PCA dictionary on per-position activations at each layer (at the same \texttt{entity\_ring1} positions), so a single token's activation can be encoded, swapped and decoded. Features are chosen with two-step L1-penalised linear-SVM selection (\texttt{SelectFromModel}), once on entity identity (all data, no cross-validation, $C{=}0.1$) and once on the attribute (5-fold stratified cross-validation to choose $C$); selection is run in both orders and the best configuration per layer is kept. The selected components are swapped between base and source and decoded back to the residual stream.

\paragraph{SAE.}
We train one sparse autoencoder per layer with a $4\times$ expansion of the hidden size (14\,336 latents), on a separate image corpus, for 8\,000 steps with batch size 4\,096, learning rate $4\times10^{-4}$ and L1 coefficient 3. Latents are selected by an L1-penalised linear SVM on the training entities, sweeping $C$ until a target number $k$ of latents is reached, with $k{=}2048$, the same size as RLAP's rank, so the two methods are compared at a matched intervention size. The selected latents are swapped in the SAE basis at the \texttt{entity\_ring1} positions and decoded.

\paragraph{RLAP.}
RLAP identifies the feature subspace with R-LACE: a minimax game in which a linear classifier predicts the attribute from the residual $(I - W^\top W)x$ while $W$ ($k \times d$, orthonormal rows) is updated by gradient ascent and retracted to the Stiefel manifold by SVD after every step. We keep $W$ itself as the causal subspace and use it in the same swap intervention as DAS. We use rank $k{=}2048$, 300 iterations with no early stopping ($\epsilon{=}0$), 5 classifier steps per iteration, classifier learning rate $10^{-2}$, $W$ learning rate $0.3$, and 50 warmup steps. We return the best iterate rather than the last, and evaluate on 20\,000 test tuples per attribute and layer.

\paragraph{Common settings.}
All methods are evaluated on the pruned test tuples (rows the model answers correctly without intervention), with the same scorer, across the decoder layers. During evaluation, the VLM decodes greedily for at most 16 new tokens. Cause and iso are scored by a normalised string match. The generation is lower-cased, accent-stripped and whitespace-normalised, and counts as correct if the gold label appears in it as a whole word or phrase. Identity is scored by an LLM judge, which is given the model's generation together with the base and source entity names and labels it as naming the base entity, the source entity, both, or neither.

\subsection{ Layer-wise Results}
\label{app:layerwise-results}
\begin{figure}[H]
\centering
\includegraphics[width=\textwidth,height=0.45\textheight,keepaspectratio]{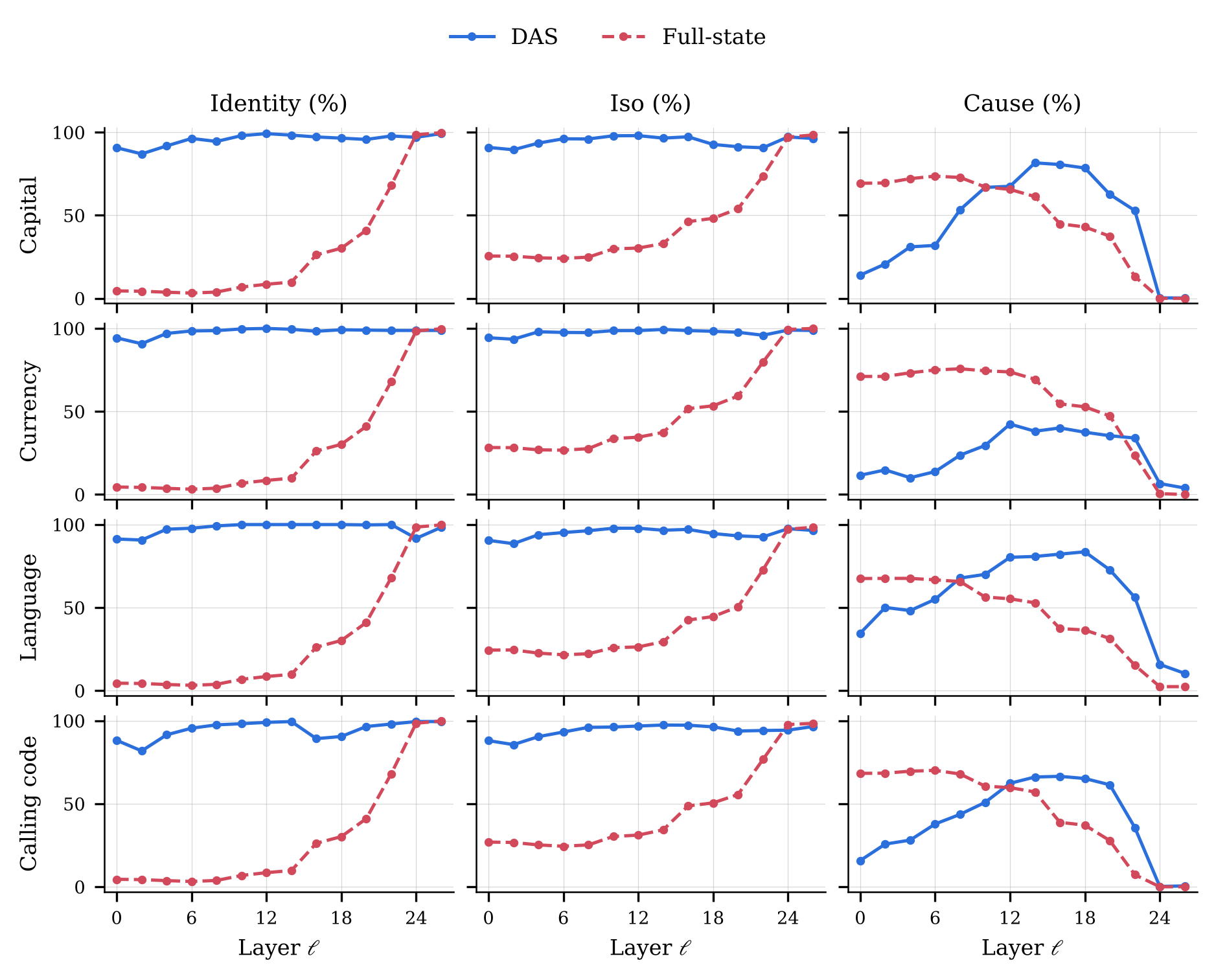}
\caption{Layer-wise Cause, Iso and Disentanglement (\%) of DAS and full-state patching for \textbf{Flags}, one column per target attribute, on entity-disjoint test tuples. All methods are in Table~\ref{tab:layerwise-flags}.}\label{fig:lw-das-fs-flags}
\end{figure}

\begin{figure}[H]
\centering
\includegraphics[width=\textwidth,height=0.45\textheight,keepaspectratio]{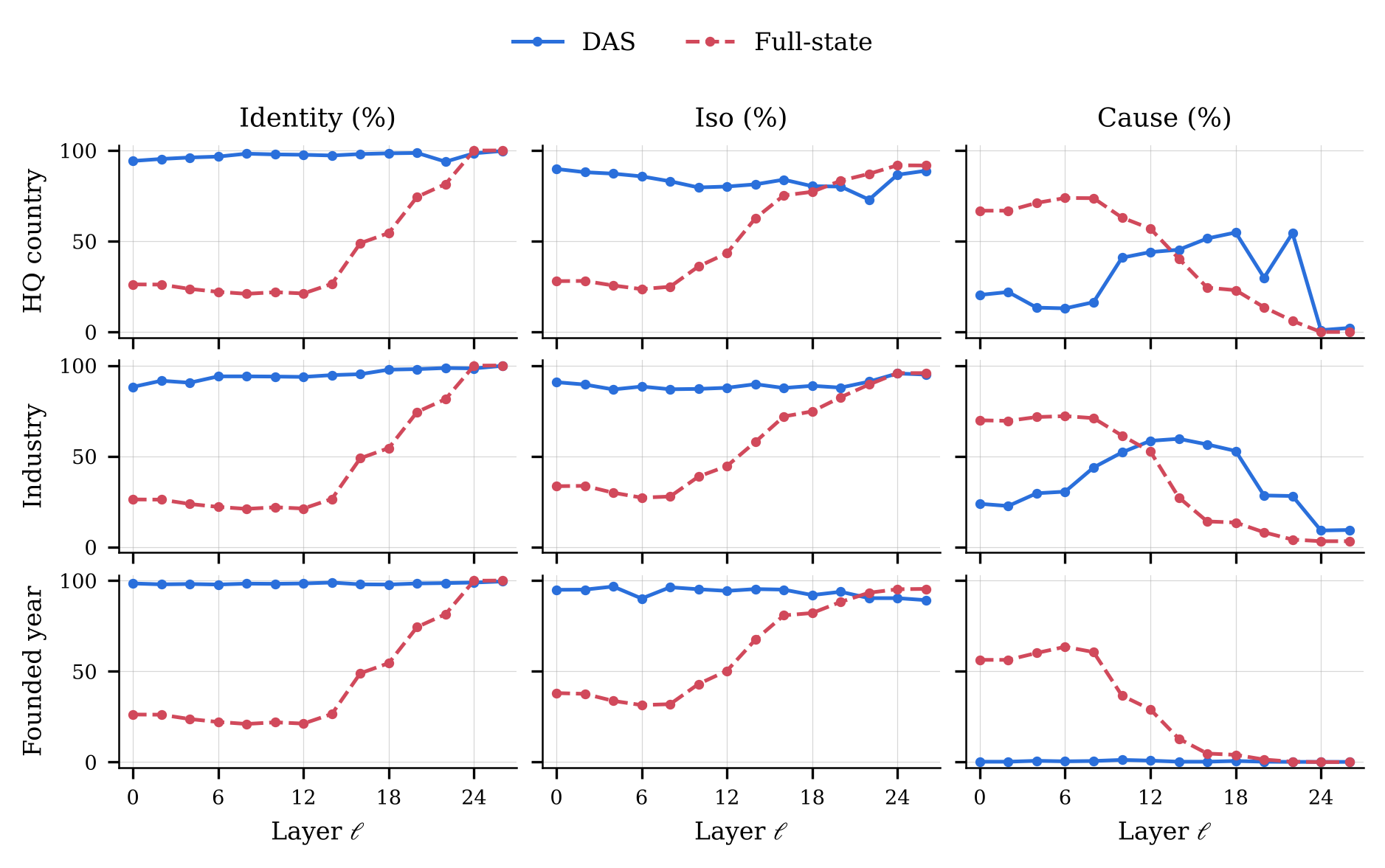}
\caption{As Figure~\ref{fig:lw-das-fs-flags}, for \textbf{Brands}. All methods are in Table~\ref{tab:layerwise-brands}.}\label{fig:lw-das-fs-brands}
\end{figure}

\begin{figure}[H]
\centering
\includegraphics[width=\textwidth,height=0.45\textheight,keepaspectratio]{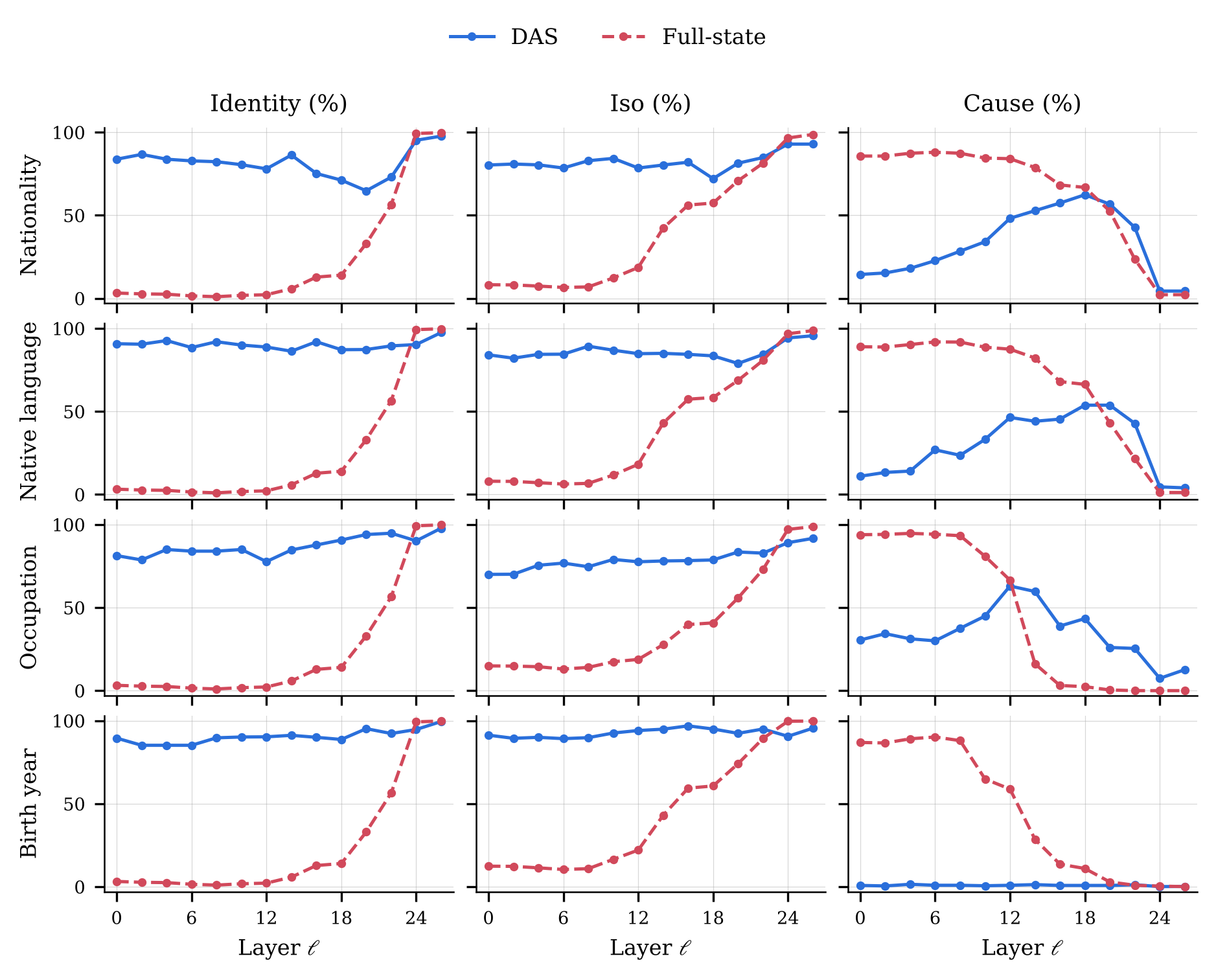}
\caption{As Figure~\ref{fig:lw-das-fs-flags}, for \textbf{Celebrities}. All methods are in Table~\ref{tab:layerwise-celebrities}.}\label{fig:lw-das-fs-celebrities}
\end{figure}

\begin{figure}[H]
\centering
\includegraphics[width=\textwidth,height=0.45\textheight,keepaspectratio]{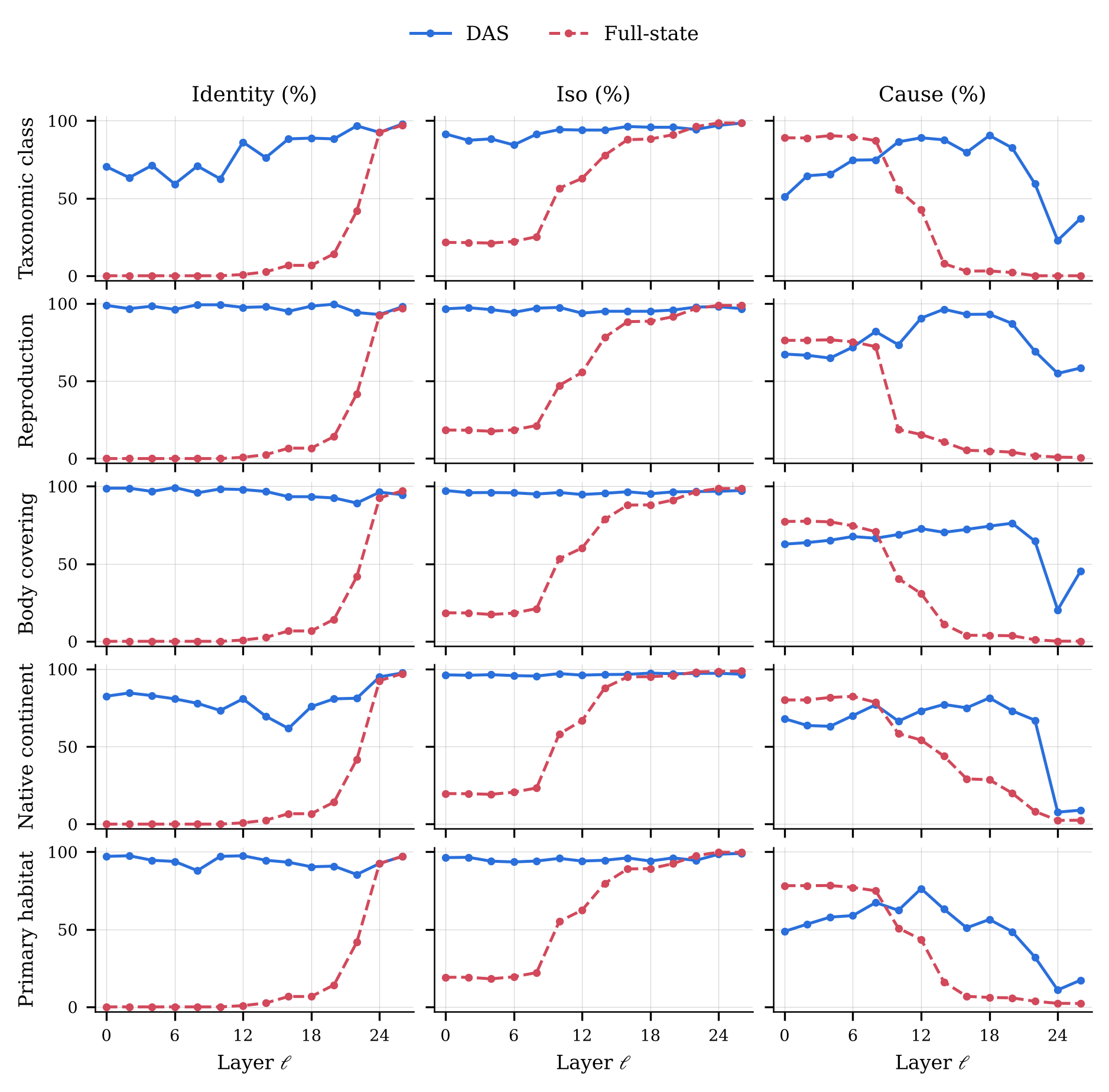}
\caption{As Figure~\ref{fig:lw-das-fs-flags}, for \textbf{Animals}. All methods are in Table~\ref{tab:layerwise-animals}. Full-state Disentanglement is 0 at layers 0--10 because its Identity is 0 there.}\label{fig:lw-das-fs-animals}
\end{figure}

Tables~\ref{tab:layerwise-flags}--\ref{tab:layerwise-animals} give the complete layer-wise profile of every method for every target attribute at the fixed entity site of Section~\ref{sec:methods}, with one table per entity type in four panels: (a) Cause, (b) Iso, (c) Identity and (d) Disentanglement. Each table begins below a figure that plots DAS and the full-state baseline for the same entity type (Figures~\ref{fig:lw-das-fs-flags}--\ref{fig:lw-das-fs-animals}) and continues on the following page. All values are percentages on entity-disjoint test tuples. Cause and Iso follow Section~\ref{sec:task-definition}, with Iso averaged over the non-target attributes of the entity type. Identity is the percentage of intervened generations in which the model still names the base entity, and Disentanglement is the geometric mean of Cause, Iso and Identity.

\paragraph{Extended Results} DAS attains the highest peak Disentanglement of all methods on every non-numeric attribute, and for each of these fourteen attributes its peak lies between layers 12 and 20. The two exceptions are the year-valued attributes, brand founding year and celebrity birth year, for which DAS Cause never exceeds 1.5 at any layer. DBM frequently exceeds DAS on Cause in early layers, but there it fails to preserve the entity: for flag capitals its Cause is 54--62 at layers 0--6 while Identity is at most 10. RLAP shows the same substitution pattern at lower Cause. On celebrities at layers 0--8 it keeps the base entity in only 22--47\% of generations and names the source entity in 46--67\%, so its early-layer Cause largely reflects transferring the entity rather than the attribute. The SAE mostly leaves the entity in place, but its Cause stays below 45 at every layer and below 10 for all flag attributes. Its lower celebrity Identity at layers 0--8 (43--50) coincides with 27--34\% of generations naming neither entity, which matches the reconstruction error noted above. RLAP and SAE reach their highest Cause at or before layer 8 and lose it with depth as Iso rises towards 100. For flags, brands and celebrities, every method, DAS included, loses nearly all Cause at layers 24--26 (DAS at most 15.8), whereas DAS retains part of it for animals (e.g.\ 54.9 for reproduction at layer 24), which is consistent with the enrichment profile in Section~\ref{sec:enrichment}.

\paragraph{Year-valued attributes.} The low Cause on brand founding year and celebrity birth year may partly reflect the exact-match criterion. Compared digit by digit with the source year, DAS outputs tend to agree on the leading digits somewhat more often than the base year would, while the decade and final digits agree at roughly chance level. Most outputs therefore differ from the source in the last two digits, and comparatively few are off by a single digit. One possible explanation is that the subspace carries only a coarse sense of the period, with the remaining digits, which Qwen generates one token at a time, still drawn largely from the base entity. Flag calling codes are also numeric but transfer normally, which suggests the difficulty may lie with precise ordered quantities rather than with numbers as such.

\paragraph{Body covering.} Body covering satisfies the entity-level criterion, but unlike the other attributes it is also visible in the image, which may make it easier to transfer. DAS already achieves relatively high Cause at layer 0 while largely preserving the animal's identity, and retains more Cause at late layers . 
% ============================== FLAGS ==============================
% Full-width multipage results; return to two-column text below.
\onecolumn
{\LWcols
\begin{longtable}{@{\extracolsep{\fill}}llrrrrrrrrrrrrrr@{}}
\LWhead
\endfirsthead
\multicolumn{16}{@{}l}{\small\textit{(continued from previous page)}}\\
\LWhead
\endhead
\midrule
\multicolumn{16}{r@{}}{\small\textit{Continued on next page}}\\
\endfoot
\bottomrule
\caption{Layer-wise results for \textbf{Flags} on entity-disjoint test tuples (\%), one block per target attribute in four panels: (a) Cause, (b) Iso, (c) Identity and (d) Disentanglement. \LWnote{} Bold marks each row's maximum in panels (a) and (d).}\label{tab:layerwise-flags} \\
\endlastfoot
\multicolumn{16}{l}{\textit{(a) Cause $\uparrow$}} \\
\midrule
capital & DAS & 14.0 & 20.7 & 31.0 & 31.9 & 53.4 & 66.8 & 67.5 & \textbf{81.6} & 80.6 & 78.5 & 62.6 & 52.9 & 0.3 & 0.2 \\
 & DBM & 53.9 & 55.7 & 59.5 & 61.6 & 60.6 & 63.8 & 69.1 & 71.8 & 69.9 & \textbf{73.4} & 73.3 & 63.2 & 0.0 & 0.0 \\
 & RLAP & 25.8 & 28.8 & \textbf{30.3} & 29.4 & 24.9 & 25.0 & 20.7 & 14.8 & 11.5 & 6.2 & 4.5 & 0.8 & 0.0 & 0.0 \\
 & SAE & 1.4 & 2.1 & 2.1 & \textbf{2.8} & 0.7 & 0.0 & 1.4 & 0.0 & 0.0 & 0.0 & 0.0 & 0.0 & 0.0 & 0.0 \\
 & PCA & 52.1 & 54.2 & 55.6 & 66.2 & \textbf{71.1} & 64.8 & 59.2 & 58.5 & 42.3 & 40.1 & 38.7 & 11.3 & 0.0 & 0.0 \\
 & Full-state & 69.3 & 69.5 & 72.1 & \textbf{73.6} & 72.8 & 67.1 & 65.6 & 61.3 & 44.9 & 43.0 & 37.4 & 13.2 & 0.0 & 0.0 \\
\addlinespace[2pt]
currency & DAS & 11.6 & 14.8 & 10.1 & 13.8 & 23.7 & 29.5 & \textbf{42.4} & 38.1 & 40.1 & 37.5 & 35.4 & 34.0 & 6.6 & 3.9 \\
 & DBM & 44.5 & 45.7 & 48.2 & 48.4 & 50.9 & 57.9 & 63.0 & 64.2 & 67.9 & 69.3 & \textbf{71.9} & 68.1 & 5.7 & 1.9 \\
 & RLAP & 29.3 & 28.4 & \textbf{32.0} & 23.3 & 28.0 & 20.0 & 18.4 & 12.0 & 7.2 & 6.2 & 7.4 & 2.4 & 0.2 & 0.0 \\
 & SAE & 2.6 & 6.9 & 1.7 & 6.0 & \textbf{7.8} & 0.0 & 0.0 & 0.0 & 0.0 & 0.0 & 0.0 & 0.0 & 0.0 & 0.0 \\
 & PCA & 47.4 & 48.3 & 54.3 & 61.2 & 62.9 & 67.2 & \textbf{68.1} & 61.2 & 42.2 & 35.3 & 36.2 & 14.7 & 0.0 & 0.0 \\
 & Full-state & 71.1 & 71.1 & 73.3 & 75.0 & \textbf{75.7} & 74.5 & 73.8 & 69.4 & 54.6 & 52.8 & 47.3 & 23.4 & 0.5 & 0.0 \\
\addlinespace[2pt]
language & DAS & 34.6 & 50.1 & 48.2 & 55.0 & 67.8 & 70.0 & 80.3 & 80.8 & 82.2 & \textbf{83.6} & 72.7 & 56.2 & 15.8 & 10.4 \\
 & DBM & 48.7 & 48.6 & 48.8 & 47.2 & 47.6 & 48.5 & 58.7 & 59.2 & \textbf{62.0} & 61.8 & 58.2 & 60.4 & 2.3 & 2.4 \\
 & RLAP & 17.0 & 17.0 & \textbf{25.2} & 24.6 & 8.9 & 8.5 & 4.2 & 9.0 & 6.0 & 3.7 & 3.6 & 2.7 & 2.4 & 2.4 \\
 & SAE & \textbf{4.3} & 1.7 & 1.7 & \textbf{4.3} & 1.7 & 1.7 & 1.7 & 1.7 & 1.7 & 1.7 & 1.7 & 1.7 & 1.7 & 1.7 \\
 & PCA & 40.0 & 38.3 & 47.0 & 13.9 & \textbf{52.2} & 43.5 & 40.9 & 39.1 & 26.1 & 10.4 & 20.0 & 9.6 & 1.7 & 1.7 \\
 & Full-state & 67.5 & \textbf{67.6} & \textbf{67.6} & 66.7 & 65.7 & 56.4 & 55.3 & 52.9 & 37.4 & 36.5 & 31.4 & 15.3 & 2.4 & 2.4 \\
\addlinespace[2pt]
calling code & DAS & 15.8 & 25.7 & 28.1 & 37.8 & 43.6 & 50.8 & 62.3 & 66.1 & \textbf{66.5} & 65.2 & 61.4 & 35.7 & 0.2 & 0.5 \\
 & DBM & 46.4 & 47.8 & 48.1 & 48.3 & 46.4 & 52.2 & 57.0 & \textbf{61.2} & 54.5 & 56.6 & 51.7 & 40.6 & 0.0 & 0.0 \\
 & RLAP & 27.0 & \textbf{30.9} & 30.4 & 27.5 & 22.4 & 16.0 & 13.7 & 7.9 & 3.4 & 2.1 & 1.9 & 0.2 & 0.0 & 0.0 \\
 & SAE & \textbf{3.5} & 0.0 & 0.7 & 0.7 & 0.0 & 0.0 & 0.0 & 0.0 & 0.0 & 0.0 & 0.0 & 0.0 & 0.0 & 0.0 \\
 & PCA & 44.4 & 52.1 & 55.6 & \textbf{65.5} & 64.8 & 52.1 & 43.7 & 43.7 & 31.7 & 27.5 & 19.0 & 4.9 & 0.0 & 0.0 \\
 & Full-state & 68.3 & 68.4 & 69.6 & \textbf{70.1} & 67.9 & 60.6 & 59.7 & 57.1 & 38.8 & 37.1 & 27.8 & 7.3 & 0.0 & 0.0 \\
\midrule
\multicolumn{16}{l}{\textit{(b) Iso $\uparrow$}} \\
\midrule
capital & DAS & 90.9 & 89.5 & 93.5 & 96.1 & 96.0 & 97.9 & 98.0 & 96.5 & 97.3 & 92.7 & 91.3 & 90.7 & 97.2 & 96.3 \\
 & DBM & 40.4 & 39.7 & 38.2 & 38.8 & 43.8 & 45.5 & 45.2 & 44.2 & 53.8 & 53.1 & 54.6 & 54.6 & 95.3 & 98.3 \\
 & RLAP & 64.1 & 60.5 & 62.5 & 61.8 & 63.3 & 62.6 & 68.0 & 74.2 & 78.9 & 85.7 & 86.9 & 93.9 & 98.0 & 98.4 \\
 & SAE & 80.5 & 79.7 & 83.9 & 82.4 & 85.4 & 91.9 & 92.6 & 94.2 & 94.0 & 93.4 & 96.4 & 96.7 & 99.3 & 98.1 \\
 & PCA & 41.9 & 36.5 & 30.9 & 26.4 & 27.2 & 29.0 & 31.8 & 30.4 & 45.7 & 46.7 & 54.1 & 72.2 & 97.9 & 98.1 \\
 & Full-state & 25.5 & 25.4 & 24.4 & 24.1 & 24.8 & 29.8 & 30.3 & 33.0 & 46.2 & 48.2 & 54.0 & 73.7 & 97.1 & 98.4 \\
\addlinespace[2pt]
currency & DAS & 94.4 & 93.5 & 98.0 & 97.6 & 97.5 & 98.7 & 98.7 & 99.4 & 98.7 & 98.3 & 97.7 & 95.9 & 99.0 & 98.8 \\
 & DBM & 58.0 & 57.2 & 56.0 & 61.4 & 64.8 & 65.8 & 68.1 & 69.4 & 72.7 & 73.2 & 75.4 & 76.9 & 98.7 & 100.0 \\
 & RLAP & 66.8 & 67.5 & 63.5 & 71.5 & 70.3 & 78.5 & 81.2 & 83.9 & 89.0 & 90.8 & 90.9 & 97.9 & 100.0 & 100.0 \\
 & SAE & 83.6 & 84.3 & 89.0 & 84.6 & 87.3 & 94.7 & 94.7 & 96.2 & 95.8 & 96.0 & 97.9 & 97.1 & 100.0 & 100.0 \\
 & PCA & 49.0 & 44.8 & 36.9 & 33.3 & 33.2 & 36.6 & 39.7 & 40.2 & 54.0 & 57.8 & 61.9 & 82.3 & 99.8 & 100.0 \\
 & Full-state & 28.3 & 28.2 & 26.9 & 26.7 & 27.6 & 33.7 & 34.5 & 37.4 & 51.7 & 53.4 & 59.3 & 79.8 & 99.4 & 100.0 \\
\addlinespace[2pt]
language & DAS & 90.5 & 88.5 & 93.9 & 95.2 & 96.3 & 97.8 & 97.8 & 96.6 & 97.1 & 94.6 & 93.2 & 92.6 & 97.5 & 96.5 \\
 & DBM & 38.5 & 38.0 & 38.9 & 43.6 & 47.0 & 50.3 & 49.5 & 52.9 & 60.0 & 54.9 & 54.3 & 57.5 & 94.4 & 98.3 \\
 & RLAP & 69.8 & 70.1 & 60.7 & 58.4 & 77.2 & 78.6 & 86.4 & 78.3 & 82.7 & 88.9 & 90.0 & 95.9 & 98.2 & 98.4 \\
 & SAE & 74.1 & 77.1 & 82.5 & 79.2 & 78.9 & 90.5 & 90.5 & 92.7 & 93.9 & 92.4 & 95.2 & 96.9 & 98.8 & 97.6 \\
 & PCA & 39.1 & 38.3 & 29.3 & 65.0 & 22.6 & 27.8 & 29.8 & 29.8 & 46.2 & 68.0 & 53.2 & 74.3 & 97.4 & 97.6 \\
 & Full-state & 24.4 & 24.5 & 22.6 & 21.6 & 22.2 & 25.9 & 26.3 & 29.5 & 42.5 & 44.6 & 50.5 & 72.8 & 97.2 & 98.4 \\
\addlinespace[2pt]
calling code & DAS & 88.0 & 85.6 & 90.4 & 93.2 & 96.0 & 96.2 & 96.8 & 97.4 & 97.3 & 96.3 & 93.8 & 94.1 & 94.3 & 96.5 \\
 & DBM & 54.2 & 54.0 & 52.6 & 53.0 & 58.3 & 59.6 & 59.6 & 58.6 & 62.0 & 60.5 & 61.9 & 61.6 & 95.8 & 98.4 \\
 & RLAP & 67.5 & 63.8 & 63.6 & 66.3 & 71.2 & 76.6 & 75.0 & 80.3 & 88.1 & 90.4 & 88.5 & 96.3 & 98.2 & 98.4 \\
 & SAE & 82.8 & 80.2 & 85.7 & 82.9 & 84.2 & 93.3 & 92.3 & 94.6 & 96.0 & 95.7 & 96.9 & 98.6 & 98.9 & 98.5 \\
 & PCA & 43.8 & 40.6 & 35.9 & 32.6 & 31.2 & 33.1 & 35.0 & 38.0 & 51.9 & 54.4 & 57.2 & 77.6 & 98.2 & 98.5 \\
 & Full-state & 26.9 & 26.7 & 25.2 & 24.4 & 25.2 & 30.3 & 31.1 & 34.3 & 48.7 & 50.5 & 55.6 & 76.7 & 97.7 & 98.4 \\
\midrule
\multicolumn{16}{l}{\textit{(c) Identity $\uparrow$}} \\
\midrule
capital & DAS & 90.7 & 87.0 & 91.8 & 96.3 & 94.5 & 98.0 & 99.2 & 98.3 & 97.2 & 96.5 & 95.7 & 97.8 & 97.0 & 99.2 \\
 & DBM & 9.0 & 9.0 & 7.8 & 9.8 & 11.3 & 20.2 & 23.0 & 24.0 & 60.2 & 58.0 & 65.7 & 58.3 & 93.5 & 99.2 \\
 & RLAP & 45.8 & 41.3 & 44.8 & 45.2 & 43.5 & 50.5 & 55.8 & 69.3 & 76.2 & 90.5 & 91.5 & 94.7 & 100.0 & 100.0 \\
 & SAE & 73.5 & 76.5 & 83.2 & 75.7 & 81.8 & 90.3 & 91.0 & 93.7 & 95.8 & 94.7 & 95.3 & 99.7 & 100.0 & 100.0 \\
 & PCA & 14.8 & 10.5 & 9.5 & 8.5 & 7.2 & 10.7 & 13.2 & 17.3 & 36.5 & 44.2 & 53.2 & 74.2 & 98.8 & 100.0 \\
 & Full-state & 4.5 & 4.3 & 3.7 & 3.2 & 3.8 & 6.8 & 8.5 & 9.8 & 26.2 & 30.2 & 41.0 & 68.0 & 98.5 & 99.8 \\
\addlinespace[2pt]
currency & DAS & 94.3 & 90.8 & 97.0 & 98.5 & 98.7 & 99.7 & 100.0 & 99.5 & 98.3 & 99.2 & 99.0 & 98.8 & 98.8 & 98.8 \\
 & DBM & 20.5 & 20.3 & 19.2 & 24.3 & 27.3 & 26.5 & 26.5 & 30.3 & 47.5 & 53.7 & 65.5 & 69.8 & 96.3 & 99.3 \\
 & RLAP & 42.0 & 46.3 & 44.2 & 56.8 & 52.8 & 64.2 & 66.5 & 82.5 & 91.2 & 91.2 & 92.7 & 98.3 & 100.0 & 100.0 \\
 & SAE & 74.5 & 76.5 & 83.0 & 75.8 & 81.5 & 90.3 & 91.2 & 93.2 & 95.8 & 95.0 & 94.7 & 99.7 & 100.0 & 100.0 \\
 & PCA & 14.8 & 10.5 & 9.5 & 8.5 & 7.2 & 10.7 & 13.2 & 17.3 & 36.8 & 44.2 & 53.2 & 75.2 & 98.8 & 100.0 \\
 & Full-state & 4.5 & 4.3 & 3.7 & 3.2 & 3.8 & 6.8 & 8.5 & 9.8 & 26.2 & 30.2 & 41.0 & 68.0 & 98.5 & 99.8 \\
\addlinespace[2pt]
language & DAS & 91.3 & 90.7 & 97.2 & 97.8 & 99.2 & 100.0 & 100.0 & 100.0 & 100.0 & 100.0 & 99.8 & 100.0 & 91.7 & 98.3 \\
 & DBM & 9.2 & 9.7 & 11.7 & 20.2 & 24.8 & 41.2 & 43.5 & 43.2 & 79.0 & 72.5 & 75.2 & 81.3 & 94.3 & 99.3 \\
 & RLAP & 57.5 & 62.0 & 48.5 & 44.2 & 76.2 & 73.2 & 92.2 & 76.0 & 88.3 & 94.8 & 95.5 & 96.0 & 100.0 & 100.0 \\
 & SAE & 73.7 & 77.8 & 83.0 & 75.5 & 81.7 & 89.3 & 91.0 & 92.8 & 95.5 & 95.0 & 95.2 & 99.7 & 100.0 & 100.0 \\
 & PCA & 14.8 & 12.7 & 9.5 & 68.5 & 7.2 & 12.3 & 16.8 & 17.3 & 41.0 & 84.3 & 57.0 & 74.7 & 98.8 & 100.0 \\
 & Full-state & 4.5 & 4.3 & 3.7 & 3.2 & 3.8 & 6.8 & 8.5 & 9.8 & 26.2 & 30.2 & 41.0 & 68.0 & 98.5 & 99.8 \\
\addlinespace[2pt]
calling code & DAS & 88.2 & 81.8 & 91.5 & 95.5 & 97.5 & 98.2 & 99.0 & 99.5 & 89.2 & 90.5 & 96.5 & 98.0 & 99.5 & 99.5 \\
 & DBM & 18.2 & 18.3 & 19.0 & 21.8 & 30.7 & 30.3 & 30.5 & 31.3 & 44.7 & 50.2 & 62.2 & 59.7 & 99.2 & 100.0 \\
 & RLAP & 45.0 & 40.7 & 44.8 & 44.7 & 50.2 & 58.7 & 59.5 & 72.8 & 89.3 & 92.2 & 89.2 & 95.2 & 100.0 & 100.0 \\
 & SAE & 73.5 & 76.5 & 83.2 & 75.7 & 82.0 & 90.5 & 91.0 & 93.5 & 95.8 & 94.7 & 95.8 & 99.3 & 100.0 & 100.0 \\
 & PCA & 14.8 & 10.5 & 9.5 & 8.5 & 7.2 & 10.7 & 13.2 & 17.3 & 36.5 & 44.2 & 53.2 & 74.2 & 98.8 & 100.0 \\
 & Full-state & 4.5 & 4.3 & 3.7 & 3.2 & 3.8 & 6.8 & 8.5 & 9.8 & 26.2 & 30.2 & 41.0 & 68.0 & 98.5 & 99.8 \\
\midrule
\multicolumn{16}{l}{\textit{(d) Disentanglement (geometric mean) $\uparrow$}} \\
\midrule
capital & DAS & 48.7 & 54.4 & 64.3 & 66.6 & 78.5 & 86.2 & 86.9 & \textbf{91.8} & 91.3 & 88.9 & 81.8 & 77.7 & 14.1 & 12.4 \\
 & DBM & 27.0 & 27.1 & 26.1 & 28.6 & 31.1 & 38.9 & 41.6 & 42.4 & 60.9 & 60.9 & \textbf{64.1} & 58.6 & 0.0 & 0.0 \\
 & RLAP & 42.3 & 41.6 & \textbf{43.9} & 43.5 & 40.9 & 42.9 & 42.8 & 42.4 & 41.0 & 36.4 & 33.0 & 19.2 & 0.0 & 0.0 \\
 & SAE & 20.2 & 23.4 & 24.5 & \textbf{25.9} & 17.0 & 0.0 & 22.8 & 0.0 & 0.0 & 0.0 & 0.0 & 0.0 & 0.0 & 0.0 \\
 & PCA & 31.8 & 27.5 & 25.4 & 24.6 & 24.1 & 27.2 & 29.2 & 31.3 & 41.3 & 43.6 & \textbf{48.1} & 39.3 & 0.0 & 0.0 \\
 & Full-state & 20.0 & 19.7 & 18.7 & 17.8 & 19.0 & 23.9 & 25.7 & 27.1 & 37.9 & 39.7 & \textbf{43.6} & 40.4 & 0.0 & 0.0 \\
\addlinespace[2pt]
currency & DAS & 46.9 & 50.1 & 45.8 & 51.0 & 61.1 & 66.2 & \textbf{74.8} & 72.2 & 73.0 & 71.5 & 70.0 & 68.6 & 40.1 & 33.6 \\
 & DBM & 37.5 & 37.6 & 37.3 & 41.6 & 44.8 & 46.6 & 48.4 & 51.3 & 61.7 & 64.8 & 70.8 & \textbf{71.5} & 37.8 & 26.6 \\
 & RLAP & 43.5 & 44.6 & 44.8 & 45.6 & \textbf{47.0} & 46.5 & 46.3 & 43.6 & 38.8 & 37.2 & 39.7 & 28.5 & 12.6 & 0.0 \\
 & SAE & 25.3 & 35.4 & 23.2 & 33.8 & \textbf{38.1} & 0.0 & 0.0 & 0.0 & 0.0 & 0.0 & 0.0 & 0.0 & 0.0 & 0.0 \\
 & PCA & 32.5 & 28.3 & 26.7 & 25.9 & 24.7 & 29.7 & 32.9 & 34.9 & 43.8 & 44.8 & \textbf{49.2} & 45.0 & 0.0 & 0.0 \\
 & Full-state & 20.8 & 20.5 & 19.4 & 18.6 & 19.9 & 25.7 & 27.9 & 29.4 & 42.0 & 44.0 & 48.6 & \textbf{50.3} & 17.0 & 0.0 \\
\addlinespace[2pt]
language & DAS & 65.9 & 73.8 & 76.1 & 80.0 & 86.5 & 88.1 & 92.3 & 92.1 & \textbf{92.8} & 92.5 & 87.8 & 80.4 & 52.1 & 46.2 \\
 & DBM & 25.8 & 26.2 & 28.1 & 34.6 & 38.1 & 46.5 & 50.2 & 51.3 & \textbf{66.5} & 62.7 & 61.9 & 65.6 & 27.4 & 28.6 \\
 & RLAP & 40.9 & \textbf{42.0} & \textbf{42.0} & 39.9 & 37.4 & 36.6 & 32.2 & 37.7 & 35.3 & 31.5 & 31.4 & 29.2 & 28.7 & 28.7 \\
 & SAE & 28.6 & 21.7 & 22.7 & \textbf{29.5} & 22.2 & 24.0 & 24.1 & 24.5 & 24.8 & 24.6 & 24.9 & 25.4 & 25.6 & 25.5 \\
 & PCA & 28.5 & 26.5 & 23.6 & \textbf{39.6} & 20.4 & 24.6 & 27.4 & 27.2 & 36.7 & 39.1 & 39.3 & 37.6 & 25.4 & 25.5 \\
 & Full-state & 19.5 & 19.2 & 17.8 & 16.6 & 17.7 & 21.5 & 23.1 & 24.8 & 34.7 & 36.6 & 40.2 & \textbf{42.3} & 28.4 & 28.7 \\
\addlinespace[2pt]
calling code & DAS & 49.7 & 56.5 & 61.5 & 69.6 & 74.2 & 78.3 & 84.2 & \textbf{86.2} & 83.3 & 82.8 & 82.2 & 69.0 & 12.3 & 16.9 \\
 & DBM & 35.8 & 36.1 & 36.4 & 38.2 & 43.6 & 45.5 & 47.0 & 48.2 & 53.3 & 55.6 & \textbf{58.4} & 53.1 & 0.0 & 0.0 \\
 & RLAP & 43.4 & 43.1 & \textbf{44.2} & 43.4 & 43.1 & 41.6 & 39.4 & 35.9 & 29.9 & 26.0 & 24.7 & 12.2 & 0.0 & 0.0 \\
 & SAE & \textbf{27.7} & 0.0 & 17.1 & 16.4 & 0.0 & 0.0 & 0.0 & 0.0 & 0.0 & 0.0 & 0.0 & 0.0 & 0.0 & 0.0 \\
 & PCA & 30.6 & 28.1 & 26.7 & 26.3 & 24.4 & 26.4 & 27.2 & 30.6 & 39.2 & \textbf{40.4} & 38.7 & 30.4 & 0.0 & 0.0 \\
 & Full-state & 20.2 & 19.9 & 18.7 & 17.6 & 18.7 & 23.2 & 25.1 & 26.8 & 36.7 & 38.4 & \textbf{39.9} & 33.6 & 0.0 & 0.0 \\
\end{longtable}}
% ============================== BRANDS ==============================
{\LWcols
\begin{longtable}{@{\extracolsep{\fill}}llrrrrrrrrrrrrrr@{}}
\LWhead
\endfirsthead
\multicolumn{16}{@{}l}{\small\textit{(continued from previous page)}}\\
\LWhead
\endhead
\midrule
\multicolumn{16}{r@{}}{\small\textit{Continued on next page}}\\
\endfoot
\bottomrule
\caption{Layer-wise results for \textbf{Brands} on entity-disjoint test tuples (\%), one block per target attribute in four panels: (a) Cause, (b) Iso, (c) Identity and (d) Disentanglement. \LWnote{} Bold marks each row's maximum in panels (a) and (d).}\label{tab:layerwise-brands} \\
\endlastfoot
\multicolumn{16}{l}{\textit{(a) Cause $\uparrow$}} \\
\midrule
HQ country & DAS & 20.4 & 22.0 & 13.4 & 13.0 & 16.4 & 40.9 & 44.0 & 45.3 & 51.5 & \textbf{54.8} & 29.9 & 54.4 & 1.0 & 2.2 \\
 & DBM & 66.7 & 65.5 & 68.0 & 70.5 & 72.2 & 70.6 & \textbf{73.7} & 70.7 & 61.5 & 60.3 & 55.1 & 38.7 & 0.3 & 0.2 \\
 & RLAP & 19.5 & 16.0 & 18.2 & \textbf{23.6} & 22.3 & 9.5 & 7.9 & 9.4 & 5.9 & 3.8 & 2.4 & 0.6 & 0.0 & 0.0 \\
 & SAE & \textbf{17.0} & 3.2 & 0.9 & 1.8 & 3.7 & 3.2 & 4.1 & 4.1 & 1.4 & 2.8 & 1.8 & 1.4 & 0.0 & 0.0 \\
 & PCA & 2.8 & 4.6 & 39.4 & 67.9 & \textbf{73.4} & 53.2 & 50.0 & 39.9 & 20.2 & 17.0 & 8.3 & 6.0 & 0.5 & 0.5 \\
 & Full-state & 66.8 & 66.8 & 71.1 & \textbf{73.8} & 73.7 & 63.0 & 56.9 & 40.4 & 24.4 & 23.0 & 13.6 & 6.1 & 0.0 & 0.0 \\
\addlinespace[2pt]
industry & DAS & 23.8 & 22.6 & 29.6 & 30.5 & 43.8 & 52.1 & 58.5 & \textbf{59.6} & 56.5 & 52.9 & 28.4 & 28.1 & 9.1 & 9.4 \\
 & DBM & 65.6 & 65.1 & 64.9 & 66.0 & \textbf{66.6} & 60.9 & 58.4 & 43.4 & 27.0 & 27.6 & 21.1 & 10.1 & 3.6 & 3.5 \\
 & RLAP & 19.7 & 19.9 & 32.0 & \textbf{43.2} & 27.3 & 18.3 & 14.9 & 12.4 & 7.9 & 5.8 & 4.3 & 3.1 & 3.1 & 3.0 \\
 & SAE & \textbf{19.8} & 5.3 & 5.3 & 5.9 & 10.7 & 9.6 & 8.6 & 7.0 & 6.4 & 6.4 & 5.3 & 4.3 & 3.7 & 3.7 \\
 & PCA & 16.6 & 21.9 & 48.7 & \textbf{72.2} & 52.9 & 8.0 & 8.6 & 27.3 & 14.4 & 12.3 & 4.8 & 4.3 & 4.3 & 4.3 \\
 & Full-state & 69.8 & 69.5 & 71.6 & \textbf{72.1} & 71.0 & 61.4 & 52.6 & 27.3 & 14.1 & 13.5 & 8.1 & 4.1 & 3.2 & 3.2 \\
\addlinespace[2pt]
founded year & DAS & 0.2 & 0.2 & 0.7 & 0.4 & 0.6 & \textbf{1.2} & 0.8 & 0.2 & 0.2 & 0.6 & 0.2 & 0.1 & 0.1 & 0.1 \\
 & DBM & 18.9 & 15.9 & 20.0 & 20.8 & \textbf{23.0} & 13.3 & 13.6 & 9.4 & 3.6 & 2.7 & 1.5 & 0.5 & 0.1 & 0.0 \\
 & RLAP & 15.3 & 10.4 & \textbf{20.6} & 17.2 & 18.3 & 5.8 & 1.9 & 1.1 & 0.3 & 0.0 & 0.1 & 0.0 & 0.0 & 0.0 \\
 & SAE & \textbf{7.5} & 0.0 & 0.6 & 0.6 & 0.0 & 0.0 & 0.0 & 0.0 & 0.0 & 0.0 & 0.0 & 0.0 & 0.0 & 0.0 \\
 & PCA & 4.3 & 9.3 & 32.9 & 1.9 & \textbf{48.4} & 26.7 & 0.0 & 1.9 & 0.0 & 0.6 & 0.0 & 0.0 & 0.0 & 0.0 \\
 & Full-state & 56.3 & 56.3 & 60.1 & \textbf{63.5} & 60.6 & 36.6 & 29.0 & 12.9 & 4.7 & 4.0 & 1.4 & 0.2 & 0.0 & 0.0 \\
\midrule
\multicolumn{16}{l}{\textit{(b) Iso $\uparrow$}} \\
\midrule
HQ country & DAS & 89.8 & 88.0 & 87.2 & 85.7 & 83.0 & 79.6 & 80.1 & 81.3 & 83.9 & 80.3 & 80.1 & 72.9 & 86.6 & 88.8 \\
 & DBM & 28.5 & 30.9 & 30.6 & 28.9 & 34.6 & 47.2 & 54.1 & 64.8 & 74.0 & 74.6 & 78.7 & 81.3 & 90.8 & 91.2 \\
 & RLAP & 68.2 & 72.0 & 69.5 & 62.4 & 65.1 & 80.7 & 81.0 & 82.9 & 87.5 & 88.0 & 87.7 & 90.7 & 91.5 & 91.7 \\
 & SAE & 73.8 & 83.7 & 84.2 & 84.6 & 83.7 & 85.8 & 85.3 & 85.7 & 89.0 & 88.2 & 89.0 & 89.4 & 91.8 & 91.0 \\
 & PCA & 84.1 & 85.0 & 50.2 & 34.6 & 28.9 & 47.0 & 54.0 & 67.6 & 80.2 & 81.7 & 86.8 & 89.8 & 91.4 & 91.0 \\
 & Full-state & 28.0 & 28.1 & 25.6 & 23.6 & 24.9 & 36.1 & 43.4 & 62.6 & 75.2 & 77.2 & 83.3 & 87.1 & 91.8 & 91.7 \\
\addlinespace[2pt]
industry & DAS & 90.8 & 89.5 & 86.8 & 88.4 & 86.9 & 87.1 & 87.7 & 89.7 & 87.6 & 88.8 & 87.8 & 91.1 & 95.6 & 95.0 \\
 & DBM & 36.2 & 38.5 & 39.3 & 39.0 & 47.1 & 56.3 & 62.1 & 66.3 & 79.2 & 80.6 & 86.3 & 89.0 & 95.5 & 96.0 \\
 & RLAP & 77.6 & 79.5 & 69.4 & 60.6 & 68.7 & 78.0 & 83.3 & 85.8 & 91.4 & 92.2 & 92.4 & 95.3 & 95.3 & 96.0 \\
 & SAE & 78.7 & 89.8 & 89.6 & 89.9 & 90.2 & 89.3 & 90.0 & 89.7 & 91.5 & 91.5 & 92.2 & 93.2 & 94.5 & 95.1 \\
 & PCA & 80.9 & 75.5 & 55.4 & 36.6 & 54.8 & 95.5 & 93.2 & 58.4 & 79.3 & 81.9 & 92.5 & 93.2 & 94.8 & 94.8 \\
 & Full-state & 33.5 & 33.7 & 29.9 & 27.2 & 27.8 & 38.8 & 44.6 & 57.9 & 71.9 & 74.7 & 82.5 & 89.5 & 95.8 & 95.8 \\
\addlinespace[2pt]
founded year & DAS & 94.9 & 95.0 & 96.7 & 90.1 & 96.3 & 95.2 & 94.3 & 95.3 & 95.0 & 92.0 & 93.8 & 90.3 & 90.3 & 89.2 \\
 & DBM & 73.1 & 74.0 & 75.8 & 74.0 & 72.5 & 78.6 & 79.2 & 81.5 & 86.7 & 86.5 & 89.8 & 92.8 & 95.3 & 95.2 \\
 & RLAP & 75.3 & 80.6 & 68.8 & 67.7 & 66.2 & 83.3 & 83.6 & 88.0 & 91.6 & 93.8 & 94.8 & 95.4 & 95.5 & 95.5 \\
 & SAE & 82.3 & 92.3 & 95.0 & 94.4 & 92.8 & 93.4 & 92.3 & 94.5 & 95.7 & 95.7 & 96.0 & 97.2 & 96.8 & 97.2 \\
 & PCA & 83.0 & 77.8 & 52.5 & 88.0 & 34.3 & 48.6 & 97.2 & 83.2 & 96.5 & 96.5 & 96.8 & 97.5 & 97.2 & 96.8 \\
 & Full-state & 38.0 & 37.6 & 33.7 & 31.4 & 31.9 & 43.0 & 50.3 & 67.4 & 80.8 & 82.1 & 88.2 & 93.3 & 95.2 & 95.4 \\
\midrule
\multicolumn{16}{l}{\textit{(c) Identity $\uparrow$}} \\
\midrule
HQ country & DAS & 94.2 & 95.3 & 96.1 & 96.6 & 98.2 & 97.8 & 97.6 & 97.2 & 98.0 & 98.4 & 98.6 & 93.8 & 98.4 & 99.7 \\
 & DBM & 23.3 & 21.8 & 27.5 & 28.2 & 33.8 & 38.5 & 46.1 & 59.8 & 89.8 & 94.2 & 98.1 & 95.2 & 99.9 & 99.9 \\
 & RLAP & 68.6 & 68.4 & 78.2 & 79.5 & 80.4 & 90.8 & 95.0 & 90.7 & 98.0 & 98.2 & 98.2 & 99.9 & 99.9 & 99.9 \\
 & SAE & 63.0 & 91.0 & 98.9 & 98.4 & 96.1 & 99.8 & 99.1 & 98.7 & 99.9 & 99.6 & 99.9 & 99.8 & 99.9 & 99.9 \\
 & PCA & 95.2 & 93.5 & 42.7 & 32.5 & 25.2 & 31.6 & 31.9 & 41.5 & 65.0 & 69.6 & 85.1 & 87.7 & 99.9 & 99.9 \\
 & Full-state & 26.2 & 26.1 & 23.7 & 22.1 & 21.0 & 21.9 & 21.2 & 26.5 & 48.9 & 54.5 & 74.4 & 81.5 & 99.9 & 100.0 \\
\addlinespace[2pt]
industry & DAS & 88.2 & 91.6 & 90.5 & 94.0 & 94.0 & 93.9 & 93.7 & 94.7 & 95.2 & 97.7 & 98.0 & 98.6 & 98.4 & 99.8 \\
 & DBM & 24.0 & 22.8 & 28.4 & 31.3 & 37.8 & 39.3 & 40.9 & 50.6 & 89.8 & 92.7 & 98.0 & 98.0 & 100.0 & 100.0 \\
 & RLAP & 69.8 & 74.0 & 70.1 & 68.3 & 71.8 & 80.8 & 92.0 & 89.9 & 98.9 & 99.4 & 99.5 & 99.9 & 99.9 & 99.9 \\
 & SAE & 61.7 & 93.8 & 99.3 & 99.0 & 96.9 & 99.6 & 99.1 & 99.0 & 99.6 & 99.9 & 99.9 & 99.9 & 99.9 & 99.9 \\
 & PCA & 75.9 & 57.1 & 46.4 & 32.0 & 68.7 & 99.9 & 99.9 & 40.3 & 70.5 & 72.5 & 99.9 & 99.9 & 99.9 & 99.9 \\
 & Full-state & 26.2 & 26.1 & 23.7 & 22.1 & 21.0 & 21.9 & 21.2 & 26.5 & 48.9 & 54.5 & 74.4 & 81.5 & 99.9 & 100.0 \\
\addlinespace[2pt]
founded year & DAS & 98.4 & 97.9 & 98.1 & 97.8 & 98.3 & 98.2 & 98.4 & 98.9 & 97.9 & 97.8 & 98.4 & 98.6 & 98.9 & 99.5 \\
 & DBM & 60.0 & 45.7 & 60.7 & 62.7 & 57.4 & 58.8 & 59.0 & 66.3 & 90.9 & 94.0 & 97.9 & 97.2 & 99.9 & 100.0 \\
 & RLAP & 58.0 & 66.0 & 64.4 & 68.7 & 64.3 & 71.6 & 78.7 & 88.3 & 94.5 & 99.0 & 99.5 & 99.9 & 99.9 & 99.9 \\
 & SAE & 60.0 & 88.4 & 98.7 & 97.7 & 96.4 & 99.5 & 98.5 & 99.0 & 99.3 & 99.8 & 99.9 & 99.8 & 99.9 & 99.9 \\
 & PCA & 72.4 & 55.3 & 38.5 & 97.9 & 25.1 & 28.4 & 99.9 & 95.0 & 99.9 & 99.9 & 99.9 & 99.9 & 99.9 & 99.9 \\
 & Full-state & 26.2 & 26.1 & 23.7 & 22.1 & 21.0 & 21.9 & 21.2 & 26.5 & 48.9 & 54.5 & 74.4 & 81.5 & 99.9 & 100.0 \\
\midrule
\multicolumn{16}{l}{\textit{(d) Disentanglement (geometric mean) $\uparrow$}} \\
\midrule
HQ country & DAS & 55.7 & 56.9 & 48.2 & 47.6 & 51.1 & 68.3 & 70.1 & 71.0 & 75.1 & \textbf{75.7} & 61.8 & 71.9 & 20.4 & 26.9 \\
 & DBM & 35.4 & 35.3 & 38.5 & 38.6 & 43.9 & 50.4 & 56.9 & 64.9 & 74.2 & 75.1 & \textbf{75.2} & 66.9 & 14.0 & 12.2 \\
 & RLAP & 45.0 & 42.9 & 46.2 & \textbf{48.9} & \textbf{48.9} & 41.1 & 39.3 & 41.3 & 37.0 & 32.0 & 27.4 & 17.6 & 0.0 & 0.0 \\
 & SAE & \textbf{42.9} & 29.0 & 19.6 & 24.7 & 31.0 & 30.1 & 32.6 & 32.6 & 23.2 & 29.1 & 25.2 & 23.2 & 0.0 & 0.0 \\
 & PCA & 28.2 & 33.2 & 43.9 & 42.4 & 37.7 & 42.9 & 44.2 & \textbf{48.2} & 47.2 & 45.9 & 39.4 & 36.2 & 16.6 & 16.6 \\
 & Full-state & 36.6 & 36.6 & 35.1 & 33.8 & 33.8 & 36.8 & 37.4 & 40.6 & 44.8 & \textbf{45.9} & 43.8 & 35.1 & 0.0 & 0.0 \\
\addlinespace[2pt]
industry & DAS & 57.5 & 57.0 & 61.5 & 63.3 & 71.0 & 75.3 & 78.3 & \textbf{79.7} & 77.8 & 77.1 & 62.5 & 63.2 & 44.1 & 44.7 \\
 & DBM & 38.5 & 38.5 & 41.7 & 43.2 & 49.1 & 51.3 & 52.9 & 52.6 & 57.7 & \textbf{59.1} & 56.3 & 44.5 & 32.5 & 32.3 \\
 & RLAP & 47.4 & 48.9 & 53.8 & \textbf{56.3} & 51.3 & 48.7 & 48.5 & 45.7 & 41.5 & 37.6 & 34.1 & 30.9 & 30.9 & 30.6 \\
 & SAE & \textbf{45.8} & 35.5 & 36.1 & 37.4 & 45.4 & 44.0 & 42.5 & 39.6 & 38.8 & 38.8 & 36.5 & 34.2 & 32.7 & 32.8 \\
 & PCA & 46.7 & 45.5 & 50.0 & 43.9 & \textbf{58.4} & 42.4 & 43.1 & 40.1 & 43.2 & 41.8 & 35.4 & 34.2 & 34.4 & 34.4 \\
 & Full-state & \textbf{39.4} & \textbf{39.4} & 37.0 & 35.1 & 34.6 & 37.4 & 36.8 & 34.7 & 36.7 & 38.0 & 36.8 & 31.0 & 31.3 & 31.3 \\
\addlinespace[2pt]
founded year & DAS & 12.3 & 12.3 & 18.8 & 15.2 & 17.8 & \textbf{22.4} & 19.5 & 12.4 & 12.3 & 17.5 & 12.3 & 9.6 & 9.6 & 9.6 \\
 & DBM & 43.6 & 37.7 & 45.1 & \textbf{45.9} & 45.7 & 39.5 & 39.9 & 37.0 & 30.5 & 28.0 & 23.6 & 16.5 & 9.8 & 0.0 \\
 & RLAP & 40.6 & 38.1 & \textbf{45.0} & 43.1 & 42.7 & 32.6 & 23.2 & 20.4 & 13.7 & 0.0 & 9.8 & 0.0 & 0.0 & 0.0 \\
 & SAE & \textbf{33.3} & 0.0 & 17.8 & 17.7 & 0.0 & 0.0 & 0.0 & 0.0 & 0.0 & 0.0 & 0.0 & 0.0 & 0.0 & 0.0 \\
 & PCA & 29.6 & 34.2 & \textbf{40.5} & 25.4 & 34.7 & 33.3 & 0.0 & 24.7 & 0.0 & 18.0 & 0.0 & 0.0 & 0.0 & 0.0 \\
 & Full-state & \textbf{38.3} & 38.1 & 36.3 & 35.3 & 34.4 & 32.5 & 31.4 & 28.5 & 26.5 & 26.2 & 20.9 & 11.5 & 0.0 & 0.0 \\
\end{longtable}}
% ============================== CELEBRITIES ==============================
{\LWcols
\begin{longtable}{@{\extracolsep{\fill}}llrrrrrrrrrrrrrr@{}}
\LWhead
\endfirsthead
\multicolumn{16}{@{}l}{\small\textit{(continued from previous page)}}\\
\LWhead
\endhead
\midrule
\multicolumn{16}{r@{}}{\small\textit{Continued on next page}}\\
\endfoot
\bottomrule
\caption{Layer-wise results for \textbf{Celebrities} on entity-disjoint test tuples (\%), one block per target attribute in four panels: (a) Cause, (b) Iso, (c) Identity and (d) Disentanglement. \LWnote{} Bold marks each row's maximum in panels (a) and (d).}\label{tab:layerwise-celebrities} \\
\endlastfoot
\multicolumn{16}{l}{\textit{(a) Cause $\uparrow$}} \\
\midrule
nationality & DAS & 14.4 & 15.3 & 18.1 & 22.7 & 28.4 & 34.1 & 48.2 & 52.8 & 57.4 & \textbf{62.4} & 56.7 & 42.7 & 4.4 & 4.4 \\
 & DBM & 54.0 & 50.9 & 52.4 & 53.5 & 54.7 & 60.2 & 62.5 & \textbf{64.0} & 62.3 & 63.0 & 59.1 & 40.6 & 2.6 & 2.3 \\
 & RLAP & 47.7 & 51.4 & 49.2 & 51.3 & \textbf{51.7} & 44.8 & 45.4 & 39.6 & 32.2 & 22.3 & 15.3 & 6.7 & 2.6 & 2.5 \\
 & SAE & 20.2 & 26.6 & 25.8 & 24.2 & \textbf{29.0} & 21.0 & 17.7 & 14.5 & 21.0 & 18.5 & 6.5 & 3.2 & 3.2 & 3.2 \\
 & PCA & 71.0 & 19.4 & \textbf{79.0} & 38.7 & 2.4 & 77.4 & \textbf{79.0} & 26.6 & 66.1 & 3.2 & 46.8 & 18.5 & 3.2 & 3.2 \\
 & Full-state & 85.7 & 85.7 & 87.4 & \textbf{88.0} & 87.4 & 84.5 & 84.1 & 78.8 & 68.3 & 66.8 & 52.5 & 23.6 & 2.2 & 2.2 \\
\addlinespace[2pt]
native language & DAS & 11.0 & 13.3 & 14.1 & 26.9 & 23.6 & 33.2 & 46.4 & 44.1 & 45.4 & \textbf{53.8} & \textbf{53.8} & 42.8 & 4.6 & 4.0 \\
 & DBM & 57.2 & 54.6 & 52.8 & 52.4 & 48.2 & 55.4 & 64.5 & 70.5 & 71.5 & \textbf{73.4} & 65.2 & 44.6 & 1.3 & 1.2 \\
 & RLAP & \textbf{56.2} & 48.0 & 45.4 & 48.6 & 43.0 & 38.7 & 35.0 & 35.0 & 23.9 & 30.0 & 14.1 & 4.9 & 1.1 & 1.0 \\
 & SAE & 12.3 & \textbf{29.5} & 24.7 & 23.3 & 19.2 & 8.2 & 8.9 & 8.9 & 11.6 & 11.6 & 3.4 & 0.0 & 0.0 & 0.0 \\
 & PCA & 19.9 & 74.0 & 30.1 & 81.5 & 0.7 & 17.8 & \textbf{82.9} & 78.8 & 65.1 & 63.0 & 0.0 & 11.6 & 0.0 & 0.0 \\
 & Full-state & 89.0 & 88.8 & 90.3 & \textbf{91.9} & 91.8 & 88.7 & 87.5 & 82.2 & 68.0 & 66.3 & 43.1 & 21.6 & 1.2 & 1.2 \\
\addlinespace[2pt]
occupation & DAS & 30.5 & 34.3 & 31.2 & 30.0 & 37.5 & 44.9 & \textbf{63.0} & 59.7 & 38.9 & 43.4 & 26.0 & 25.4 & 7.4 & 12.6 \\
 & DBM & \textbf{77.9} & 77.8 & 76.7 & 70.9 & 74.1 & 71.6 & 60.0 & 29.8 & 7.3 & 6.5 & 0.6 & 0.3 & 0.0 & 0.0 \\
 & RLAP & 53.4 & 50.0 & 52.9 & \textbf{60.3} & 47.4 & 35.6 & 23.7 & 3.2 & 0.8 & 0.2 & 0.0 & 0.0 & 0.0 & 0.0 \\
 & SAE & 25.9 & \textbf{29.4} & 27.3 & 21.7 & \textbf{29.4} & 14.7 & 15.4 & 3.5 & 0.7 & 0.7 & 0.7 & 0.0 & 0.0 & 0.0 \\
 & PCA & 76.9 & 65.7 & 71.3 & \textbf{81.8} & 78.3 & 67.1 & 29.4 & 8.4 & 4.2 & 3.5 & 1.4 & 0.0 & 0.0 & 0.0 \\
 & Full-state & 93.9 & 94.1 & \textbf{94.7} & 94.2 & 93.3 & 80.9 & 66.5 & 16.2 & 3.1 & 2.4 & 0.4 & 0.0 & 0.0 & 0.0 \\
\addlinespace[2pt]
birth year & DAS & 0.8 & 0.5 & \textbf{1.5} & 0.9 & 0.9 & 0.6 & 0.9 & 1.3 & 0.8 & 0.8 & 0.8 & 1.2 & 0.1 & 0.2 \\
 & DBM & 9.9 & 11.0 & 11.1 & \textbf{14.3} & 13.3 & 8.6 & 3.5 & 3.3 & 2.5 & 2.6 & 1.6 & 1.2 & 0.1 & 0.1 \\
 & RLAP & 41.0 & \textbf{42.5} & 42.4 & 41.8 & 33.6 & 23.3 & 15.1 & 4.7 & 2.6 & 1.8 & 0.6 & 0.5 & 0.0 & 0.0 \\
 & SAE & \textbf{13.6} & 12.9 & 9.1 & 9.1 & 6.8 & 3.0 & 1.5 & 0.0 & 0.0 & 0.0 & 0.0 & 0.8 & 0.0 & 0.0 \\
 & PCA & 3.8 & 65.9 & \textbf{75.0} & 73.5 & 73.5 & 65.2 & 4.5 & 1.5 & 0.0 & 0.0 & 0.0 & 0.8 & 0.0 & 0.0 \\
 & Full-state & 86.9 & 86.6 & 89.1 & \textbf{90.2} & 88.0 & 64.9 & 58.8 & 28.6 & 13.6 & 11.0 & 2.9 & 0.9 & 0.4 & 0.1 \\
\midrule
\multicolumn{16}{l}{\textit{(b) Iso $\uparrow$}} \\
\midrule
nationality & DAS & 80.3 & 80.9 & 80.4 & 78.5 & 82.9 & 84.3 & 78.5 & 80.3 & 82.0 & 72.1 & 81.4 & 84.8 & 92.9 & 92.9 \\
 & DBM & 43.6 & 44.5 & 43.9 & 46.1 & 49.6 & 52.7 & 56.0 & 62.2 & 65.6 & 66.2 & 71.3 & 76.7 & 96.8 & 98.9 \\
 & RLAP & 42.7 & 40.7 & 42.3 & 42.5 & 49.5 & 57.9 & 63.8 & 72.1 & 77.0 & 80.7 & 86.6 & 91.0 & 97.7 & 98.5 \\
 & SAE & 54.6 & 49.7 & 51.9 & 55.2 & 53.0 & 73.3 & 72.1 & 79.8 & 84.2 & 83.1 & 88.9 & 91.4 & 97.9 & 99.0 \\
 & PCA & 14.9 & 62.8 & 14.1 & 44.5 & 90.3 & 20.8 & 25.1 & 64.9 & 56.3 & 89.2 & 72.2 & 81.8 & 97.4 & 99.2 \\
 & Full-state & 8.2 & 8.1 & 7.4 & 6.6 & 6.9 & 12.3 & 18.6 & 42.3 & 56.2 & 57.4 & 70.8 & 81.4 & 96.6 & 98.7 \\
\addlinespace[2pt]
native language & DAS & 84.1 & 82.1 & 84.4 & 84.5 & 89.3 & 86.9 & 84.8 & 85.0 & 84.4 & 83.5 & 78.9 & 84.3 & 94.3 & 95.6 \\
 & DBM & 40.5 & 42.9 & 41.9 & 48.3 & 53.4 & 54.6 & 55.2 & 60.7 & 68.3 & 67.4 & 71.6 & 78.3 & 97.0 & 98.4 \\
 & RLAP & 33.7 & 41.3 & 39.6 & 45.5 & 47.7 & 52.8 & 64.6 & 72.1 & 80.0 & 78.7 & 85.3 & 90.8 & 97.3 & 97.9 \\
 & SAE & 52.4 & 45.8 & 49.1 & 52.9 & 46.8 & 69.6 & 65.5 & 78.2 & 80.1 & 79.9 & 89.1 & 93.5 & 97.5 & 98.0 \\
 & PCA & 58.0 & 11.9 & 52.0 & 12.1 & 92.5 & 56.3 & 17.8 & 43.9 & 58.3 & 60.1 & 94.1 & 79.7 & 96.4 & 98.0 \\
 & Full-state & 8.0 & 7.9 & 7.1 & 6.3 & 6.7 & 11.7 & 18.2 & 43.0 & 57.4 & 58.4 & 68.7 & 80.8 & 96.8 & 98.7 \\
\addlinespace[2pt]
occupation & DAS & 70.0 & 70.1 & 75.5 & 76.8 & 74.6 & 79.0 & 77.6 & 78.1 & 78.3 & 78.7 & 83.5 & 82.8 & 89.1 & 91.7 \\
 & DBM & 31.8 & 32.3 & 33.6 & 39.1 & 40.2 & 45.1 & 48.4 & 57.5 & 61.9 & 63.9 & 72.6 & 81.6 & 97.7 & 98.8 \\
 & RLAP & 46.1 & 45.6 & 42.3 & 40.3 & 50.2 & 49.4 & 49.9 & 63.5 & 65.3 & 67.4 & 82.0 & 89.1 & 97.1 & 97.6 \\
 & SAE & 52.0 & 45.3 & 50.1 & 53.2 & 50.7 & 67.1 & 67.8 & 71.8 & 76.3 & 70.6 & 83.6 & 90.1 & 96.4 & 96.7 \\
 & PCA & 27.8 & 30.4 & 27.7 & 19.4 & 24.6 & 30.9 & 50.4 & 65.6 & 42.1 & 49.1 & 75.6 & 79.9 & 95.9 & 96.7 \\
 & Full-state & 14.9 & 14.8 & 14.4 & 13.0 & 14.0 & 17.4 & 18.8 & 27.7 & 39.8 & 40.8 & 55.8 & 73.0 & 97.1 & 98.8 \\
\addlinespace[2pt]
birth year & DAS & 91.3 & 89.4 & 90.0 & 89.2 & 89.8 & 92.6 & 94.1 & 94.9 & 96.9 & 95.0 & 92.4 & 95.0 & 90.6 & 95.5 \\
 & DBM & 81.6 & 81.4 & 78.6 & 77.0 & 78.5 & 87.3 & 88.1 & 87.7 & 88.7 & 89.2 & 89.6 & 93.4 & 99.4 & 99.5 \\
 & RLAP & 39.3 & 38.9 & 39.8 & 42.0 & 47.5 & 51.9 & 62.6 & 72.3 & 82.0 & 83.6 & 91.7 & 97.9 & 98.9 & 98.9 \\
 & SAE & 58.7 & 54.9 & 55.5 & 59.8 & 57.9 & 73.4 & 74.8 & 81.6 & 82.7 & 83.0 & 92.4 & 98.7 & 99.2 & 99.7 \\
 & PCA & 81.6 & 18.4 & 17.9 & 17.4 & 20.1 & 21.5 & 79.2 & 96.7 & 97.5 & 98.4 & 98.4 & 98.9 & 99.5 & 99.5 \\
 & Full-state & 12.4 & 12.3 & 11.4 & 10.4 & 10.9 & 16.5 & 22.1 & 43.0 & 59.4 & 60.7 & 74.1 & 89.3 & 99.7 & 99.8 \\
\midrule
\multicolumn{16}{l}{\textit{(c) Identity $\uparrow$}} \\
\midrule
nationality & DAS & 83.8 & 86.7 & 83.8 & 82.8 & 82.3 & 80.5 & 78.0 & 86.3 & 75.2 & 71.2 & 64.8 & 73.0 & 95.2 & 97.7 \\
 & DBM & 33.3 & 34.5 & 35.0 & 36.3 & 33.8 & 24.0 & 28.0 & 28.8 & 39.0 & 41.3 & 54.5 & 61.8 & 99.0 & 99.8 \\
 & RLAP & 37.2 & 36.5 & 37.5 & 40.0 & 45.3 & 42.3 & 47.2 & 46.2 & 58.0 & 74.3 & 84.0 & 95.7 & 100.0 & 100.0 \\
 & SAE & 48.7 & 40.3 & 47.3 & 51.2 & 45.5 & 67.0 & 65.2 & 65.0 & 72.0 & 72.5 & 85.8 & 97.5 & 100.0 & 100.0 \\
 & PCA & 6.8 & 61.5 & 5.2 & 40.8 & 98.5 & 3.8 & 4.3 & 58.7 & 17.2 & 95.8 & 41.8 & 63.0 & 99.5 & 100.0 \\
 & Full-state & 3.2 & 2.7 & 2.5 & 1.5 & 1.0 & 1.8 & 2.2 & 5.8 & 12.8 & 14.0 & 33.0 & 56.5 & 99.3 & 99.8 \\
\addlinespace[2pt]
native language & DAS & 90.8 & 90.5 & 92.7 & 88.5 & 92.0 & 90.0 & 88.8 & 86.3 & 92.0 & 87.2 & 87.3 & 89.5 & 90.3 & 97.5 \\
 & DBM & 32.0 & 34.3 & 36.2 & 39.3 & 41.2 & 33.0 & 31.2 & 34.2 & 50.8 & 51.0 & 62.5 & 66.7 & 98.5 & 99.8 \\
 & RLAP & 29.2 & 39.7 & 42.2 & 43.0 & 45.0 & 38.8 & 51.8 & 50.2 & 73.3 & 70.2 & 82.2 & 92.2 & 100.0 & 100.0 \\
 & SAE & 49.3 & 44.2 & 49.3 & 51.2 & 48.3 & 71.3 & 65.7 & 66.3 & 71.8 & 72.2 & 86.5 & 97.0 & 100.0 & 100.0 \\
 & PCA & 56.8 & 6.0 & 56.7 & 4.2 & 98.2 & 59.0 & 4.0 & 7.3 & 16.8 & 19.0 & 99.7 & 63.3 & 99.5 & 100.0 \\
 & Full-state & 3.2 & 2.7 & 2.5 & 1.5 & 1.0 & 1.8 & 2.2 & 5.8 & 12.8 & 14.0 & 33.0 & 56.5 & 99.3 & 99.8 \\
\addlinespace[2pt]
occupation & DAS & 81.3 & 78.7 & 85.0 & 84.0 & 84.0 & 85.0 & 77.7 & 84.7 & 87.7 & 90.7 & 94.0 & 94.8 & 90.2 & 97.8 \\
 & DBM & 17.8 & 18.8 & 19.2 & 25.3 & 28.7 & 32.8 & 37.5 & 40.3 & 49.5 & 51.2 & 73.3 & 83.5 & 99.7 & 99.7 \\
 & RLAP & 37.2 & 38.7 & 36.8 & 33.0 & 47.2 & 39.5 & 31.3 & 57.8 & 59.7 & 64.8 & 90.0 & 96.0 & 100.0 & 100.0 \\
 & SAE & 50.3 & 45.7 & 49.7 & 52.8 & 44.8 & 66.7 & 66.7 & 67.3 & 74.5 & 72.0 & 84.8 & 97.8 & 100.0 & 100.0 \\
 & PCA & 16.3 & 18.2 & 13.8 & 5.2 & 10.2 & 12.5 & 36.3 & 59.0 & 20.8 & 31.0 & 79.0 & 74.0 & 100.0 & 100.0 \\
 & Full-state & 3.2 & 2.7 & 2.5 & 1.5 & 1.0 & 1.8 & 2.2 & 5.8 & 12.8 & 14.0 & 33.0 & 56.5 & 99.3 & 99.8 \\
\addlinespace[2pt]
birth year & DAS & 89.5 & 85.2 & 85.2 & 85.2 & 89.7 & 90.2 & 90.3 & 91.2 & 90.0 & 88.7 & 95.2 & 92.3 & 94.7 & 99.5 \\
 & DBM & 74.2 & 73.8 & 71.8 & 72.3 & 72.2 & 72.3 & 70.5 & 56.7 & 62.2 & 62.0 & 74.0 & 79.7 & 100.0 & 100.0 \\
 & RLAP & 21.8 & 26.7 & 27.3 & 29.5 & 30.7 & 26.7 & 30.0 & 43.8 & 57.8 & 62.7 & 80.2 & 96.3 & 100.0 & 100.0 \\
 & SAE & 44.2 & 42.8 & 44.5 & 49.5 & 43.3 & 68.2 & 64.3 & 64.2 & 69.5 & 71.2 & 84.2 & 96.3 & 100.0 & 100.0 \\
 & PCA & 77.0 & 6.0 & 4.5 & 3.3 & 5.0 & 3.8 & 65.8 & 99.3 & 100.0 & 100.0 & 100.0 & 100.0 & 99.8 & 100.0 \\
 & Full-state & 3.2 & 2.7 & 2.5 & 1.5 & 1.0 & 1.8 & 2.2 & 5.8 & 12.8 & 14.0 & 33.0 & 56.5 & 99.3 & 99.8 \\
\midrule
\multicolumn{16}{l}{\textit{(d) Disentanglement (geometric mean) $\uparrow$}} \\
\midrule
nationality & DAS & 45.9 & 47.5 & 49.6 & 52.8 & 57.9 & 61.4 & 66.6 & \textbf{71.5} & 70.7 & 68.4 & 66.9 & 64.2 & 33.9 & 34.2 \\
 & DBM & 42.8 & 42.8 & 43.2 & 44.7 & 45.1 & 42.4 & 46.1 & 48.6 & 54.2 & 55.6 & \textbf{61.2} & 57.7 & 29.2 & 28.3 \\
 & RLAP & 42.3 & 42.4 & 42.7 & 44.3 & 48.8 & 47.9 & 51.5 & 50.9 & \textbf{52.4} & 51.1 & 48.1 & 38.8 & 29.4 & 29.1 \\
 & SAE & 37.7 & 37.6 & 39.9 & 40.9 & 41.2 & 46.9 & 43.7 & 42.2 & \textbf{50.3} & 48.1 & 36.7 & 30.6 & 31.5 & 31.6 \\
 & PCA & 19.3 & 42.2 & 18.0 & 41.3 & 27.7 & 18.3 & 20.4 & 46.6 & 40.0 & 30.1 & \textbf{52.1} & 45.7 & 31.4 & 31.7 \\
 & Full-state & 13.1 & 12.3 & 11.7 & 9.6 & 8.4 & 12.3 & 15.1 & 26.8 & 36.6 & 37.7 & \textbf{49.7} & 47.7 & 27.6 & 27.9 \\
\addlinespace[2pt]
native language & DAS & 43.8 & 46.2 & 48.0 & 58.6 & 57.9 & 63.8 & 70.4 & 68.6 & 70.6 & \textbf{73.2} & 71.8 & 68.6 & 34.0 & 33.4 \\
 & DBM & 42.0 & 43.2 & 43.1 & 46.3 & 47.3 & 46.4 & 48.1 & 52.7 & 62.8 & 63.2 & \textbf{66.3} & 61.5 & 23.2 & 22.8 \\
 & RLAP & 38.1 & 42.9 & 42.3 & 45.6 & 45.2 & 43.0 & 48.9 & 50.2 & 51.9 & \textbf{54.9} & 46.2 & 34.5 & 22.0 & 21.4 \\
 & SAE & 31.7 & 39.1 & 39.1 & 39.8 & 35.1 & 34.4 & 33.7 & 35.9 & \textbf{40.6} & \textbf{40.6} & 29.7 & 0.0 & 0.0 & 0.0 \\
 & PCA & 40.3 & 17.4 & \textbf{44.6} & 16.1 & 18.5 & 39.0 & 18.1 & 29.3 & 40.0 & 41.6 & 0.0 & 38.8 & 0.0 & 0.0 \\
 & Full-state & 13.2 & 12.4 & 11.7 & 9.5 & 8.5 & 12.3 & 15.2 & 27.4 & 36.8 & 37.8 & 46.1 & \textbf{46.2} & 22.6 & 22.8 \\
\addlinespace[2pt]
occupation & DAS & 55.8 & 57.4 & 58.5 & 57.8 & 61.7 & 67.1 & 72.4 & \textbf{73.4} & 64.4 & 67.7 & 58.9 & 58.4 & 39.0 & 48.3 \\
 & DBM & 35.3 & 36.2 & 36.7 & 41.2 & 44.1 & 47.3 & \textbf{47.8} & 41.0 & 28.2 & 27.7 & 14.7 & 12.7 & 0.0 & 0.0 \\
 & RLAP & 45.1 & 44.5 & 43.5 & 43.1 & \textbf{48.2} & 41.1 & 33.3 & 22.7 & 14.6 & 9.6 & 0.0 & 0.0 & 0.0 & 0.0 \\
 & SAE & 40.8 & 39.3 & 40.8 & 39.4 & 40.6 & 40.4 & \textbf{41.1} & 25.7 & 15.8 & 15.3 & 17.1 & 0.0 & 0.0 & 0.0 \\
 & PCA & 32.7 & 33.1 & 30.1 & 20.2 & 27.0 & 29.6 & \textbf{37.7} & 31.9 & 15.4 & 17.5 & 20.3 & 0.0 & 0.0 & 0.0 \\
 & Full-state & \textbf{16.5} & 15.6 & 15.1 & 12.2 & 10.9 & 13.6 & 14.0 & 13.8 & 11.6 & 11.1 & 9.0 & 0.0 & 0.0 & 0.0 \\
\addlinespace[2pt]
birth year & DAS & 18.7 & 15.6 & \textbf{22.6} & 19.0 & 19.4 & 17.1 & 19.7 & 22.4 & 19.1 & 18.9 & 19.2 & 21.9 & 9.5 & 12.4 \\
 & DBM & 39.1 & 40.4 & 39.7 & \textbf{43.0} & 42.2 & 37.9 & 27.9 & 25.4 & 24.0 & 24.3 & 22.0 & 20.7 & 10.0 & 10.0 \\
 & RLAP & 32.7 & 35.3 & 35.8 & \textbf{37.3} & 36.6 & 31.8 & 30.5 & 24.6 & 23.1 & 21.1 & 16.4 & 16.8 & 0.0 & 0.0 \\
 & SAE & \textbf{32.8} & 31.2 & 28.2 & 30.0 & 25.7 & 24.7 & 19.3 & 0.0 & 0.0 & 0.0 & 0.0 & 19.7 & 0.0 & 0.0 \\
 & PCA & \textbf{28.8} & 19.4 & 18.2 & 16.2 & 19.5 & 17.5 & 28.6 & 24.3 & 0.0 & 0.0 & 0.0 & 19.9 & 0.0 & 0.0 \\
 & Full-state & 15.1 & 14.2 & 13.6 & 11.2 & 9.9 & 12.4 & 14.2 & 19.2 & \textbf{21.8} & 21.1 & 19.2 & 16.6 & 15.8 & 10.0 \\
\end{longtable}}
% ============================== ANIMALS ==============================
{\LWcols
\begin{longtable}{@{\extracolsep{\fill}}llrrrrrrrrrrrrrr@{}}
\LWhead
\endfirsthead
\multicolumn{16}{@{}l}{\small\textit{(continued from previous page)}}\\
\LWhead
\endhead
\midrule
\multicolumn{16}{r@{}}{\small\textit{Continued on next page}}\\
\endfoot
\bottomrule
\caption{Layer-wise results for \textbf{Animals} on entity-disjoint test tuples (\%), one block per target attribute in four panels: (a) Cause, (b) Iso, (c) Identity and (d) Disentanglement. \LWnote{} Bold marks each row's maximum in panels (a) and (d).}\label{tab:layerwise-animals} \\
\endlastfoot
\multicolumn{16}{l}{\textit{(a) Cause $\uparrow$}} \\
\midrule
taxonomic class & DAS & 50.9 & 64.5 & 65.6 & 74.6 & 74.8 & 86.4 & 89.0 & 87.7 & 79.6 & \textbf{90.5} & 82.5 & 59.3 & 22.8 & 36.9 \\
 & DBM & 54.9 & 59.6 & 60.3 & 60.2 & \textbf{64.1} & 57.0 & 49.5 & 26.5 & 5.0 & 4.6 & 4.8 & 1.1 & 0.0 & 0.0 \\
 & RLAP & 7.1 & 5.6 & 7.2 & 7.8 & \textbf{10.1} & 0.3 & 2.3 & 1.1 & 0.1 & 0.2 & 0.0 & 0.0 & 0.0 & 0.0 \\
 & SAE & 34.2 & \textbf{35.1} & 15.3 & 17.1 & 18.9 & 6.3 & 4.5 & 0.9 & 0.0 & 0.0 & 0.0 & 0.0 & 0.0 & 0.0 \\
 & PCA & 89.2 & 88.3 & \textbf{91.0} & 90.1 & 39.6 & 58.6 & 0.0 & 3.6 & 0.9 & 0.9 & 0.0 & 0.0 & 0.0 & 0.0 \\
 & Full-state & 89.0 & 88.9 & \textbf{90.4} & 89.6 & 87.2 & 55.5 & 42.6 & 7.8 & 3.0 & 3.1 & 2.1 & 0.0 & 0.0 & 0.0 \\
\addlinespace[2pt]
reproduction & DAS & 67.4 & 66.6 & 64.8 & 71.9 & 81.9 & 73.4 & 90.6 & \textbf{96.3} & 93.0 & 93.1 & 87.1 & 69.2 & 54.9 & 58.4 \\
 & DBM & 48.0 & 47.7 & 51.1 & 54.6 & \textbf{64.9} & 28.7 & 33.1 & 31.2 & 4.9 & 6.6 & 3.0 & 1.7 & 0.9 & 1.4 \\
 & RLAP & 9.4 & 19.1 & 7.0 & 26.0 & \textbf{31.9} & 9.8 & 12.2 & 7.1 & 1.0 & 1.7 & 2.0 & 1.2 & 0.7 & 0.7 \\
 & SAE & 41.2 & \textbf{51.5} & 26.5 & 30.9 & 22.1 & 8.8 & 8.8 & 8.8 & 2.9 & 4.4 & 2.9 & 2.9 & 1.5 & 0.0 \\
 & PCA & 1.5 & 1.5 & 5.9 & 5.9 & \textbf{20.6} & 7.4 & 2.9 & 10.3 & 0.0 & 0.0 & 1.5 & 1.5 & 0.0 & 0.0 \\
 & Full-state & 76.2 & 76.3 & \textbf{76.6} & 75.3 & 72.2 & 18.7 & 15.5 & 10.7 & 5.3 & 4.9 & 4.1 & 1.8 & 0.9 & 0.7 \\
\addlinespace[2pt]
body covering & DAS & 62.7 & 63.7 & 65.2 & 67.6 & 66.5 & 68.9 & 72.7 & 70.3 & 72.2 & 74.3 & \textbf{76.2} & 64.6 & 20.3 & 45.2 \\
 & DBM & 53.8 & 52.3 & 56.0 & 54.2 & \textbf{57.5} & 47.7 & 44.3 & 27.6 & 6.9 & 5.8 & 6.3 & 3.2 & 1.5 & 0.0 \\
 & RLAP & \textbf{21.1} & 14.9 & 15.6 & 20.1 & 12.9 & 6.0 & 5.2 & 3.6 & 1.9 & 1.5 & 1.7 & 0.5 & 0.1 & 0.3 \\
 & SAE & \textbf{44.0} & 35.2 & 25.3 & 26.4 & 17.6 & 13.2 & 6.6 & 3.3 & 1.1 & 1.1 & 1.1 & 0.0 & 0.0 & 0.0 \\
 & PCA & 27.5 & 29.7 & \textbf{65.9} & 63.7 & 9.9 & 5.5 & 14.3 & 4.4 & 0.0 & 1.1 & 1.1 & 0.0 & 0.0 & 0.0 \\
 & Full-state & 77.3 & \textbf{77.5} & 77.1 & 74.5 & 70.7 & 40.5 & 30.8 & 11.1 & 3.9 & 3.8 & 3.6 & 1.0 & 0.1 & 0.1 \\
\addlinespace[2pt]
native continent & DAS & 68.0 & 63.6 & 63.1 & 70.0 & 77.0 & 66.4 & 73.1 & 77.2 & 75.0 & \textbf{81.4} & 73.1 & 67.0 & 7.7 & 9.0 \\
 & DBM & 59.7 & 61.4 & 58.1 & 57.3 & 62.0 & 60.3 & \textbf{62.3} & 60.4 & 47.3 & 49.0 & 39.2 & 22.2 & 2.4 & 2.5 \\
 & RLAP & 8.6 & \textbf{8.9} & 7.3 & 7.6 & 7.2 & 6.2 & 7.7 & 8.6 & 4.0 & 3.1 & 3.1 & 2.8 & 2.7 & 2.5 \\
 & SAE & 22.9 & \textbf{25.7} & 18.3 & 22.0 & 21.1 & 18.3 & 17.4 & 20.2 & 14.7 & 16.5 & 13.8 & 10.1 & 9.2 & 9.2 \\
 & PCA & 22.9 & \textbf{64.2} & 10.1 & 11.9 & 9.2 & 10.1 & 9.2 & 10.1 & 9.2 & 9.2 & 9.2 & 9.2 & 9.2 & 9.2 \\
 & Full-state & 80.1 & 80.1 & 81.7 & \textbf{82.4} & 78.5 & 58.4 & 54.2 & 43.9 & 29.2 & 28.6 & 20.0 & 8.2 & 2.4 & 2.5 \\
\addlinespace[2pt]
primary habitat & DAS & 48.7 & 53.4 & 57.9 & 58.9 & 67.3 & 62.3 & \textbf{76.3} & 63.1 & 51.0 & 56.4 & 48.5 & 32.1 & 10.9 & 17.2 \\
 & DBM & 55.6 & 54.4 & 55.4 & 57.5 & \textbf{65.2} & 51.2 & 51.4 & 30.9 & 8.8 & 8.8 & 8.2 & 5.1 & 2.8 & 2.4 \\
 & RLAP & 4.6 & 3.2 & \textbf{6.8} & 4.6 & 4.9 & 4.6 & 4.3 & 3.5 & 3.4 & 3.3 & 3.3 & 2.8 & 2.0 & 1.9 \\
 & SAE & \textbf{25.5} & 15.1 & 14.2 & 13.2 & 12.3 & 9.4 & 9.4 & 8.5 & 1.9 & 0.9 & 1.9 & 0.9 & 0.9 & 0.9 \\
 & PCA & 7.5 & 9.4 & 0.9 & 0.9 & \textbf{16.0} & 0.9 & 0.9 & 0.9 & 1.9 & 0.9 & 0.9 & 0.9 & 0.9 & 0.9 \\
 & Full-state & 78.2 & 78.2 & \textbf{78.3} & 77.1 & 74.9 & 50.8 & 43.5 & 16.1 & 6.8 & 6.1 & 5.8 & 3.6 & 2.3 & 2.2 \\
\midrule
\multicolumn{16}{l}{\textit{(b) Iso $\uparrow$}} \\
\midrule
taxonomic class & DAS & 91.5 & 87.4 & 88.3 & 84.4 & 91.3 & 94.3 & 94.0 & 94.0 & 96.3 & 95.8 & 95.8 & 94.4 & 97.0 & 98.5 \\
 & DBM & 62.4 & 62.5 & 59.4 & 60.6 & 62.0 & 70.6 & 71.8 & 78.4 & 88.2 & 88.6 & 89.7 & 94.7 & 98.5 & 98.6 \\
 & RLAP & 87.8 & 90.0 & 89.3 & 88.7 & 86.1 & 95.6 & 93.0 & 94.5 & 97.7 & 97.5 & 98.4 & 98.5 & 98.7 & 98.8 \\
 & SAE & 69.5 & 69.0 & 79.5 & 83.2 & 83.0 & 89.8 & 89.2 & 93.5 & 97.3 & 97.1 & 98.0 & 99.1 & 99.5 & 99.7 \\
 & PCA & 25.0 & 25.4 & 28.1 & 24.1 & 65.7 & 57.9 & 97.0 & 89.5 & 90.6 & 92.2 & 97.3 & 97.4 & 99.5 & 99.7 \\
 & Full-state & 21.5 & 21.4 & 21.1 & 22.1 & 25.2 & 56.5 & 62.8 & 77.8 & 87.8 & 88.2 & 91.0 & 96.2 & 98.6 & 98.5 \\
\addlinespace[2pt]
reproduction & DAS & 96.6 & 97.3 & 96.1 & 94.3 & 97.0 & 97.5 & 93.8 & 95.0 & 95.0 & 95.0 & 95.8 & 97.7 & 98.0 & 96.7 \\
 & DBM & 69.6 & 70.6 & 69.3 & 71.5 & 73.8 & 80.3 & 84.7 & 86.8 & 94.0 & 93.8 & 94.9 & 97.1 & 98.9 & 99.0 \\
 & RLAP & 92.2 & 86.4 & 93.8 & 84.0 & 84.7 & 91.8 & 93.2 & 92.5 & 97.3 & 97.6 & 97.4 & 98.6 & 98.9 & 99.0 \\
 & SAE & 76.6 & 68.5 & 84.2 & 81.2 & 85.7 & 91.2 & 93.0 & 94.9 & 97.5 & 98.3 & 98.3 & 99.3 & 99.3 & 99.3 \\
 & PCA & 99.5 & 99.5 & 97.7 & 96.8 & 94.8 & 96.1 & 98.8 & 97.8 & 98.9 & 99.1 & 99.1 & 98.8 & 99.3 & 99.3 \\
 & Full-state & 18.4 & 18.3 & 17.6 & 18.5 & 21.3 & 47.2 & 55.6 & 78.2 & 88.3 & 88.6 & 91.5 & 96.8 & 98.8 & 98.8 \\
\addlinespace[2pt]
body covering & DAS & 97.3 & 95.9 & 96.0 & 95.8 & 95.0 & 96.0 & 94.7 & 95.5 & 96.5 & 95.2 & 96.4 & 96.6 & 96.8 & 97.3 \\
 & DBM & 68.4 & 70.8 & 65.7 & 66.1 & 66.6 & 73.6 & 76.3 & 82.6 & 91.9 & 91.9 & 92.3 & 97.1 & 98.7 & 98.6 \\
 & RLAP & 88.4 & 92.8 & 93.3 & 90.4 & 93.0 & 95.5 & 94.3 & 95.9 & 98.7 & 98.3 & 98.3 & 98.6 & 98.7 & 98.8 \\
 & SAE & 70.5 & 70.9 & 80.7 & 84.6 & 86.3 & 88.8 & 87.9 & 90.0 & 97.1 & 96.4 & 97.8 & 99.0 & 99.2 & 99.2 \\
 & PCA & 81.9 & 73.3 & 24.9 & 25.8 & 90.4 & 93.5 & 86.8 & 96.8 & 98.1 & 93.8 & 98.6 & 99.2 & 99.2 & 99.2 \\
 & Full-state & 18.4 & 18.3 & 17.3 & 18.2 & 21.1 & 53.3 & 60.2 & 78.7 & 87.9 & 88.0 & 91.2 & 96.5 & 98.6 & 98.6 \\
\addlinespace[2pt]
native continent & DAS & 96.3 & 96.0 & 96.4 & 95.8 & 95.5 & 97.1 & 96.1 & 96.5 & 96.6 & 97.4 & 97.0 & 97.2 & 97.3 & 96.7 \\
 & DBM & 66.2 & 67.4 & 69.0 & 67.7 & 73.5 & 80.2 & 84.9 & 89.6 & 95.5 & 94.8 & 95.1 & 97.3 & 98.7 & 98.8 \\
 & RLAP & 91.9 & 92.4 & 94.2 & 94.8 & 96.4 & 96.6 & 96.0 & 97.3 & 98.1 & 98.1 & 98.5 & 98.8 & 98.8 & 98.9 \\
 & SAE & 66.9 & 63.7 & 77.5 & 71.8 & 79.4 & 88.8 & 89.1 & 95.3 & 98.3 & 97.2 & 98.1 & 98.8 & 99.2 & 99.2 \\
 & PCA & 84.6 & 31.1 & 98.8 & 98.7 & 99.2 & 98.3 & 99.3 & 98.2 & 99.4 & 99.4 & 99.2 & 99.2 & 99.4 & 98.7 \\
 & Full-state & 19.7 & 19.6 & 19.2 & 20.6 & 23.3 & 58.2 & 66.8 & 87.9 & 95.0 & 95.1 & 95.8 & 98.2 & 98.5 & 98.7 \\
\addlinespace[2pt]
primary habitat & DAS & 96.3 & 96.5 & 94.0 & 93.5 & 94.1 & 95.8 & 94.1 & 94.6 & 96.1 & 94.1 & 96.1 & 94.5 & 98.5 & 99.0 \\
 & DBM & 58.4 & 58.5 & 60.0 & 61.8 & 63.7 & 76.8 & 79.1 & 82.3 & 89.3 & 88.8 & 91.5 & 95.8 & 99.5 & 99.7 \\
 & RLAP & 96.2 & 96.7 & 93.8 & 96.7 & 94.0 & 97.5 & 97.0 & 96.4 & 98.8 & 98.3 & 99.2 & 99.5 & 99.7 & 99.7 \\
 & SAE & 59.1 & 62.6 & 77.2 & 75.6 & 80.9 & 85.0 & 87.6 & 92.3 & 96.3 & 97.6 & 97.6 & 99.5 & 99.7 & 100.0 \\
 & PCA & 87.0 & 82.6 & 99.2 & 99.4 & 73.2 & 98.4 & 98.3 & 96.7 & 95.6 & 100.0 & 100.0 & 99.7 & 100.0 & 100.0 \\
 & Full-state & 19.1 & 19.1 & 18.1 & 19.4 & 22.1 & 55.1 & 62.4 & 79.7 & 89.0 & 89.2 & 92.4 & 97.5 & 99.8 & 99.7 \\
\midrule
\multicolumn{16}{l}{\textit{(c) Identity $\uparrow$}} \\
\midrule
taxonomic class & DAS & 70.4 & 63.3 & 71.2 & 59.2 & 70.8 & 62.5 & 86.2 & 76.2 & 88.3 & 88.8 & 88.3 & 96.7 & 92.5 & 97.9 \\
 & DBM & 37.1 & 37.9 & 30.4 & 29.2 & 18.8 & 7.1 & 3.8 & 12.1 & 27.1 & 24.6 & 33.8 & 67.5 & 93.3 & 96.7 \\
 & RLAP & 97.5 & 96.2 & 98.3 & 99.2 & 99.2 & 98.8 & 97.9 & 98.3 & 96.2 & 94.2 & 96.2 & 98.3 & 99.2 & 99.2 \\
 & SAE & 66.7 & 59.6 & 78.3 & 80.4 & 81.7 & 84.2 & 77.9 & 77.9 & 76.7 & 75.8 & 76.7 & 83.8 & 97.1 & 97.5 \\
 & PCA & 1.2 & 1.2 & 0.4 & 0.0 & 75.0 & 0.4 & 98.3 & 79.2 & 12.9 & 20.4 & 85.4 & 52.5 & 97.1 & 98.8 \\
 & Full-state & 0.0 & 0.0 & 0.0 & 0.0 & 0.0 & 0.0 & 0.8 & 2.5 & 6.7 & 6.7 & 14.2 & 41.7 & 92.5 & 97.1 \\
\addlinespace[2pt]
reproduction & DAS & 98.8 & 96.7 & 98.3 & 96.2 & 99.2 & 99.2 & 97.5 & 97.9 & 95.0 & 98.3 & 99.6 & 94.2 & 92.9 & 97.9 \\
 & DBM & 70.8 & 69.2 & 76.2 & 81.2 & 87.9 & 61.7 & 65.4 & 70.4 & 80.4 & 75.4 & 74.6 & 82.5 & 97.1 & 97.9 \\
 & RLAP & 93.8 & 91.7 & 98.3 & 95.4 & 96.2 & 95.4 & 95.0 & 95.4 & 93.8 & 94.6 & 92.1 & 93.8 & 99.6 & 97.1 \\
 & SAE & 71.7 & 59.6 & 77.5 & 80.8 & 84.2 & 85.4 & 78.8 & 70.4 & 70.8 & 69.6 & 74.6 & 82.5 & 97.1 & 97.9 \\
 & PCA & 99.2 & 100.0 & 99.6 & 98.8 & 100.0 & 99.2 & 100.0 & 97.1 & 97.9 & 97.1 & 97.1 & 97.5 & 98.8 & 99.6 \\
 & Full-state & 0.0 & 0.0 & 0.0 & 0.0 & 0.0 & 0.0 & 0.8 & 2.5 & 6.7 & 6.7 & 14.2 & 41.7 & 92.5 & 97.1 \\
\addlinespace[2pt]
body covering & DAS & 98.8 & 98.8 & 96.7 & 99.2 & 95.8 & 98.3 & 97.9 & 96.7 & 93.3 & 93.3 & 92.5 & 89.2 & 96.2 & 94.6 \\
 & DBM & 52.9 & 57.5 & 54.6 & 51.7 & 50.4 & 31.7 & 24.6 & 32.5 & 52.9 & 50.0 & 52.5 & 82.9 & 97.9 & 97.5 \\
 & RLAP & 92.9 & 96.2 & 98.8 & 97.5 & 97.5 & 98.8 & 99.2 & 95.4 & 95.4 & 94.6 & 97.1 & 97.1 & 99.2 & 98.3 \\
 & SAE & 59.2 & 56.7 & 73.8 & 77.5 & 85.8 & 75.8 & 72.9 & 73.3 & 74.2 & 75.4 & 74.6 & 81.2 & 97.1 & 97.9 \\
 & PCA & 80.0 & 74.2 & 0.4 & 0.0 & 98.3 & 97.9 & 78.8 & 98.3 & 96.7 & 80.0 & 97.1 & 97.5 & 98.8 & 97.1 \\
 & Full-state & 0.0 & 0.0 & 0.0 & 0.0 & 0.0 & 0.0 & 0.8 & 2.5 & 6.7 & 6.7 & 14.2 & 41.7 & 92.5 & 97.1 \\
\addlinespace[2pt]
native continent & DAS & 82.5 & 84.6 & 82.9 & 80.8 & 77.9 & 73.3 & 80.8 & 69.6 & 61.7 & 75.8 & 80.8 & 81.2 & 95.0 & 97.5 \\
 & DBM & 36.2 & 34.2 & 45.4 & 42.9 & 34.6 & 16.7 & 17.1 & 19.2 & 44.2 & 44.2 & 51.7 & 71.7 & 95.4 & 97.1 \\
 & RLAP & 95.8 & 97.1 & 98.3 & 98.3 & 99.2 & 99.2 & 98.8 & 98.3 & 95.4 & 97.1 & 96.7 & 97.5 & 98.8 & 98.8 \\
 & SAE & 59.2 & 58.8 & 70.0 & 62.5 & 79.6 & 69.2 & 62.9 & 70.8 & 68.3 & 70.4 & 66.7 & 75.0 & 97.9 & 97.1 \\
 & PCA & 87.5 & 6.2 & 100.0 & 99.6 & 100.0 & 98.3 & 97.9 & 99.2 & 100.0 & 96.7 & 98.8 & 99.2 & 99.6 & 98.3 \\
 & Full-state & 0.0 & 0.0 & 0.0 & 0.0 & 0.0 & 0.0 & 0.8 & 2.5 & 6.7 & 6.7 & 14.2 & 41.7 & 92.5 & 97.1 \\
\addlinespace[2pt]
primary habitat & DAS & 97.1 & 97.5 & 94.6 & 93.8 & 87.9 & 97.1 & 97.5 & 94.6 & 93.3 & 90.4 & 90.8 & 85.4 & 92.5 & 97.1 \\
 & DBM & 38.3 & 38.8 & 45.4 & 48.3 & 40.8 & 33.8 & 37.1 & 30.8 & 56.7 & 53.8 & 57.5 & 81.2 & 95.0 & 97.1 \\
 & RLAP & 98.3 & 97.1 & 99.2 & 98.8 & 99.6 & 100.0 & 97.1 & 97.5 & 96.7 & 96.2 & 96.2 & 96.2 & 98.3 & 99.2 \\
 & SAE & 55.8 & 64.2 & 77.5 & 73.3 & 80.4 & 70.0 & 69.2 & 68.3 & 61.7 & 70.0 & 67.9 & 80.0 & 98.3 & 97.5 \\
 & PCA & 92.5 & 92.1 & 100.0 & 100.0 & 85.0 & 97.5 & 97.9 & 96.7 & 86.7 & 96.7 & 96.7 & 96.7 & 99.6 & 96.7 \\
 & Full-state & 0.0 & 0.0 & 0.0 & 0.0 & 0.0 & 0.0 & 0.8 & 2.5 & 6.7 & 6.7 & 14.2 & 41.7 & 92.5 & 97.1 \\
\midrule
\multicolumn{16}{l}{\textit{(d) Disentanglement (geometric mean) $\uparrow$}} \\
\midrule
taxonomic class & DAS & 69.0 & 70.9 & 74.4 & 72.0 & 78.5 & 79.9 & 89.7 & 85.6 & 87.8 & \textbf{91.7} & 88.7 & 81.5 & 58.9 & 70.9 \\
 & DBM & 50.3 & \textbf{52.1} & 47.8 & 47.4 & 42.1 & 30.6 & 23.8 & 29.3 & 22.9 & 21.6 & 24.4 & 19.2 & 0.0 & 0.0 \\
 & RLAP & 39.3 & 36.5 & 39.8 & 40.9 & \textbf{44.2} & 14.2 & 27.6 & 21.7 & 9.8 & 12.2 & 0.0 & 0.0 & 0.0 & 0.0 \\
 & SAE & \textbf{54.1} & 52.5 & 45.7 & 48.5 & 50.4 & 36.3 & 31.5 & 18.7 & 0.0 & 0.0 & 0.0 & 0.0 & 0.0 & 0.0 \\
 & PCA & 13.9 & 13.9 & 10.1 & 0.0 & \textbf{58.0} & 11.1 & 0.0 & 29.4 & 10.2 & 11.9 & 0.0 & 0.0 & 0.0 & 0.0 \\
 & Full-state & 0.0 & 0.0 & 0.0 & 0.0 & 0.0 & 0.0 & 12.9 & 11.5 & 12.1 & 12.2 & \textbf{13.9} & 0.0 & 0.0 & 0.0 \\
\addlinespace[2pt]
reproduction & DAS & 86.3 & 85.6 & 84.9 & 86.7 & 92.4 & 89.2 & 93.9 & \textbf{96.4} & 94.3 & 95.4 & 94.0 & 86.0 & 79.4 & 82.1 \\
 & DBM & 61.8 & 61.5 & 64.6 & 68.2 & \textbf{74.9} & 52.2 & 56.8 & 57.6 & 33.3 & 36.0 & 27.7 & 23.9 & 20.5 & 23.9 \\
 & RLAP & 43.3 & 53.3 & 40.1 & 59.3 & \textbf{63.8} & 44.1 & 47.6 & 39.7 & 20.9 & 25.0 & 26.2 & 22.3 & 19.0 & 18.9 \\
 & SAE & \textbf{60.9} & 59.5 & 55.7 & 58.7 & 54.2 & 40.9 & 40.1 & 38.9 & 27.2 & 31.1 & 27.7 & 28.7 & 24.4 & 0.0 \\
 & PCA & 24.6 & 24.6 & 38.6 & 38.4 & \textbf{58.0} & 41.3 & 30.6 & 46.1 & 0.0 & 0.0 & 24.3 & 24.4 & 0.0 & 0.0 \\
 & Full-state & 0.0 & 0.0 & 0.0 & 0.0 & 0.0 & 0.0 & 8.8 & 12.8 & 14.6 & 14.3 & 17.5 & 19.4 & \textbf{20.2} & 18.9 \\
\addlinespace[2pt]
body covering & DAS & 84.5 & 84.5 & 84.6 & 86.3 & 84.6 & 86.6 & 87.7 & 86.6 & 86.6 & 87.1 & \textbf{87.9} & 82.3 & 57.4 & 74.7 \\
 & DBM & 58.0 & \textbf{59.7} & 58.6 & 57.0 & 57.8 & 48.1 & 43.6 & 42.0 & 32.3 & 29.9 & 31.3 & 29.5 & 24.4 & 0.0 \\
 & RLAP & 55.8 & 51.0 & 52.4 & \textbf{56.2} & 48.9 & 38.4 & 36.5 & 32.1 & 26.2 & 24.1 & 25.3 & 16.9 & 9.9 & 14.3 \\
 & SAE & \textbf{56.8} & 52.1 & 53.2 & 55.7 & 50.7 & 44.6 & 34.8 & 27.9 & 19.9 & 20.0 & 20.0 & 0.0 & 0.0 & 0.0 \\
 & PCA & \textbf{56.5} & 54.5 & 8.7 & 0.0 & 44.5 & 36.9 & 46.1 & 34.7 & 0.0 & 20.2 & 21.9 & 0.0 & 0.0 & 0.0 \\
 & Full-state & 0.0 & 0.0 & 0.0 & 0.0 & 0.0 & 0.0 & 11.4 & 13.0 & 13.2 & 13.1 & \textbf{16.7} & 15.9 & 9.7 & 9.9 \\
\addlinespace[2pt]
native continent & DAS & 81.4 & 80.2 & 79.6 & 81.5 & 83.1 & 77.9 & 82.8 & 80.3 & 76.5 & \textbf{84.4} & 83.1 & 80.9 & 41.4 & 43.9 \\
 & DBM & 52.3 & 52.1 & 56.7 & 55.0 & 54.0 & 43.2 & 44.9 & 47.0 & 58.4 & \textbf{59.0} & 57.8 & 53.7 & 28.3 & 28.8 \\
 & RLAP & 42.3 & 43.1 & 40.7 & 41.4 & 41.0 & 39.0 & 41.8 & \textbf{43.5} & 33.5 & 30.9 & 30.9 & 30.0 & 29.8 & 29.0 \\
 & SAE & 44.9 & 45.8 & 46.3 & 46.2 & 51.1 & 48.3 & 46.0 & \textbf{51.5} & 46.2 & 48.3 & 44.9 & 42.1 & 44.7 & 44.6 \\
 & PCA & \textbf{55.3} & 23.1 & 46.4 & 48.9 & 45.0 & 46.0 & 44.7 & 46.2 & 45.1 & 44.6 & 44.8 & 44.9 & 45.0 & 44.7 \\
 & Full-state & 0.0 & 0.0 & 0.0 & 0.0 & 0.0 & 0.0 & 14.3 & 21.3 & 26.5 & 26.3 & 30.1 & \textbf{32.3} & 28.0 & 28.8 \\
\addlinespace[2pt]
primary habitat & DAS & 76.9 & 79.5 & 80.1 & 80.2 & 82.3 & 83.4 & \textbf{88.8} & 82.7 & 77.0 & 78.3 & 75.1 & 63.7 & 46.3 & 54.9 \\
 & DBM & 49.9 & 49.8 & 53.2 & \textbf{55.6} & 55.3 & 51.0 & 53.2 & 42.8 & 35.5 & 34.8 & 35.1 & 34.1 & 29.8 & 28.5 \\
 & RLAP & 35.2 & 31.1 & \textbf{39.8} & 35.3 & 35.8 & 35.5 & 34.3 & 32.0 & 31.9 & 31.5 & 31.6 & 29.9 & 27.0 & 26.6 \\
 & SAE & 43.8 & 39.3 & \textbf{44.0} & 41.8 & 43.1 & 38.2 & 38.5 & 37.7 & 22.4 & 18.3 & 23.3 & 19.3 & 20.7 & 20.6 \\
 & PCA & 39.2 & 41.5 & 20.7 & 20.8 & \textbf{46.3} & 20.5 & 20.5 & 20.3 & 25.1 & 20.6 & 20.6 & 20.5 & 20.8 & 20.6 \\
 & Full-state & 0.0 & 0.0 & 0.0 & 0.0 & 0.0 & 0.0 & 12.9 & 14.7 & 15.9 & 15.4 & 19.7 & 24.5 & \textbf{27.7} & \textbf{27.7} \\
\end{longtable}}
\paragraph{Second model.} Table~\ref{tab:layerwise-internvl} repeats the comparison on InternVL3-8B for one target attribute per entity type, at the same entity site and layers. The main pattern carries over. DAS reaches its highest Cause at intermediate depth while keeping Iso above 80 for flag capital (46.9 at layer 14), brand industry (51.5 at layer 16) and animal taxonomic class (93.0 at layer 12). DBM's highest Cause comes at or before layer 12, and its early Cause is paired with low Iso, as with brand industry (58.8 Cause, 42.3 Iso at layer 0), and with low Identity (31.0 for flag capital at layer 12, 35.1 for brand industry at layer 0). RLAP's Cause stays at or below 32.1 throughout, and SAE's stays at or below 11.2 apart from brand industry at layer 0 (38.5), and is 0.0 at every layer for flag capital. By Disentanglement, DAS is highest for flag capital (67.8, layer 14), brand industry (72.0, layer 16) and animal taxonomic class (78.0, layer 18), while DBM is highest for celebrity nationality (60.0, layer 16, against 56.3 for DAS). As in Qwen2.5-VL, every method that has Cause earlier in the network loses most of it at layers 24--26, except DAS on animal taxonomic class, which keeps about 41.

{\LWcols
\begin{longtable}{@{\extracolsep{\fill}}llrrrrrrrrrrrrrr@{}}
\LWhead
\endfirsthead
\multicolumn{16}{@{}l}{\small\textit{(continued from previous page)}}\\
\LWhead
\endhead
\midrule
\multicolumn{16}{r@{}}{\small\textit{Continued on next page}}\\
\endfoot
\bottomrule
\caption{Layer-wise results for \textbf{InternVL3-8B} on entity-disjoint test tuples (\%), one target attribute per entity type. Identity is the LLM-judged share of patched generations that still name the base entity (\texttt{base\_pct}), and Disentanglement is $(\text{Cause}\times\text{Iso}\times\text{Identity})^{1/3}$, set to $0$ if any factor is $0$. SAE uses $k{=}2048$.}\label{tab:layerwise-internvl} \\
\endlastfoot
\multicolumn{16}{l}{\textit{(a) Cause $\uparrow$}} \\
\midrule
flag capital & DAS & 9.7 & 7.2 & 8.4 & 5.7 & 8.2 & 23.1 & 36.9 & \textbf{46.9} & 34.4 & 44.4 & 31.4 & 19.0 & 0.1 & 0.1 \\
 & DBM & 23.7 & 23.8 & 25.1 & 25.1 & 34.6 & 35.7 & \textbf{40.6} & 39.9 & 33.4 & 34.6 & 33.7 & 30.3 & 0.0 & 0.0 \\
 & RLAP & \textbf{6.4} & 4.5 & 6.0 & 5.8 & 4.5 & 3.3 & 1.8 & 1.1 & 0.3 & 0.6 & 0.5 & 0.0 & 0.0 & 0.0 \\
 & SAE & 0.0 & 0.0 & 0.0 & 0.0 & 0.0 & 0.0 & 0.0 & 0.0 & 0.0 & 0.0 & 0.0 & 0.0 & 0.0 & 0.0 \\
\addlinespace[2pt]
brand industry & DAS & 18.6 & 9.7 & 19.3 & 24.6 & 33.2 & 36.9 & 40.2 & 25.7 & \textbf{51.5} & 38.4 & 29.1 & 15.4 & 7.0 & 7.4 \\
 & DBM & \textbf{58.8} & 58.0 & 53.7 & 52.8 & 52.5 & 42.5 & 39.3 & 22.4 & 13.6 & 12.8 & 10.3 & 5.6 & 3.6 & 3.4 \\
 & RLAP & 19.9 & 19.6 & 26.5 & \textbf{32.1} & 21.5 & 8.1 & 8.6 & 5.5 & 4.3 & 5.1 & 3.7 & 3.4 & 3.4 & 3.4 \\
 & SAE & \textbf{38.5} & 4.7 & 4.7 & 3.1 & 6.8 & 4.7 & 4.2 & 3.1 & 3.1 & 3.1 & 3.1 & 3.1 & 3.1 & 3.1 \\
 & PCA & 4.2 & 6.2 & 35.4 & 43.2 & \textbf{44.8} & 34.9 & 22.9 & 13.0 & 6.8 & 6.8 & 6.2 & 4.2 & 3.1 & 3.1 \\
\addlinespace[2pt]
celebrity nationality & DAS & 20.7 & 22.6 & 24.2 & 24.0 & 28.1 & 23.9 & 34.5 & 27.8 & 32.0 & \textbf{37.6} & 25.6 & 26.6 & 6.4 & 6.2 \\
 & DBM & 33.4 & 33.5 & 32.8 & 32.2 & \textbf{33.8} & 30.0 & 31.7 & 33.3 & 31.3 & 30.0 & 29.3 & 30.1 & 4.2 & 4.3 \\
 & RLAP & 19.3 & \textbf{22.3} & 17.9 & 16.1 & 13.2 & 11.4 & 11.6 & 8.6 & 7.3 & 6.9 & 5.7 & 5.3 & 4.2 & 4.2 \\
 & SAE & 10.6 & 10.1 & 8.5 & 8.5 & \textbf{11.2} & 8.0 & 8.5 & 6.9 & 9.0 & 5.3 & 5.3 & 4.8 & 3.2 & 3.2 \\
 & PCA & 3.2 & 3.7 & 3.2 & 3.2 & 3.7 & 3.7 & \textbf{4.3} & 4.3 & 4.3 & 3.7 & 4.3 & 3.2 & 3.2 & 3.2 \\
\addlinespace[2pt]
animal taxonomic class & DAS & 49.5 & 52.3 & 53.3 & 59.8 & 78.7 & 88.3 & \textbf{93.0} & 90.6 & 91.5 & 88.1 & -- & 73.5 & 40.7 & 41.9 \\
 & DBM & 43.1 & 45.7 & 46.3 & 46.0 & \textbf{53.4} & 38.8 & 32.0 & 19.7 & 3.0 & 3.3 & 6.9 & 1.2 & 0.0 & 0.0 \\
 & RLAP & 20.9 & \textbf{23.4} & 18.1 & 8.4 & 16.8 & 1.4 & 1.8 & 0.0 & 0.0 & 0.0 & 0.0 & 0.0 & 0.0 & 0.0 \\
 & SAE & 3.6 & 4.5 & 2.7 & 4.5 & \textbf{5.5} & 0.9 & 0.9 & 0.0 & 0.0 & 0.0 & 0.0 & 0.0 & 0.0 & 0.0 \\
 & PCA & 0.0 & 2.7 & 5.5 & 9.1 & \textbf{24.5} & 12.7 & 9.1 & 5.5 & 0.0 & 0.0 & 0.0 & 0.0 & 0.0 & 0.0 \\
\midrule
\multicolumn{16}{l}{\textit{(b) Iso $\uparrow$}} \\
\midrule
flag capital & DAS & 83.3 & 83.9 & 85.4 & 87.9 & 91.2 & 92.5 & 93.0 & 92.3 & 90.6 & 91.1 & 91.7 & 94.0 & 94.1 & 95.8 \\
 & DBM & 70.3 & 69.9 & 69.8 & 69.7 & 67.0 & 70.0 & 67.4 & 67.1 & 77.8 & 79.1 & 81.0 & 81.4 & 99.0 & 99.7 \\
 & RLAP & 83.9 & 84.3 & 84.9 & 84.8 & 87.1 & 90.1 & 91.9 & 92.4 & 94.9 & 94.7 & 94.8 & 97.6 & 99.7 & 99.9 \\
 & SAE & 86.3 & 85.4 & 85.1 & 90.4 & 91.6 & 91.6 & 94.3 & 93.3 & 95.2 & 96.3 & 96.2 & 98.4 & 99.7 & 100.0 \\
\addlinespace[2pt]
brand industry & DAS & 80.5 & 80.5 & 79.4 & 86.7 & 88.6 & 89.5 & 87.2 & 84.2 & 81.3 & 85.3 & 86.9 & 88.2 & 95.7 & 89.2 \\
 & DBM & 42.3 & 44.2 & 47.8 & 48.5 & 51.5 & 62.0 & 61.9 & 70.0 & 89.8 & 91.2 & 92.9 & 92.5 & 99.2 & 99.9 \\
 & RLAP & 82.0 & 83.5 & 78.5 & 70.9 & 78.2 & 90.9 & 89.8 & 94.7 & 97.8 & 97.8 & 98.7 & 99.6 & 99.5 & 100.0 \\
 & SAE & 60.6 & 96.6 & 96.7 & 98.0 & 95.5 & 96.9 & 96.8 & 97.2 & 99.0 & 99.0 & 98.6 & 98.6 & 99.7 & 100.0 \\
 & PCA & 98.3 & 93.3 & 64.7 & 61.5 & 53.8 & 60.2 & 64.5 & 76.2 & 88.5 & 88.7 & 97.6 & 98.6 & 99.3 & 100.0 \\
\addlinespace[2pt]
celebrity nationality & DAS & 80.7 & 83.2 & 82.0 & 83.3 & 79.9 & 86.3 & 83.7 & 76.7 & 76.4 & 70.1 & 81.2 & 80.9 & 91.1 & 90.0 \\
 & DBM & 70.2 & 70.1 & 71.3 & 71.8 & 72.1 & 78.4 & 79.1 & 80.0 & 84.1 & 84.8 & 85.4 & 83.7 & 98.4 & 99.3 \\
 & RLAP & 78.7 & 77.5 & 79.7 & 81.5 & 85.9 & 90.7 & 90.9 & 93.3 & 94.8 & 95.8 & 98.0 & 99.1 & 99.7 & 99.7 \\
 & SAE & 85.0 & 86.4 & 87.9 & 83.6 & 80.6 & 89.1 & 91.0 & 94.5 & 95.0 & 96.9 & 99.3 & 99.8 & 100.0 & 100.0 \\
 & PCA & 94.7 & 93.0 & 94.0 & 95.7 & 97.1 & 95.2 & 96.4 & 96.6 & 98.1 & 99.5 & 100.0 & 98.8 & 99.5 & 100.0 \\
\addlinespace[2pt]
animal taxonomic class & DAS & 85.0 & 85.6 & 87.0 & 86.3 & 89.4 & 93.9 & 93.0 & 92.2 & 90.0 & 94.4 & -- & 91.8 & 95.1 & 96.3 \\
 & DBM & 61.6 & 60.9 & 61.2 & 61.9 & 62.6 & 71.1 & 72.7 & 77.4 & 86.8 & 87.3 & 87.0 & 90.5 & 99.6 & 99.4 \\
 & RLAP & 73.7 & 74.0 & 76.7 & 80.8 & 77.5 & 87.4 & 87.0 & 92.3 & 94.4 & 94.8 & 96.6 & 98.7 & 99.8 & 99.8 \\
 & SAE & 84.7 & 85.5 & 91.9 & 81.8 & 83.7 & 89.0 & 90.7 & 93.5 & 95.5 & 95.8 & 96.6 & 98.5 & 99.5 & 99.2 \\
 & PCA & 96.8 & 88.8 & 84.4 & 82.1 & 70.4 & 80.3 & 81.5 & 86.8 & 93.3 & 93.8 & 95.0 & 96.1 & 99.2 & 99.2 \\
\midrule
\multicolumn{16}{l}{\textit{(c) Identity $\uparrow$}} \\
\midrule
flag capital & DAS & 63.5 & 64.6 & 67.0 & 68.4 & 76.0 & 79.8 & 79.8 & 71.9 & 70.5 & 65.5 & 74.0 & 85.7 & 88.9 & 90.6 \\
 & DBM & 46.5 & 47.4 & 46.2 & 46.2 & 42.1 & 36.5 & 31.0 & 32.2 & 51.8 & 54.4 & 59.1 & 65.2 & 97.7 & 98.2 \\
 & RLAP & 67.5 & 72.5 & 71.9 & 68.4 & 75.4 & 74.3 & 82.5 & 86.0 & 90.9 & 90.6 & 90.1 & 95.0 & 97.7 & 99.7 \\
 & SAE & 81.0 & 82.5 & 81.9 & 89.8 & 88.9 & 92.1 & 96.2 & 95.6 & 95.3 & 96.8 & 95.6 & 95.6 & 95.3 & 99.7 \\
\addlinespace[2pt]
brand industry & DAS & 83.3 & 89.0 & 92.2 & 93.2 & 92.3 & 92.0 & 95.0 & 96.2 & 89.3 & 93.0 & 91.6 & 92.5 & 97.3 & 91.7 \\
 & DBM & 35.1 & 36.9 & 38.6 & 40.5 & 42.5 & 44.4 & 42.1 & 50.4 & 89.7 & 90.8 & 97.2 & 95.9 & 99.8 & 99.8 \\
 & RLAP & 73.3 & 69.1 & 79.1 & 74.8 & 81.5 & 82.8 & 86.4 & 94.1 & 98.0 & 96.5 & 99.3 & 99.5 & 99.4 & 99.4 \\
 & SAE & 49.2 & 97.1 & 98.0 & 99.4 & 97.7 & 98.1 & 98.0 & 97.2 & 99.5 & 99.7 & 99.4 & 99.8 & 99.8 & 99.8 \\
 & PCA & 97.6 & 87.1 & 68.1 & 68.1 & 50.6 & 51.5 & 59.2 & 64.3 & 83.7 & 86.7 & 95.1 & 99.0 & 99.8 & 99.9 \\
\addlinespace[2pt]
celebrity nationality & DAS & 81.9 & 87.1 & 82.4 & 78.6 & 72.9 & 78.1 & 61.9 & 64.8 & 66.2 & 59.5 & 65.7 & 66.2 & 81.9 & 88.1 \\
 & DBM & 72.9 & 71.4 & 71.9 & 71.0 & 71.9 & 76.2 & 71.9 & 73.8 & 81.9 & 81.9 & 84.3 & 82.4 & 97.6 & 99.0 \\
 & RLAP & 83.8 & 80.5 & 85.7 & 87.1 & 85.7 & 92.4 & 91.0 & 92.9 & 93.3 & 91.9 & 97.1 & 99.0 & 100.0 & 100.0 \\
 & SAE & 85.7 & 85.2 & 83.8 & 83.8 & 82.9 & 83.3 & 84.3 & 88.1 & 89.5 & 91.9 & 91.0 & 95.2 & 100.0 & 100.0 \\
 & PCA & 99.0 & 99.5 & 100.0 & 99.0 & 99.0 & 94.3 & 97.6 & 97.6 & 98.6 & 97.6 & 99.0 & 95.7 & 100.0 & 100.0 \\
\addlinespace[2pt]
animal taxonomic class & DAS & 51.4 & 52.4 & 50.5 & 42.4 & 33.3 & 31.4 & 43.3 & 46.7 & 35.7 & 57.1 & 67.1 & 56.7 & 83.8 & 83.8 \\
 & DBM & 37.1 & 33.3 & 37.6 & 33.3 & 29.5 & 21.9 & 23.3 & 30.0 & 53.3 & 58.6 & 64.8 & 66.2 & 94.3 & 94.3 \\
 & RLAP & 57.1 & 60.0 & 65.0 & 67.9 & 65.8 & 70.8 & 65.8 & 81.7 & 81.2 & 85.0 & 83.8 & 93.8 & 94.2 & 92.5 \\
 & SAE & 73.3 & 72.9 & 84.8 & 69.0 & 69.5 & 70.0 & 67.1 & 73.3 & 75.7 & 78.6 & 84.3 & 91.4 & 96.2 & 91.9 \\
 & PCA & 91.0 & 82.4 & 75.2 & 64.8 & 45.7 & 35.2 & 38.1 & 49.5 & 63.8 & 64.8 & 80.5 & 84.8 & 95.2 & 91.0 \\
\midrule
\multicolumn{16}{l}{\textit{(d) Disentanglement $\uparrow$}} \\
\midrule
flag capital & DAS & 37.2 & 33.9 & 36.4 & 32.5 & 38.4 & 55.5 & 64.9 & \textbf{67.8} & 60.3 & 64.2 & 59.7 & 53.5 & 9.4 & 9.5 \\
 & DBM & 42.6 & 42.9 & 43.3 & 43.2 & 46.0 & 45.0 & 43.9 & 44.2 & 51.2 & 53.0 & \textbf{54.4} & 54.4 & 0.0 & 0.0 \\
 & RLAP & 33.1 & 30.2 & \textbf{33.2} & 32.3 & 30.9 & 28.1 & 23.9 & 20.6 & 13.7 & 17.3 & 16.2 & 0.0 & 0.0 & 0.0 \\
 & SAE & 0.0 & 0.0 & 0.0 & 0.0 & 0.0 & 0.0 & 0.0 & 0.0 & 0.0 & 0.0 & 0.0 & 0.0 & 0.0 & 0.0 \\
\addlinespace[2pt]
brand industry & DAS & 50.0 & 41.1 & 52.1 & 58.4 & 64.8 & 67.2 & 69.3 & 59.3 & \textbf{72.0} & 67.3 & 61.4 & 50.1 & 40.2 & 39.3 \\
 & DBM & 44.4 & 45.6 & 46.3 & 47.0 & 48.6 & \textbf{48.9} & 46.8 & 42.9 & 47.8 & 47.3 & 45.3 & 36.8 & 32.9 & 32.4 \\
 & RLAP & 49.3 & 48.4 & 54.8 & \textbf{55.4} & 51.6 & 39.4 & 40.6 & 36.6 & 34.5 & 36.4 & 33.1 & 32.3 & 32.3 & 32.3 \\
 & SAE & \textbf{48.6} & 35.3 & 35.4 & 31.1 & 39.9 & 35.5 & 34.2 & 30.8 & 31.3 & 31.3 & 31.2 & 31.2 & 31.4 & 31.4 \\
 & PCA & 34.3 & 36.9 & 53.8 & \textbf{56.6} & 49.6 & 47.7 & 44.4 & 39.9 & 36.9 & 37.4 & 38.6 & 34.5 & 31.3 & 31.4 \\
\addlinespace[2pt]
celebrity nationality & DAS & 51.5 & 54.7 & 54.7 & 54.0 & 54.7 & 54.4 & \textbf{56.3} & 51.7 & 54.5 & 53.9 & 51.5 & 52.2 & 36.3 & 36.6 \\
 & DBM & 55.5 & 55.1 & 55.2 & 54.8 & 56.0 & 56.4 & 56.5 & 58.1 & \textbf{60.0} & 59.3 & 59.5 & 59.2 & 34.3 & 34.8 \\
 & RLAP & 50.3 & \textbf{51.8} & 49.6 & 48.5 & 46.0 & 45.7 & 45.8 & 42.1 & 40.1 & 39.3 & 37.9 & 37.3 & 34.7 & 34.7 \\
 & SAE & \textbf{42.6} & 42.0 & 39.7 & 39.1 & 42.1 & 39.0 & 40.2 & 38.6 & 42.5 & 36.1 & 36.3 & 35.7 & 31.7 & 31.7 \\
 & PCA & 31.1 & 32.5 & 31.1 & 31.2 & 32.9 & 32.1 & 34.3 & 34.4 & 34.6 & 33.0 & \textbf{34.9} & 31.2 & 31.7 & 31.7 \\
\addlinespace[2pt]
animal taxonomic class & DAS & 60.0 & 61.7 & 61.6 & 60.3 & 61.6 & 63.9 & 72.1 & 73.1 & 66.5 & \textbf{78.0} & -- & 72.6 & 68.7 & 69.7 \\
 & DBM & 46.2 & 45.3 & \textbf{47.4} & 45.6 & 46.2 & 39.2 & 37.8 & 35.8 & 24.0 & 25.7 & 33.9 & 19.3 & 0.0 & 0.0 \\
 & RLAP & 44.5 & \textbf{47.0} & 44.9 & 35.9 & 44.1 & 20.5 & 21.8 & 0.0 & 0.0 & 0.0 & 0.0 & 0.0 & 0.0 & 0.0 \\
 & SAE & 28.2 & 30.4 & 27.6 & 29.4 & \textbf{31.7} & 17.8 & 17.6 & 0.0 & 0.0 & 0.0 & 0.0 & 0.0 & 0.0 & 0.0 \\
 & PCA & 0.0 & 27.0 & 32.7 & 36.4 & \textbf{42.9} & 33.0 & 30.5 & 28.7 & 0.0 & 0.0 & 0.0 & 0.0 & 0.0 & 0.0 \\
\end{longtable}}
\twocolumn
\section{Necessary Condition Analysis Details}
\label{app:nca}

This appendix gives the details behind the necessity analysis of Section~\ref{sec:enrichment}.

\paragraph{Attributes.}
We analyse 14 of the 16 attributes. The two year attributes (brand founding year and celebrity birth year) are excluded because DAS learns essentially no effect on them: cause accuracy never exceeds 1.5\% and the peak DAS score is about 22, against 72 to 96 for every other attribute. Their scores are not monotone in depth, so min-max scaling maps noise onto the full range. Including them (176 points) makes the ceiling flat ($d\approx 0.00$ with both variables min-max scaled, $d=0.11$ with raw $D$). Our result therefore holds for the attributes on which DAS learns a nonzero effect.

\paragraph{Enrichment.}
Following the activation-patching experiment of \citet{cohen2025performance}, we copy the hidden states of all image tokens at layer $\ell$ into every later layer up to layer 24, which effectively freezes them, while question tokens and all other positions compute as usual and may attend to the frozen states. Freezing all image tokens, and not only the entity tokens that DAS edits, makes $E$ a measure of whether the attribute is recoverable from the image representation as a whole. Accuracy is the fraction of entities whose generated answer contains the gold value. Layer $\ell$ is the hidden state after $\ell$ blocks; the run that freezes the output of block $x$ therefore holds layer $x+1$. We run $x\in\{1,3,\dots,21\}$, so $E$ is measured at layers $2,4,\dots,22$, the layers at which DAS is trained.
% TODO: add the reason for choosing 24 as the endpoint (Cohen et al. use layer 20 on LLaVA).

\paragraph{Scaling.}
Within each attribute, both variables are min-max scaled over layers $2$ to $22$,
$\tilde{x}=(x-\min x)/(\max x-\min x)$.
A scaled value is therefore relative to the attribute's own range, not an absolute accuracy, and an attribute's lowest $D$ is mapped to 0 even if its raw score is not near zero. Table~\ref{tab:nca_sens} shows that the effect does not depend on this choice.

\paragraph{Ceiling and effect size.}
The ceiling is the ceiling envelopment with free disposal hull (CE-FDH) of \citet{dul2016necessary}, the non-decreasing step function through the upper-left envelope of the points $(E_i,D_i)$,
\begin{equation}
  c(e)=\max\{D_i : E_i\le e\}.
\end{equation}
The effect size $d$ is the empty area above the ceiling divided by the area of the observed range,
\begin{equation}
  d=\frac{\int_{E_{\min}}^{E_{\max}}\bigl(D_{\max}-c(e)\bigr)\,de}{(E_{\max}-E_{\min})(D_{\max}-D_{\min})}.
\end{equation}
Following \citet{dul2016necessary}, $d<0.1$ is read as small, $0.1\le d<0.3$ as medium and $d\ge 0.3$ as large. On our data $d=0.25$. The ceiling has steps at $E=0$ ($D=0.65$), $0.15$ ($0.66$), $0.28$ ($0.71$), $0.68$ ($0.80$), $0.83$ ($0.83$) and $0.89$ ($1.00$): reaching $D\ge 0.8$ requires $E\ge 0.68$, and $D\ge 0.9$ requires $E\ge 0.89$.

\paragraph{Permutation tests.}
We follow the permutation test for NCA of \citet{dul2020statistical}. Under each null we recompute $d$ after permuting $D$ and obtain
\begin{equation}
  p=\frac{1+\#\{b: d^{(b)}\ge d\}}{B+1},
\end{equation}
with $B=10{,}000$ permutations. We use three nulls. A global shuffle of $D$ across all points breaks any link between $E$ and $D$. A shuffle of $D$ across layers within each attribute keeps each attribute's distribution of $D$. A circular shift of each attribute's $D$ curve by a random number of layers keeps its shape and its dependence on depth and breaks only its alignment with $E$, so a trend shared by both variables over depth cannot by itself produce the empty region. No permutation reached the observed value under any null ($p\approx 10^{-4}$, the minimum possible). The 95th percentile of $d$ under the nulls is at most $0.008$ for all three, and the largest value is $0.051$ (global), $0.075$ (within-attribute) and $0.089$ (circular shift).

\paragraph{Sensitivity.}
Table~\ref{tab:nca_sens} reports $d$ for alternative choices. Every variant that keeps the 14 attributes gives a medium or large effect. Removing one attribute at a time leaves $d$ between $0.25$ and $0.30$, so no single attribute produces the empty region. Removing an entity type changes $d$ little for brands, celebrities and flags ($0.251$ to $0.257$) and raises it to $0.36$ when animals are removed.

\begin{table}[tbp]
  \centering
  \footnotesize
  \setlength{\tabcolsep}{3pt}
  \begin{tabular}{@{}>{\raggedright\arraybackslash}p{0.68\linewidth}cc@{}}
    \toprule
    Variant & Points & $d$ \\
    \midrule
    Main (both min-max scaled, freezing through layer 24) & 154 & 0.25 \\
    Freezing through the end of the network & 154 & 0.17 \\
    $E$ min-max, $D$ unscaled & 154 & 0.19 \\
    $E$ unscaled, $D$ min-max & 154 & 0.31 \\
    Both unscaled & 154 & 0.24 \\
    Including the two year attributes (both min-max) & 176 & 0.00 \\
    Including the two year attributes ($D$ unscaled) & 176 & 0.11 \\
    \bottomrule
  \end{tabular}
  \caption{Effect size $d$ under alternative choices. All rows use layers 2 to 22.}
  \label{tab:nca_sens}
\end{table}

\begin{figure}[tbp]
  \centering
  \includegraphics[width=\columnwidth]{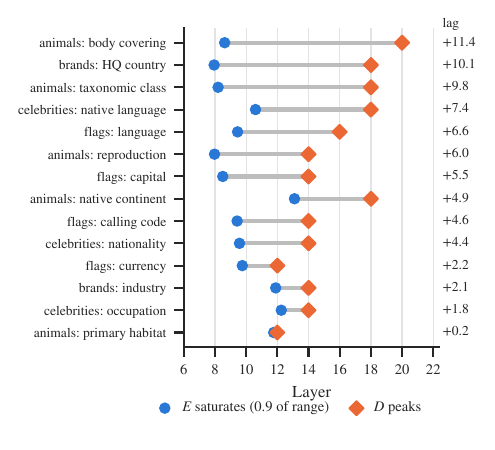}
  \caption{Layer at which each attribute's scaled enrichment ($E$) first reaches 0.9 and layer at which disentanglement ($D$) peaks, with the lag between them.}
  \label{fig:nca_peak_lag}
\end{figure}

\paragraph{Enrichment saturation and peak disentanglement.}
For each attribute we take the layer at which the scaled $E$ first reaches 0.9, interpolating linearly between sampled layers, and the layer at which $D$ peaks (Figure~\ref{fig:nca_peak_lag}). $D$ peaks after $E$ has reached 0.9 for all 14 attributes, by 0.2 to 11.4 layers (median 5.2), and at the peak layer the scaled $E$ is between 0.89 and 1.00.

\paragraph{Scope of the claim.}
NCA is observational. It shows that high $D$ does not occur at low $E$ in these data, and does not show that enrichment causes disentanglement. An interventional test, such as suppressing an attribute at layer $x$ and measuring the resulting $D$, would give stronger evidence, and we leave it to future work.

\section{Cross Modal Experiments}

\subsection{Text DAS}
\label{app:text-das}

\paragraph{Prompt construction.}
Text prompts reuse the image prompts' question templates, with the image replaced by the entity's name in words.
Each prompt is a chat turn whose user message begins with a labelled subject line (\texttt{Company: Air Canada} or
\texttt{Person: Roger Federer}), followed by a blank line and the question; the label disambiguates names that are also
common words (e.g.\ \emph{Jordan}, \emph{Target}). The intervention site is the last token of the subject name, located with the tokenizer's character offsets;
because base and source names tokenize to different lengths, their patch positions and attention masks are tracked separately.
Rows are (base, source) entity pairs: cause rows ask for the source's value, iso rows for the base's value, and only rows the model
answers correctly without intervention are kept.

\begin{table}[tp]
\centering
\small
\setlength{\tabcolsep}{4.5pt}

\begin{tabular}{rcccccccc}
\toprule
 & \multicolumn{2}{c}{HQ country} & \multicolumn{2}{c}{Industry} & \multicolumn{2}{c}{Nationality} & \multicolumn{2}{c}{Occupation} \\
\cmidrule(lr){2-3} \cmidrule(lr){4-5} \cmidrule(lr){6-7} \cmidrule(lr){8-9}
Layer & Cause & Iso & Cause & Iso & Cause & Iso & Cause & Iso \\
\midrule
0 & 11.7 & 51.7 & 15.1 & 58.6 & 5.7 & 64.4 & 4.5 & 65.8 \\
2 & 12.8 & 60.5 & 18.9 & 61.4 & 6.2 & 77.2 & 9.1 & 76.4 \\
4 & 16.9 & 68.0 & 27.1 & 65.7 & 5.7 & 85.2 & 13.9 & 84.4 \\
6 & 26.7 & 60.8 & 39.6 & 61.5 & 7.9 & 81.1 & 20.2 & 84.5 \\
8 & 49.9 & 60.6 & 47.0 & 67.8 & 22.2 & 79.1 & 45.3 & 83.8 \\
10 & 53.9 & 63.5 & 52.8 & 73.8 & 26.0 & 78.7 & 46.4 & 85.1 \\
12 & 65.6 & 60.7 & \textbf{63.2} & 77.2 & 38.2 & 73.7 & \textbf{61.6} & 83.9 \\
14 & \textbf{72.0} & 64.5 & 52.9 & 78.7 & 42.1 & 76.2 & 52.8 & 85.8 \\
16 & 70.1 & 73.0 & 48.1 & 76.5 & 47.8 & 76.7 & 36.5 & 83.4 \\
18 & 71.6 & 72.5 & 49.3 & 73.2 & \textbf{59.0} & 72.6 & 36.7 & 82.0 \\
20 & 70.7 & 77.2 & 28.0 & 75.2 & 55.7 & 77.0 & 7.6 & 86.2 \\
22 & 45.4 & 87.2 & 5.2 & 88.8 & 33.8 & 84.1 & 0.5 & 92.4 \\
24 & 0.4 & 97.9 & 1.9 & 98.1 & 0.3 & 99.2 & 0.2 & 99.2 \\
26 & 0.4 & 99.5 & 1.5 & 99.6 & 0.3 & 99.8 & 0.2 & 99.8 \\

\bottomrule
\end{tabular}
\caption{Text-only DAS (rank $K{=}512$, patch at the last token of the entity name) on Qwen2.5-VL-7B-Instruct, layers 0--26. Test accuracy (\%) on the same-label-pruned text test sets. Brands: headquarters country, industry; celebrities: nationality, occupation. Best cause per attribute in bold.}
\label{tab:das-text-layers}

\end{table}

\begin{table*}[tp]
\subsection{Transplant Results}
\label{app:transplant-results}
\centering
\caption{Cause accuracy (\%) for native and transplanted rotations, untrained floors, and retention (\%, bold). Occupation layer 20 is excluded.}
\label{tab:cm-main}
\small

\setlength{\tabcolsep}{3.5pt}
\begin{tabular}{@{}r cc cc cc cc@{}}
\toprule
Layer & \multicolumn{2}{c}{Native cause} & \multicolumn{2}{c}{Transplant cause} & \multicolumn{2}{c}{Floor} & \multicolumn{2}{c}{\textbf{Retention}} \\
\cmidrule(lr){2-3}\cmidrule(lr){4-5}\cmidrule(lr){6-7}\cmidrule(lr){8-9}
 & text & image & img$\to$text & txt$\to$img & text & image & img$\to$text & txt$\to$img \\
\midrule

\multicolumn{9}{l}{\textit{Brands: headquarters country}} \\
10 & 53.2 & 40.9 & 15.2 & 9.5 & 0.5 & 0.2 & \textbf{27.9} & \textbf{22.9} \\
12 & 66.4 & 44.0 & 20.3 & 14.5 & 0.4 & 0.2 & \textbf{30.2} & \textbf{32.6} \\
14 & 73.3 & 45.3 & 20.9 & 11.2 & 0.5 & 0.3 & \textbf{28.1} & \textbf{24.3} \\
16 & 70.8 & 51.5 & 20.0 & 9.4 & 0.5 & 0.3 & \textbf{27.7} & \textbf{17.8} \\
18 & 72.4 & 54.8 & 24.4 & 11.2 & 0.5 & 0.3 & \textbf{33.2} & \textbf{20.0} \\
20 & 71.4 & 29.9 & 19.8 & 13.4 & 0.4 & 0.2 & \textbf{27.3} & \textbf{44.4} \\

\midrule
\multicolumn{9}{l}{\textit{Brands: industry}} \\
10 & 52.8 & 52.1 & 16.9 & 15.7 & 2.1 & 3.3$^{*}$ & \textbf{29.2} & \textbf{25.4} \\
12 & 63.7 & 58.5 & 20.4 & 19.8 & 2.3 & 3.3 & \textbf{29.5} & \textbf{29.9} \\
14 & 53.0 & 59.6 & 18.0 & 15.0 & 2.1 & 3.3$^{*}$ & \textbf{31.2} & \textbf{20.8} \\
16 & 48.4 & 56.5 & 7.1 & 10.2 & 1.9 & 3.3 & \textbf{11.1} & \textbf{13.0} \\
18 & 49.1 & 52.9 & 5.7 & 16.4 & 1.9 & 3.3$^{*}$ & \textbf{8.1} & \textbf{26.4} \\
20 & 28.3 & 28.4 & 4.1 & 12.2 & 1.8 & 3.2 & \textbf{8.8} & \textbf{35.7} \\

\midrule
\multicolumn{9}{l}{\textit{Celebrities: nationality}} \\
10 & 26.4 & 34.1 & 4.2 & 13.2 & 0.5 & 2.9 & \textbf{14.3} & \textbf{33.0} \\
12 & 38.6 & 48.2 & 6.3 & 24.5 & 0.6 & 2.8 & \textbf{15.0} & \textbf{47.8} \\
14 & 42.8 & 51.7 & 7.0 & 22.1 & 0.5 & 2.7 & \textbf{15.3} & \textbf{39.6} \\
16 & 48.1 & 57.4 & 8.2 & 22.8 & 0.5 & 2.7 & \textbf{16.1} & \textbf{36.7} \\
18 & 59.5 & 62.4 & 11.2 & 30.7 & 0.5 & 2.8 & \textbf{18.2} & \textbf{46.8} \\
20 & 55.8 & 56.7 & 8.6 & 35.8 & 0.5 & 2.8 & \textbf{14.7} & \textbf{61.2} \\

\midrule
\multicolumn{9}{l}{\textit{Celebrities: occupation}} \\
10 & 45.7 & 44.9 & 15.0 & 10.5 & 0.2 & 0.0$^{*}$ & \textbf{32.5} & \textbf{23.4} \\
12 & 61.4 & 63.0 & 22.1 & 21.6 & 0.2 & 0.0 & \textbf{35.8} & \textbf{34.3} \\
14 & 52.2 & 59.7 & 8.2 & 5.7 & 0.1 & 0.0$^{*}$ & \textbf{15.5} & \textbf{9.5} \\
16 & 36.5 & 38.9 & 1.3 & 2.0 & 0.1 & 0.0 & \textbf{3.3} & \textbf{5.1} \\
18 & 36.0 & 43.4 & 1.3 & 5.0 & 0.1 & 0.0$^{*}$ & \textbf{3.3} & \textbf{11.5} \\
20 & \multicolumn{8}{c}{excluded$^\dagger$} \\

\bottomrule
\end{tabular}%

\vspace{0.5em}

\begin{minipage}{\linewidth}
\footnotesize

$^\dagger$ Excluded: occupation layer 20 is excluded because the native
text rotation itself collapses there (native text cause 7.6\% on the full
pruned test set; native image 26.0\%), so retention is not informative.
For transparency, the excluded retention values were 1.3\%
(image$\to$text) and 5.0\% (text$\to$image).

\end{minipage}

\end{table*}

\end{document}